%% file: iclr2027_conference.tex
\documentclass[10pt,letterpaper]{article}

\usepackage[letterpaper,margin=1in]{geometry}
\usepackage{times}
\usepackage[T1]{fontenc}

\input{math_commands.tex}

\usepackage{hyperref}
\usepackage{url}
\usepackage{subcaption}
\usepackage{booktabs}
\usepackage{multirow}
\usepackage{graphicx}
\usepackage{float}
\usepackage{natbib}
\usepackage{tabularx}
\usepackage{array}
\usepackage{multicol}
\usepackage{colortbl}
\usepackage{xcolor}

\usepackage{titlesec}
\titlespacing*{\section}{0pt}{12pt plus 2pt minus 2pt}{6pt plus 1pt minus 1pt}
\titlespacing*{\subsection}{0pt}{10pt plus 1pt minus 1pt}{5pt plus 1pt minus 1pt}
\titlespacing*{\subsubsection}{0pt}{8pt plus 1pt minus 1pt}{4pt plus 1pt minus 1pt}

\title{PhiMixer: Forecast-Origin Phase Conditioning for Long-Term Time-Series Forecasting}

\author{%
  Sumit Satishrao Shevtekar\thanks{Corresponding author. Email: \texttt{sumit.shevtekar@gmail.com}}  \\  and \\
  Chandresh Kumar Maurya \\[4pt]
  Department of Computer Science and Engineering \\
  Indian Institute of Technology Indore, Indore, 453552, MP, India
}

\date{}

\begin{document}

\maketitle

\begin{abstract}
Multivariate time-series forecasting involves temporal and cross-channel dependencies whose dynamics can vary across recurring cycles. We investigate
whether \emph{forecast-origin phase} can serve as a conditioning signal for adapting forecasting transformations to the underlying rhythmic state. We
introduce \textbf{PhiMixer}, a lightweight phase-conditioned architecture that separates learnable multi-period cyclic components from the input and uses forecast-origin phase to modulate temporal and cross-channel processing.
Its rhythm-aware relative attention (RRF) captures periodic temporal
structure, while the \emph{Phase-Informed Low-Rank Channel Mixer} (PILCM) generates phase-dependent low-rank channel transformations without dense
$\mathcal{O}(C^2)$ interactions. PhiMixer achieves the best average MSE on 6 of 12 benchmarks and the best average MAE on 8 of 12 benchmarks among the compared methods. Ablation studies show that active phase conditioning provides consistent gains, particularly on periodic traffic data, with conditioning
consistently outperforming phase-as-feature concatenation. With approximately 126K
parameters and linear channel scaling, PhiMixer offers an efficient approach
to phase-aware long-term multivariate forecasting. 

\end{abstract}
\section{Introduction}

Long-term multivariate time-series forecasting requires a model to capture dependencies across both time and variables. This is challenging because
real-world time series often exhibit heterogeneous temporal dynamics, cross-variable dependencies, trends, and recurring patterns at multiple
time scales. For example, electricity demand and traffic measurements contain strong daily and weekly rhythms, while individual variables may respond differently to the same underlying temporal conditions. An effective
forecasting model must therefore capture temporal structure and cross-channel interactions while remaining computationally efficient, particularly for
long prediction horizons and high-dimensional time series.

Recent forecasting architectures have explored different ways of addressing these challenges. PatchTST~\citep{nie2023timeseriesworth64} uses local temporal
patches together with channel-independent processing, while
TSMixer~\citep{chen2023tsmixer} demonstrates that lightweight mixing operations can provide an effective alternative to attention. iTransformer
\citep{liu2024itransformerinvertedtransformerseffective} explicitly models cross-variable dependencies by treating variables as tokens, and approaches
such as Autoformer~\citep{wu2022autoformer}, TimesNet
\citep{wu2023timesnettemporal2dvariationmodeling}, and TimeMixer++
\citep{wang2025timemixergeneraltimeseries} exploit decomposition or multi-scale temporal structure. More recent, efficient architectures, e.g. SOFTS~\citep{han2024softsefficientmultivariatetime} and OLinear~\citep{yue2025olinear} have shown that competitive forecast accuracy can be achieved with substantially simpler transformations. Despite these advances, periodicity and temporal position are typically used to construct
representations or biases, while the transformations applied to those
representations remain largely shared across different positions within a
recurring cycle.

We argue that the position at which a forecast begins provides a useful but
underexploited source of information. Consider two forecasting instances with similar historical observations, but whose forecast origins occur at different positions of a daily or weekly cycle. For example, in traffic forecasting, two windows may have similar recent traffic patterns, but one forecast may begin at 6 PM, near the evening rush hour, while another begins at 12 AM, when traffic is typically much lower. Although the recent values may provide substantial information about the future, these two instances correspond to different phases, and hence potentially different states, of the underlying recurring process. Consequently, treating both instances with the same forecasting transformation may be suboptimal, motivating the use of forecast-origin phase as a conditioning signal. A model that is explicitly informed of the forecast-origin phase can potentially
adapt its computation to these different states rather than relying entirely
on the observed values to infer the temporal position. This leads to the
central question of this work: \emph{can forecast-origin phase be used as a
conditioning signal to adapt how temporal and cross-channel information is
processed?}

We introduce \textbf{PhiMixer}, a lightweight phase-conditioned architecture for long-term multivariate time-series forecasting. 

The specific contribution is not the individual components (FiLM, patch-mixing, aggregate--redistribute) but the use of \emph{forecast-origin phase as a shared conditioning signal} for both the temporal mixer and the
low-rank cross-channel operator: this lets a single set of parameters induce different effective transformations at different positions in a cycle while keeping channel interaction at $O(Cdr)$ cost. Prior work
incorporates periodicity as decomposition, as frequency content, or as static cyclic tables. To our knowledge, none conditions the forecasting operator itself on forecast-origin phase.

The central idea is to represent the position of the forecast origin within a dominant recurring
cycle and use this representation to condition the forecasting computation. Rather than treating phase solely as an additional temporal feature, PhiMixer uses it to modulate the transformations performed by the model. Consequently,
forecasting instances originating at different positions of a recurring cycle can induce different effective transformations while sharing the same underlying model parameters.

The main architectural component of PhiMixer is the
\textbf{Phase-Informed Low-Rank Channel Mixer (PILCM)}. PILCM uses the forecast-origin phase to generate a phase-dependent family of low-rank cross-channel transformations. This allows the model to learn different cross-variable interaction patterns at different positions within a
recurring cycle without constructing a dense channel-by-channel interaction matrix. The low-rank formulation also preserves the computational advantages
of lightweight channel mixing, making the approach suitable for high-dimensional multivariate forecasting.

PhiMixer further extends phase conditioning to temporal processing and rhythmic interactions. We use phase-conditioned temporal modulation to allow
the temporal mixer to adapt to the forecast origin, and introduce a patch-level attention mechanism, \textbf{RRF}, that includes an optional circular prior over patch positions. The attention itself is the primary mechanism; the circular prior provides a smaller, dataset-dependent contribution. The architecture combines these mechanisms with channel-independent temporal processing and lightweight cross-channel
aggregation. In particular, global aggregation and redistribution provide cross-variable information without requiring dense pairwise channel
attention. Several components of the architecture build upon established techniques, including  FiLM
\citep{perez2017filmvisualreasoninggeneral}, patch-based representations, and STAR-style aggregate--redistribute processing
\citep{han2024softsefficientmultivariatetime}. Our focus is therefore not on introducing each of these individual mechanisms, but on using forecast-origin
phase to condition the transformations within a lightweight forecasting architecture.

We evaluate PhiMixer on 12 standard long-term forecasting benchmarks across various prediction horizons. It achieves the best MSE on 6 of 12 datasets and the best MAE on 8 of 12 datasets, while using approximately 126K trainable parameters and maintaining millisecond-level inference latency.  Our contributions are summarized as follows:
\begin{itemize}
    \item We introduce \textit{forecast-origin phase conditioning} for long-term
    multivariate time-series forecasting, using the phase of the forecast
    origin to adapt both temporal and cross-channel transformations.

    \item We develop a Phase-Informed Low-rank Channel Mixer (PILCM),
    which parameterizes a low-rank cross-channel transformation as a function
    of forecast-origin phase, enabling phase-dependent channel interaction
    without explicit $C\times C$ channel mixing.

    \item We demonstrate the effectiveness and efficiency of the proposed
    framework on 12 standard long-term forecasting benchmarks,
    supported by component and phase-conditioning ablations and scalability
    analysis showing a compact parameter footprint and efficient scaling with
    the number of channels.
\end{itemize}

\section{Related Work}

\subsection{Long-Term Time-Series Forecasting}

Recent work on long-term time-series forecasting has explored Transformer, MLP, convolutional, linear, and multi-scale architectures. PatchTST
\citep{nie2023timeseriesworth64} uses channel-independent patch-based representations to improve efficiency and capture local temporal patterns,
while TSMixer~\citep{chen2023tsmixer} demonstrates that simple temporal and feature mixing can be competitive with attention-based models. In contrast,
iTransformer~\citep{liu2024itransformerinvertedtransformerseffective} treats variables as tokens to explicitly model cross-variable dependencies.
Decomposition- and multi-scale-based approaches, including Autoformer \citep{wu2022autoformer}, TimesNet~\citep{wu2023timesnettemporal2dvariationmodeling},
and TimeMixer++~\citep{wang2025timemixergeneraltimeseries}, explicitly exploit
trend, seasonal, or multi-resolution structure. More recent efficient approaches such as SOFTS~\citep{han2024softsefficientmultivariatetime} and
OLinear~\citep{yue2025olinear} further demonstrate the effectiveness of lightweight cross-series and linear transformations. Other directions have
explored frequency-domain filtering~\citep{yi2024filternet} and
segment-wise mixture-of-experts architectures
\citep{ortigossa2026segmoemultiresolutionsegmentwisemixtureofexperts}.

These methods differ substantially in their treatment of temporal and
cross-channel structure, but they generally use fixed architectural
transformations once the input representation has been constructed. In
particular, periodic information is commonly incorporated through
decomposition, frequency representations, or multi-scale features. PhiMixer
instead uses the forecast-origin phase as an explicit conditioning signal,
allowing the temporal and cross-channel transformations themselves to adapt
to the position of the forecast within a recurring cycle.

A separate line of work performs frequency-phase separation for time-series forecasting, including PAMod~\citep{zhou2026pamod}, TimeAPN~\citep{hu2026timeapn}, FreDN~\citep{an2026fredn}, TimeKAN~\citep{cao2026timekan}, and FIRE~\citep{he2025fire}. These approaches decompose or modulate signals in the frequency domain and learn amplitude- or phase-aware representations. PhiMixer differs from them in two respects. First, the phase used here is defined relative to the forecast origin and conditions the model's transformations directly, rather than serving as a learned frequency-domain representation of the input. Second, phase modulates both the temporal and cross-channel operators, whereas frequency-phase methods typically operate on the input representation alone.

\subsection{Channel Interaction and Periodic Modeling}

Multivariate forecasting methods can broadly be viewed through
Channel Independence (CI), Channel Dependence (CD), and Channel Partiality
(CP) strategies~\citep{qiu2025comprehensivesurveydeeplearning}. CI approaches,
such as DLinear~\citep{zeng2022transformerseffectivetimeseries} and PatchTST,
process variables independently and therefore scale efficiently with the
number of channels. CD approaches, including iTransformer
\citep{liu2024itransformerinvertedtransformerseffective} and OLinear
\citep{yue2025olinear}, explicitly model inter-variable dependencies, but
their interaction mechanisms can become costly for high-dimensional series.
CP approaches such as MCformer~\citep{10533212} reduce this cost by projecting
channel representations into a lower-dimensional space before interaction.
SOFTS~\citep{han2024softsefficientmultivariatetime} provides another efficient
alternative through global aggregation and redistribution of channel
information. PhiMixer follows a hybrid CI+CD design, retaining independent
temporal processing while introducing lightweight cross-channel coupling
through global aggregation and phase-conditioned low-rank mixing.

Periodicity has also been incorporated into forecasting models through
seasonal decomposition~\citep{wu2022autoformer}, frequency-domain
representations~\citep{zhou2022fedformer}, multi-period modeling
\citep{wu2023timesnettemporal2dvariationmodeling}, and learnable cyclic
representations~\citep{NEURIPS2024_bfe79983}. These approaches primarily use
periodicity to construct or separate temporal representations. In contrast,
PhiMixer uses the position of the forecast origin within a cycle to condition
the transformations applied to the representation. This distinction enables
the effective temporal and cross-channel operators to vary with forecast
phase while retaining a compact computational structure. A conceptual distinction underlies PhiMixer's use of periodicity. Decomposition-
and frequency-based methods use periodicity to \emph{construct or separate}
representations, and cyclic-table methods use periodicity to \emph{provide a
seasonal prior}. PhiMixer instead uses the phase of the forecast origin to
\emph{condition the transformations} applied to the representation, so that
the effective temporal and cross-channel operators vary with cycle position.
This distinction --- periodicity as representation versus periodicity as
conditioning --- is the specific angle of this work.

\section{Methodology}
\label{sec:method}
\begin{figure}
    \centering
    \includegraphics[height=9cm, width=0.95\textwidth]{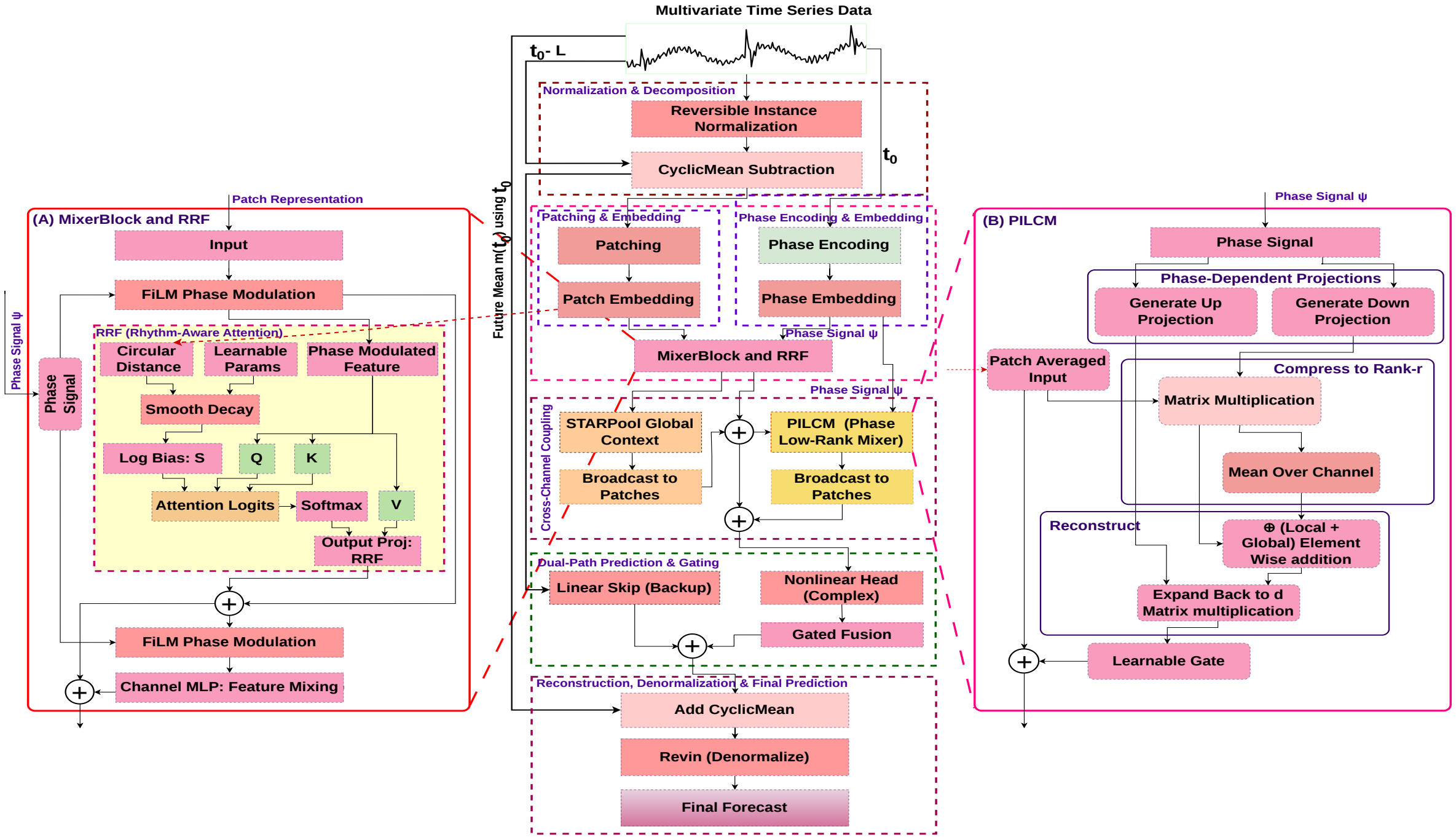}
    \caption{Forecast-origin phase conditioning in PhiMixer.
The input is decomposed into cyclic and residual components. The forecast-origin phase $\psi$ dynamically conditions the temporal mixer through FiLM and the
cross-channel operator through PILCM. Cross-channel coupling is applied sequentially: STARPool first aggregates information across channels, and PILCM then operates on the patch-averaged form of the updated representation.
The cyclic component follows a direct forecasting path.}
    \label{fig:phimixer_arch}
\end{figure}

We consider the long-term multivariate forecasting problem of predicting
$\hat{Y}\in\mathbb{R}^{H\times C}$ from an input window
$X\in\mathbb{R}^{L\times C}$, where $L$ is the look-back length, $H$ is the
forecast horizon, and $C$ is the number of variables. PhiMixer is designed
around a simple principle: the position of the forecast origin within a
recurring cycle can provide useful context for both temporal processing and
cross-channel interaction. Figure~\ref{fig:phimixer_arch} summarizes the
architecture.

\subsection{Architecture Overview}
PhiMixer consists of five stages. First, RevIN~\citep{kim2022reversible}
normalizes the input, followed by a learnable multi-period cyclic decomposition
that separates recurring components from the residual signal. Second, the
forecast-origin timestamp is converted into a deterministic harmonic phase
representation, while the residual is divided into temporal patches following
PatchTST~\citep{nie2023timeseriesworth64}. Third, the patch representations are
processed by phase-conditioned mixer blocks, where the phase modulates both
temporal and feature transformations. Fourth, cross-channel information is introduced sequentially through a STAR-style aggregate--redistribute module
inspired by  SOFTS~\citep{han2024softsefficientmultivariatetime}, followed by our Phase-Informed Low-Rank Channel Mixer (PILCM). Finally, a dual-path prediction head combines a direct linear forecast with a nonlinear forecast. The
periodic component and the inverse RevIN transformation are then applied to obtain the final prediction.

\subsection{Cyclic Decomposition and Phase Representation}

\textbf{Multi-period cyclic decomposition.}
To capture recurring patterns at multiple scales, we use learnable cyclic
tables following CycleNet~\citep{NEURIPS2024_bfe79983}. For periods
$\{P_k\}_{k=1}^{K_p}$, each table $T^{(k)}\in\mathbb{R}^{P_k\times C}$
defines
\begin{equation}
m_s[\tau]
=
\sum_{k=1}^{K_p}T^{(k)}[(s+\tau)\bmod P_k],
\qquad \tau=0,\ldots,W-1 .
\label{eq:cyclic_mean}
\end{equation}
After RevIN normalization, the look-back input is de-seasonalized as
$\tilde{X}=X_{\mathrm{norm}}-m_{t_0-L}$, while the future cyclic component
$m_{t_0}$ is generated solely from the forecast timestamp and added back to
the prediction. 

\textbf{Forecast-origin phase.}
We additionally encode the forecast-origin position within the dominant
cycle. For forecast index $t_0$ and period $\mathcal{P}$,
\begin{equation}
\phi=2\pi\frac{t_0\bmod\mathcal{P}}{\mathcal{P}},
\qquad
\psi(t_0)=[1,\cos\phi,\sin\phi,\ldots,\cos K\phi,\sin K\phi],
\label{eq:phase_feats}
\end{equation}

Here $K$ is the number of harmonics and $P_{\dim}=2K+1$ the resulting phase-feature dimension; we set $K{=}4$ across all datasets, capturing the
primary cycle and its first three overtones. The phase period $\mathcal{P}$ is derived from each dataset's sampling
frequency, and the cyclic-mean periods $\{P_k\}_{k=1}^{K_p}$ in
Eq.~\ref{eq:cyclic_mean} extend $\mathcal{P}$ with a weekly cycle where the training window spans multiple full weeks. Per-dataset period configurations and detailed derivations are provided in Appendix~\ref{app:periods}.

\textbf{Patch embedding.}
The residual $\tilde{X}\in\mathbb{R}^{B\times L\times C}$ is divided into
$N=L/p$ non-overlapping patches of length $p$ and projected by a shared
linear layer $\operatorname{Embed}:\mathbb{R}^{p}\rightarrow\mathbb{R}^{d}$:
\begin{equation}
h=\operatorname{Embed}(\operatorname{Patch}(\tilde{X}))
\in\mathbb{R}^{B\times C\times N\times d}.
\label{eq:patch_embed}
\end{equation}

\subsection{Phase-Conditioned Temporal Mixing}

The temporal representation is obtained using $M$ lightweight mixer blocks
that alternate temporal mixing across patches and feature mixing within each
patch, following TSMixer~\citep{chen2023tsmixer}. Unlike standard mixers,
both transformations are conditioned on the forecast-origin phase $\psi$
using FiLM~\citep{perez2017filmvisualreasoninggeneral}:
\begin{equation}
\operatorname{FiLM}(Z,\psi)
=
Z\odot(1+\gamma(\psi))+\beta(\psi),
\qquad
[\gamma;\beta]=\operatorname{MLP}(\psi).
\label{eq:film}
\end{equation}
The modulation parameters are zero-initialized, making the initial
transformation an identity. Each block is then
\begin{align}
h &\leftarrow h+
\operatorname{RRF}\!\left(\operatorname{FiLM}(\operatorname{LN}(h),\psi)\right),
\label{eq:token_mix}\\
h &\leftarrow h+
\operatorname{MLP}_{\mathrm{ch}}\!\left(
\operatorname{FiLM}(\operatorname{LN}(h),\psi)\right).
\label{eq:channel_mix}
\end{align}
Thus, parameters are shared across forecasting instances while their
effective transformations vary with forecast-origin phase.

\paragraph{Rhythm-aware relative attention (RRF).}
RRF provides a circular relative-position prior over the $N$ patches. For
the FiLM-modulated representation $Z$, multi-head queries, keys, and values
are obtained by a shared linear projection. For patches $i$ and $j$, the
circular distance is
\begin{equation}
\gamma_{ij}
=
\min\big((i-j)\bmod N,\,(j-i)\bmod N\big),
\label{eq:circular_dist}
\end{equation}
which is converted into a learnable smooth decay:
\begin{equation}
S_{ij}
=
\frac{1}{1+\exp(a(\gamma_{ij}-b))}
+
\frac{\exp(-\gamma_{ij})}{1+\exp(ab)}.
\label{eq:smooth_decay}
\end{equation}
The resulting bias is incorporated into the attention logits:
\begin{equation}
A=
\operatorname{softmax}\!\left(
\frac{QK^\top}{\sqrt{d_h}}+\log S\right),
\qquad
\operatorname{RRF}(Z)=\operatorname{Proj}(AV),
\label{eq:rrf}
\end{equation}
where $a$ and $b$ are learnable and $d_h$ is the per-head dimension.
RRF operates over patches within the look-back window, while longer-period
seasonality is handled by the cyclic decomposition.

The circular distance $\gamma_{ij}$ is computed over the $N$ patches within
the look-back window, and is therefore approximate when the window spans
only part of a full cycle (e.g., $L{=}96$ against $\mathcal{P}{=}288$ on
PEMS or $\mathcal{P}{=}144$ on Weather). The learned decay parameters $a$
and $b$ adapt the strength of the prior per dataset, so the bias acts as a
soft preference that the query--key product can override when non-cyclic
structure is present. As detailed in Appendix~\ref{app:P_sensitivity}, a bias-only ablation confirms that the attention mechanism itself accounts for most of RRF's benefit, while the circular prior provides a smaller, dataset-dependent contribution.

\subsection{Efficient Cross-Channel Coupling}

The mixer blocks process each channel independently. To recover
cross-variable dependencies without the quadratic cost of dense channel attention, PhiMixer introduces two complementary coupling mechanisms: STARPool and PILCM. STARPool first aggregates information across channels, producing an updated representation. PILCM is then applied to the patch-averaged representation of this updated output.

Let $\bar h$ denote the patch-averaged representation of the input $h$:
\begin{equation}
\bar{h}
=
\frac{1}{N}\sum_{n=1}^{N}h_{:,:,n,:}
\in\mathbb{R}^{B\times C\times d}.
\label{eq:patch_pool}
\end{equation}
STARPool then produces an updated patch representation
\begin{equation}
\hat h = h + \mathrm{Broadcast}_N\!\left(\mathrm{STAR}(\bar h)\right),
\end{equation}
where $\mathrm{Broadcast}_N$ restores the patch dimension. PILCM operates on the patch-averaged form of this updated representation,
\begin{equation}
\bar h' = \frac{1}{N}\sum_{n=1}^{N}\hat h_{:,:,n,:},
\end{equation}
and is added back to $\hat h$. Both STARPool and PILCM include the pooled term $\bar h$ (or $\bar h'$) as an internal residual; broadcasting is applied to $\hat h$, not to $\bar h$ again, so the pooled mean is not double-counted.

\paragraph{STAR-style aggregation.}
We adopt the aggregate--redistribute principle of STAR in SOFTS
\citep{han2024softsefficientmultivariatetime}. A global representation is
formed by aggregating information across channels and is subsequently fused
with each channel representation:

\begin{equation}
\operatorname{STAR}(\bar{h})
=
\bar{h}
+
\sigma(g_s) \cdot
\operatorname{MLP}_{\mathrm{fuse}}
\left(
\left[
\bar{h},
\operatorname{mean}_{c}
\big(\operatorname{MLP}_{\mathrm{core}}(\bar{h})\big)
\right]
\right).
\label{eq:starpool}
\end{equation}

Here, $\operatorname{mean}_{c}$ averages over the channel dimension,
$\operatorname{MLP}_{\mathrm{core}}$ is a two-layer MLP producing a shared
global context, $\operatorname{MLP}_{\mathrm{fuse}}$ is a single linear layer fusing channel and global features, and $\sigma(g_s)$ is a learnable scalar gate. The resulting representation is broadcast across the patch dimension and added to $h$.


\paragraph{Phase-Informed Low-Rank Channel Mixer.}
PILCM is the central cross-channel component of PhiMixer. Given the
forecast-origin phase $\psi$, $W_p^{\downarrow}\in\mathbb{R}^{d\times r}$,
$W_p^{\uparrow}\in\mathbb{R}^{r\times d}$, and $r\ll d$, it generates phase-dependent low-rank
projection operators
\begin{equation}
D(\psi)=\sum_p\psi_pW_p^\downarrow,\qquad
U(\psi)=\sum_p\psi_pW_p^\uparrow .
\end{equation}
For the patch-averaged representation $\bar h'$, we compute
\begin{equation}
Z=\bar h'D(\psi),\qquad
\bar Z=\frac{1}{C}\sum_c Z_{:,c,:},
\end{equation}
and
\begin{equation}
\operatorname{PILCM}(\bar h',\psi)
=\bar h'+\sigma(g_p)(Z+\bar Z)U(\psi).
\end{equation}
Thus, phase dynamically controls cross-channel information sharing while
the rank-$r$ bottleneck avoids explicit $C\times C$ interactions, with
$O(Cdr+CNd)$ computation.
\subsection{Dual-Path Prediction}

The processed representation is flattened and passed through dropout before
two complementary prediction paths. The nonlinear path uses the learned
representation,
\begin{equation}
y_{\mathrm{nl}}=W_{\mathrm{head}}\operatorname{vec}(h),
\end{equation}
while the linear path directly forecasts from the de-seasonalized input,
\begin{equation}
y_{\mathrm{lin}}=W_{\mathrm{skip}}\tilde{X}_c.
\end{equation}
Their outputs are combined through a learnable gate:
\begin{equation}
\hat{Y}
=
\operatorname{RevIN}^{-1}
\left(
\left[
y_{\mathrm{lin}}+
d_{\mathrm{nl}}\sigma(\alpha)y_{\mathrm{nl}}
\right]^{\top}
+m_{t_0}
\right),
\label{eq:prediction}
\end{equation}
where $d_{\mathrm{nl}}$ is a stochastic path-drop mask during training and
equals one at inference. The linear path provides a direct forecasting route,
while the nonlinear path captures higher-order dependencies from the
phase-conditioned representation.


\subsection{Training Objective}

PhiMixer is trained end-to-end with a composite objective combining
pointwise forecasting accuracy with decomposition, spectral, and
cross-channel consistency:
\begin{equation}
\mathcal{L}
=
\mathcal{L}_{\mathrm{bal}}
+\lambda_{\mathrm{DB}}\mathcal{L}_{\mathrm{DB}}
+\lambda_{\mathrm{F}}\mathcal{L}_{\mathrm{FreDF}}
+\lambda_{\mathrm{C}}\mathcal{L}_{\mathrm{CCC}}.
\end{equation}
Here, $\mathcal{L}_{\mathrm{bal}}$ is the balanced forecasting loss, while
the auxiliary terms enforce decomposition, frequency-domain, and
cross-channel consistency. The frequency-domain term follows FreDF
\citep{wang2025fredf}. Full definitions are provided in
Appendix~\ref{app:losses}.

\section{Experiments}  \label{sec4}
This section presents the evaluation of PhiMixer on 12 LTSF  benchmark datasets that span a variety of domains, such as electricity, weather, finance, and traffic. More details of the datasets, baselines, and implementation are given in Appendix \ref{app:implementation}.

\subsection{Long-Term Forecasting Results}
We evaluate PhiMixer on 12 standard long-term forecasting benchmarks using
$L=96$. Tables~\ref{tab:main_avg} and
\ref{tab:pems_avg} report results averaged across prediction horizons. Across the eight main benchmarks, PhiMixer achieves its strongest performance on ETTm1, ETTm2, and ECL, obtaining the best average MSE/MAE on these datasets. It remains competitive on ETTh1, ETTh2, Weather, and Exchange, while Traffic remains challenging due to its strong spatial cross-channel dependencies. Compared to CycleNet---the closest periodic-modeling baseline, which we reproduce under the identical protocol---PhiMixer achieves lower errors on the majority of the benchmarks (e.g., ETTh1 0.433 vs.\ 0.450, ECL 0.152 vs.\ 0.189), confirming the benefit of conditioning transformations on the forecast-origin phase. On the four PEMS benchmarks, PhiMixer achieves
the best average results on PEMS03, PEMS07, and PEMS08 and remains competitive on PEMS04. Averaged across PEMS03/04/07/08, PhiMixer achieves an aggregate MSE/MAE of 0.139/0.242. Overall, the results demonstrate that PhiMixer provides competitive long-term forecasting accuracy, obtaining these results with a parameter footprint roughly 2–10× smaller than several competitive baselines.

\begin{table*}[t]
\centering
\caption{Long-term forecasting results averaged over four prediction horizons 
$H\in\{96,192,336,720\}$. Best results are shown in \textcolor{red}{red}
and second-best in \textcolor{blue}{blue}. Full results can be found in Appendix \ref{app:fullresults}.}
\label{tab:main_avg}
\scriptsize
\setlength{\tabcolsep}{0.9pt} 
\renewcommand{\arraystretch}{1}

\resizebox{\textwidth}{!}{%
\begin{tabular}{l|c c|c c|c c|c c|c c|c c|c c|c c|c c|c c}
\toprule
& \multicolumn{2}{c|}{PhiMixer}
& \multicolumn{2}{c|}{OLinear}
& \multicolumn{2}{c|}{TimeM.++}
& \multicolumn{2}{c|}{CycleNet}
& \multicolumn{2}{c|}{Time-o1}
& \multicolumn{2}{c|}{GCMNet}
& \multicolumn{2}{c|}{SEG-MOE}
& \multicolumn{2}{c|}{SOFTS}
& \multicolumn{2}{c|}{TexFilter}
& \multicolumn{2}{c}{PatchTST} \\
\cmidrule(lr){2-3}
\cmidrule(lr){4-5}
\cmidrule(lr){6-7}
\cmidrule(lr){8-9}
\cmidrule(lr){10-11}
\cmidrule(lr){12-13}
\cmidrule(lr){14-15}
\cmidrule(lr){16-17}
\cmidrule(lr){18-19}
\cmidrule(lr){20-21}
Dataset
& MSE & MAE
& MSE & MAE
& MSE & MAE
& MSE & MAE
& MSE & MAE
& MSE & MAE
& MSE & MAE
& MSE & MAE
& MSE & MAE
& MSE & MAE \\
\midrule

ETTh1
& 0.433 & \textcolor{blue}{\textbf{0.427}}
& \textcolor{blue}{\textbf{0.424}} & \textcolor{red}{\textbf{0.424}}
& \textcolor{red}{\textbf{0.418}} & 0.432
& 0.450 & 0.438
& 0.431 & 0.429
& 0.445 & 0.443
& 0.473 & 0.443
& 0.449 & 0.443
& 0.441 & 0.439
& 0.453 & 0.446 \\
\midrule

ETTh2
& \textcolor{blue}{\textbf{0.356}} & \textcolor{blue}{\textbf{0.384}}
& 0.367 & 0.389
& \textcolor{red}{\textbf{0.339}} & \textcolor{red}{\textbf{0.380}}
& 0.377 & 0.402
& 0.359 & 0.388
& 0.376 & 0.401
& 0.401 & 0.416
& 0.373 & 0.400
& 0.383 & 0.407
& 0.385 & 0.410 \\
\midrule

ETTm1
& \textcolor{red}{\textbf{0.359}} & \textcolor{red}{\textbf{0.377}}
& 0.374 & \textcolor{red}{\textbf{0.377}}
& \textcolor{blue}{\textbf{0.368}} & \textcolor{blue}{\textbf{0.378}}
& 0.380 & 0.398
& 0.379 & 0.393
& 0.389 & 0.403
& 0.438 & 0.419
& 0.393 & 0.402
& 0.391 & 0.401
& 0.396 & 0.406 \\
\midrule

ETTm2
& \textcolor{red}{\textbf{0.254}} & \textcolor{red}{\textbf{0.302}}
& 0.270 & \textcolor{blue}{\textbf{0.314}}
& 0.269 & 0.320
& \textcolor{blue}{\textbf{0.267}} & 0.315
& 0.272 & 0.317
& 0.274 & 0.319
& 0.312 & 0.348
& 0.287 & 0.323
& 0.285 & 0.328
& 0.287 & 0.330 \\
\midrule

ECL
& \textcolor{red}{\textbf{0.152}} & \textcolor{red}{\textbf{0.243}}
& \textcolor{blue}{\textbf{0.159}} & \textcolor{blue}{\textbf{0.248}}
& 0.165 & 0.253
& 0.189 & 0.278
& 0.170 & 0.260
& 0.170 & 0.265
& 0.250 & 0.323
& 0.174 & 0.264
& 0.172 & 0.268
& 0.189 & 0.276 \\
\midrule

Weather
& \textcolor{blue}{\textbf{0.231}} & \textcolor{red}{\textbf{0.255}}
& 0.237 & \textcolor{blue}{\textbf{0.260}}
& \textcolor{red}{\textbf{0.226}} & 0.262
& 0.243 & 0.272
& 0.241 & 0.280
& 0.248 & 0.278
& 0.266 & 0.283
& 0.255 & 0.278
& 0.239 & 0.272
& 0.256 & 0.279 \\
\midrule

Exchange
& 0.369 & \textcolor{red}{\textbf{0.399}}
& \textcolor{red}{\textbf{0.355}} & \textcolor{red}{\textbf{0.399}}
& \textcolor{blue}{\textbf{0.357}} & 0.409
& 0.374 & 0.409
& \textcolor{blue}{\textbf{0.357}} & 0.405
& 0.358 & \textcolor{blue}{\textbf{0.403}}
& -- & --
& -- & --
& 0.388 & 0.419
& 0.366 & 0.404 \\
\midrule

Traffic
& 0.467 & 0.293
& 0.451 & \textcolor{red}{\textbf{0.247}}
& \textcolor{blue}{\textbf{0.416}} & \textcolor{blue}{\textbf{0.264}}
& 0.512 & 0.324
& 0.419 & 0.280
& 0.447 & 0.281
& 0.531 & 0.330
& \textcolor{red}{\textbf{0.409}} & \textcolor{blue}{\textbf{0.267}}
& 0.462 & 0.310
& 0.454 & 0.286 \\

\bottomrule
\end{tabular}}
\end{table*}

\begin{table*}
\centering
\caption{Average PEMS forecasting performance over
$H\in\{12,24,48,96\}$. Best results are shown in \textcolor{red}{red}
and second-best in \textcolor{blue}{blue}. Full results can be found in Appendix \ref{app:fullresults}.}
\label{tab:pems_avg}
\scriptsize
\setlength{\tabcolsep}{1.6pt}
\renewcommand{\arraystretch}{1}

\resizebox{\textwidth}{!}{%
\begin{tabular}{l|c c|c c|c c|c c|c c|c c|c c|c c|c c|c c|c c}
\toprule
& \multicolumn{2}{c|}{PhiMixer}
& \multicolumn{2}{c|}{TimeM.++}
& \multicolumn{2}{c|}{MSTN-Tra.}
& \multicolumn{2}{c|}{MSTN-BiL.}
& \multicolumn{2}{c|}{CycleNet}
& \multicolumn{2}{c|}{M.TCN}
& \multicolumn{2}{c|}{TSMixer}
& \multicolumn{2}{c|}{TimeMixer}
& \multicolumn{2}{c|}{FITS}
& \multicolumn{2}{c|}{DLinear}
& \multicolumn{2}{c}{PatchTST} \\
\cmidrule(lr){2-3}
\cmidrule(lr){4-5}
\cmidrule(lr){6-7}
\cmidrule(lr){8-9}
\cmidrule(lr){10-11}
\cmidrule(lr){12-13}
\cmidrule(lr){14-15}
\cmidrule(lr){16-17}
\cmidrule(lr){18-19}
\cmidrule(lr){20-21}
\cmidrule(lr){22-23}
Dataset
& MSE & MAE
& MSE & MAE
& MSE & MAE
& MSE & MAE
& MSE & MAE
& MSE & MAE
& MSE & MAE
& MSE & MAE
& MSE & MAE
& MSE & MAE
& MSE & MAE \\
\midrule

PEMS03
& \textcolor{red}{\textbf{0.117}} & \textcolor{red}{\textbf{0.227}}
& 0.165 & 0.263
& 0.156 & 0.257
& 0.167 & 0.272
& \textcolor{blue}{\textbf{0.146}} & \textcolor{blue}{\textbf{0.252}}
& 0.408 & 0.419
& 0.162 & 0.281
& 0.167 & 0.267
& 0.489 & 0.465
& 0.278 & 0.375
& 0.180 & 0.291 \\
\midrule

PEMS04
& 0.127 & 0.242
& 0.136 & 0.251
& \textcolor{red}{\textbf{0.115}} & \textcolor{red}{\textbf{0.223}}
& \textcolor{blue}{\textbf{0.125}} & \textcolor{blue}{\textbf{0.234}}
& 0.166 & 0.273
& 0.488 & 0.471
& 0.136 & 0.254
& 0.185 & 0.287
& 0.531 & 0.489
& 0.295 & 0.388
& 0.195 & 0.307 \\
\midrule

PEMS07
& \textcolor{red}{\textbf{0.133}} & \textcolor{red}{\textbf{0.233}}
& 0.152 & 0.258
& 0.149 & \textcolor{blue}{\textbf{0.237}}
& 0.187 & 0.263
& \textcolor{blue}{\textbf{0.141}} & 0.245
& 0.304 & 0.374
& 0.150 & 0.251
& 0.181 & 0.271
& 0.500 & 0.472
& 0.329 & 0.395
& 0.211 & 0.303 \\
\midrule

PEMS08
& \textcolor{red}{\textbf{0.180}} & \textcolor{red}{\textbf{0.265}}
& 0.200 & 0.279
& 0.318 & 0.322
& 0.348 & 0.348
& \textcolor{blue}{\textbf{0.193}} & \textcolor{blue}{\textbf{0.274}}
& 0.510 & 0.479
& 0.225 & 0.305
& 0.226 & 0.299
& 0.534 & 0.487
& 0.379 & 0.416
& 0.280 & 0.321 \\

\bottomrule
\end{tabular}}
\end{table*}

\begin{table}
\centering
\scriptsize
\caption{Ablation results averaged across forecasting horizons ($H \in \{96,192,336,720\}$ for ETTh, $H \in \{12,24,48,96\}$ for PEMS). \textcolor{red}{\textbf{Red}}: 1st rank, \textcolor{blue}{\textbf{Blue}}: 2nd rank. STARP: STARPool, CyclicM: CyclicMean, P.: Phase. Full results are given in Appendix \ref{app:ablation}.}
\label{tab:ablation_avg}
\setlength{\tabcolsep}{2pt}
\begin{tabular}{@{}l|c|c|c|c|c|c|c|c|c@{}}
\toprule
Dataset & Full Model & w/o PILCM & w/o FiLM & w/o STARP & w/o RRF & w/o CyclicM & w/o P.in PILCM & w/o P.in FiLM & w/o Phase \\
& MSE MAE & MSE MAE & MSE MAE & MSE MAE & MSE MAE & MSE MAE & MSE MAE & MSE MAE & MSE MAE \\
\midrule
ETTh1 & \textcolor{red}{\textbf{0.433}} \textcolor{red}{\textbf{0.427}} & 0.449 0.441 & 0.444 0.437 & 0.443 0.436 & 0.455 0.440 & \textcolor{blue}{\textbf{0.438}} \textcolor{blue}{\textbf{0.434}} & 0.445 0.438 & 0.443 0.437 & 0.446 0.440 \\
\midrule
ETTh2 & \textcolor{red}{\textbf{0.356}} \textcolor{red}{\textbf{0.384}} & 0.374 0.401 & 0.372 0.399 & \textcolor{blue}{\textbf{0.369}} \textcolor{blue}{\textbf{0.395}} & 0.371 0.398 & \textcolor{blue}{\textbf{0.369}} 0.397 & 0.371 0.398 & 0.370 0.397 & 0.373 0.398 \\
\midrule
PEMS03 & \textcolor{red}{\textbf{0.117}} \textcolor{red}{\textbf{0.227}} & 0.121 0.232 & 0.131 0.241 & \textcolor{blue}{\textbf{0.118}} \textcolor{blue}{\textbf{0.228}} & 0.123 0.233 & 0.128 0.238 & 0.119 0.230 & 0.124 0.234 & 0.160 0.265 \\
\midrule
PEMS04 & \textcolor{red}{\textbf{0.127}} \textcolor{red}{\textbf{0.242}} & 0.136 0.251 & 0.148 0.262 & \textcolor{blue}{\textbf{0.131}} \textcolor{blue}{\textbf{0.244}} & 0.133 0.246 & 0.148 0.262 & 0.132 0.246 & 0.140 0.253 & 0.196 0.296 \\
\bottomrule
\end{tabular}
\end{table}

The three phase-only columns of Table~\ref{tab:ablation_avg} --- \textit{w/o P.\ in FiLM}, \textit{w/o P.\ in PILCM}, and
\textit{w/o Phase} --- isolate the contribution of phase conditioning from the architecture itself. On all four evaluated datasets the full model with
joint conditioning achieves the lowest error, and removing phase from both modules produces the largest degradation among the phase variants (e.g., ETTh1 $0.433 \rightarrow
0.446$; PEMS04 $0.127 \rightarrow 0.196$). This confirms that phase conditions both the temporal and cross-channel transformations and that the two phase contributions are complementary and, on PEMS, super-additive.

\subsection{Component and Phase Ablation Study}
\label{sec:Ablation}

We systematically evaluated eight ablation variants across ETTh1, ETTh2, PEMS03, and PEMS04. In each \textit{w/o} variant, the indicated \textbf{component or phase-conditioning} input is removed: PILCM, FiLM, STARPool, RRF, CyclicMean, phase in PILCM, phase in FiLM, or phase in both PILCM and FiLM. Table~\ref{tab:ablation_avg}
reports results averaged across forecasting horizons.

On the ETTh datasets, RRF and PILCM show the most consistent contributions. Replacing the RRF attention module with a two-layer MLP token mixer increases average MSE from $0.433$ to $0.455$ on ETTh1
(+5.1\%) and from $0.356$ to $0.371$ on ETTh2 (+4.2\%). Removing PILCM increases MSE to $0.449$ (+3.7\%) and $0.374$ (+5.1\%), respectively.
The detailed per-horizon results further show that RRF can produce larger degradations at individual horizons, reaching a $7.3\%$ increase on ETTh1
at $H=720$. Removing phase conditioning from PILCM and FiLM also degrades performance, with ETTh1 MSE increasing from $0.433$ to $0.445$ (+2.8\%)
and $0.443$ (+2.3\%), respectively. Removing phase from both modules increases MSE to $0.446$ (+3.0\%) on ETTh1 and $0.373$ (+4.8\%) on ETTh2. These results indicate that phase conditioning provides additional benefits
beyond the individual module architectures.

On the PEMS datasets, the relative contribution of the components becomes more pronounced and dataset-dependent. RRF removal increases average MSE from $0.117$ to $0.123$ (+5.1\%) on PEMS03 and from $0.127$ to $0.133$ (+4.7\%) on PEMS04. CyclicMean has a larger effect on the traffic datasets: removing it increases average MSE by $9.4\%$ on PEMS03 and $16.5\%$ on
PEMS04. FiLM is also important, with average MSE increases of $12.0\%$ and
$16.5\%$, respectively, when it is removed. The detailed per-horizon
results show even larger degradations at $H=96$, reaching $16.0\%$ on
PEMS03 and $23.5\%$ on PEMS04 for FiLM removal.

Phase conditioning has a particularly strong effect on the PEMS datasets.
Removing phase from both PILCM and FiLM increases average MSE from $0.117$
to $0.160$ (+36.8\%) on PEMS03 and from $0.127$ to $0.196$ (+54.3\%) on
PEMS04. In contrast, removing phase from only PILCM or only FiLM produces
smaller degradations: on PEMS04, average MSE increases to $0.132$ (+3.9\%)
and $0.140$ (+10.2\%), respectively. This indicates that the \textit{phase signal
is most effective when it is jointly used to condition multiple forecasting
transformations rather than being confined to a single module}. 

Overall, the ablations support a complementary role for rhythm-aware attention, phase-conditioned transformation, and periodic decomposition.
RRF and PILCM provide consistent gains across the evaluated datasets, while FiLM and CyclicMean become particularly important for the PEMS benchmarks.
STARPool has a comparatively smaller and more variable effect. Most importantly, the large degradation caused by removing phase conditioning
from both FiLM and PILCM demonstrates that the benefit of phase is not limited to representing periodic structure; using forecast-origin phase to
actively condition the forecasting transformations is an important part of PhiMixer. To isolate the mechanism, we compare against a variant that
concatenates $\psi(t_0)$ to the patch embeddings (FiLM off, PILCM phase-free). Conditioning gives lower MSE than concatenation across all tested
datasets, with the gap growing with horizon on PEMS
(Appendix~\ref{sec:phase_ablation}).

\subsection{Sensitivity Analysis}
\label{sec:P_sensitivity_main}

We examine how sensitive PhiMixer is to the phase period
$\mathcal{P}$. We vary $\mathcal{P}$ by $\pm 2$ and $\pm 4$ steps around its sampling-derived value on ETTh1, ETTh2, Weather, PEMS03, and PEMS04. Sensitivity scales with the strength of daily periodicity:
on ETTh1 (weak periodicity), varying $\mathcal{P}$ by $\pm 4$ steps changes MSE by less than $0.4\%$; on ETTh2 (moderate periodicity), a U-shaped trend appears with minimum at the default value and $\pm 4$
steps cost $1.1$--$1.5\%$ MSE; on Weather (strong periodicity), $\pm
4$ steps cost $5.2$--$5.7\%$ MSE. In all five datasets, the
sampling-derived $\mathcal{P}$ is optimal or within noise of the optimum. On the main benchmarks (ETTh1, ETTh2, and Weather), even a
$\pm 4$-step shift costs at most $6\%$ MSE; on the PEMS benchmarks, where the daily cycle is sharpest, sensitivity is much larger. We also examined sensitivity to $K$, $r$, and $p$ across all five datasets; differences across values were small on ETTh1, ETTh2, and Weather, and somewhat larger on the PEMS benchmarks, with the default settings providing a favorable balance of accuracy and parameter count. Appendix~\ref{app:P_sensitivity} provides the full analysis.

\subsection{Effect of Loss Components}

\begin{table*}
\centering
\caption{Effect of progressively adding loss components on ETTh1, ETTm2,
PEMS03, and PEMS04 at $H{=}96$. }
\label{tab:loss_ablation}
\scriptsize
\setlength{\tabcolsep}{4pt}
\begin{tabular}{l|c|c|c|c|c|c|c|c}
\toprule
\multicolumn{1}{c}{} &
\multicolumn{2}{c}{\textbf{ETTh1}} &
\multicolumn{2}{c}{\textbf{ETTm2}} &
\multicolumn{2}{c}{\textbf{PEMS03}} &
\multicolumn{2}{c}{\textbf{PEMS04}} \\
\cmidrule(lr){2-3}\cmidrule(lr){4-5}\cmidrule(lr){6-7}\cmidrule(lr){8-9}
\textbf{Loss Components} & \textbf{MSE} & \textbf{Imp.} &
\textbf{MSE} & \textbf{Imp.} & \textbf{MSE} & \textbf{Imp.} &
\textbf{MSE} & \textbf{Imp.} \\
\midrule
MSE only (baseline) & 0.371 & --- & 0.151 & --- & 0.193 & --- & 0.201 & --- \\
+ DB & 0.368 & 0.81 & 0.149 & 1.32 & 0.191 & 1.04 & 0.199 & 0.99 \\
+ FreDF & 0.367 & 0.27 & 0.148 & 0.67 & 0.190 & 0.52 & 0.198 & 0.50 \\
+ CCC (Full loss) & \textbf{0.365} & \textbf{0.54} &
\textbf{0.147} & \textbf{0.68} & \textbf{0.188} & \textbf{1.05} &
\textbf{0.196} & \textbf{1.01} \\
\midrule
\textbf{Total improvement (\%)} & & \textbf{1.62} & & \textbf{2.65} &
& \textbf{2.59} & & \textbf{2.49} \\
\bottomrule
\end{tabular}
\end{table*}
    
    We further examine the contribution of the composite training objective by
progressively adding its loss components on ETTh1, ETTm2, PEMS03, and PEMS04 at $H{=}96$. Starting from the standard MSE loss, we sequentially introduce the decomposition-balancing (DB), frequency-domain (FreDF), and
cross-channel correlation consistency (CCC) terms. DB encourages consistency between the predicted and decomposed components, FreDF promotes agreement in the frequency domain, and CCC preserves cross-channel dependencies.
As shown in Table~\ref{tab:loss_ablation}, each loss component provides a consistent incremental improvement across datasets. On ETTh1, adding DB reduces MSE by $0.81\%$, followed by another $0.27\%$ improvement with FreDF and $0.54\%$ with CCC, resulting in a total reduction of $1.62\%$ relative to the MSE-only baseline. On ETTm2, the corresponding incremental improvements are $1.32\%$, $0.67\%$, and $0.68\%$, yielding a total improvement of $2.65\%$. On the PEMS traffic benchmarks, the auxiliary losses provide larger gains: total reductions of $2.59\%$ on PEMS03 and $2.49\%$ on PEMS04. Notably, on PEMS03 and PEMS04 the CCC loss contributes
a single-step improvement comparable to the first auxiliary loss (DB), consistent with the strong cross-sensor correlations present in urban traffic data. These results indicate that the auxiliary objectives provide complementary supervision beyond the pointwise MSE objective. The ablation (``Architecture vs.\ composite loss'') in Appendix~\ref{app:P_sensitivity} shows that both the architecture and the loss contribute, with the architecture contributing more, and combining them is best.

\subsection{Efficiency Analysis}

\begin{table}[t]
\centering
\scriptsize
\caption{Complexity and parameter comparison between PhiMixer and representative SOTA forecasters, at the common ETTh1 configuration ($C{=}7$, $L{=}96$, $H{=}96$). Ratio is relative to PhiMixer ($\sim$126K). \textcolor{red}{Red}: more parameters;
\textcolor{blue}{Blue}: fewer parameters. Full details in Appendix \ref{sec:complexity_analysis}}
\label{tab:PhiMixer_complexity_sota}
\begin{tabular}{l|l|c|c|c}
\toprule
\textbf{Model} & \textbf{Complexity} & \textbf{H Scaling} & \textbf{Params} & \textbf{Ratio} \\
\midrule

CycleNet        & $\mathcal{O}(L\cdot C)$                                 & $\mathcal{O}(H)$   & $\sim$65K   & $\downarrow$ \textcolor{blue}{0.52$\times$} \\
ModernTCN       & $\mathcal{O}(L\cdot C)$                                 & $\mathcal{O}(H)$   & $\sim$100K  & $\downarrow$ \textcolor{blue}{0.79$\times$} \\
PatchTST     & $\mathcal{O}(CL^{2}+CH)$                & $\mathcal{O}(H)$     & $\sim$300K & $\uparrow$ \textcolor{red}{2.38$\times$} \\
Time-o1      & $\mathcal{O}(m\cdot H^{2})$             & $\mathcal{O}(H^{2})$ & $\sim$290K & $\uparrow$ \textcolor{red}{2.30$\times$} \\
TimeMixer++  & $\mathcal{O}(M\!\cdot\! C\!\cdot\! K\!\cdot\!(Lf+pf))$ & $\mathcal{O}(H)$ & $\sim$647K & $\uparrow$ \textcolor{red}{5.13$\times$} \\
OLinear      & $\mathcal{O}(T\cdot C+C\cdot d)$        & $\mathcal{O}(H)$     & $\sim$1.3M & $\uparrow$ \textcolor{red}{10.32$\times$} \\
\textbf{PhiMixer} & $\mathcal{O}\big(C L d + C N^{2} d + C N d(d + H + 1) + C d^{2} + C d r + C L H\big)$ & $\mathcal{O}(H)$ & $\sim$126K & 1.00$\times$ \\
\bottomrule
\end{tabular}
\end{table}

PhiMixer is designed to scale efficiently with both sequence length and the
number of channels. Patching reduces the temporal dimension from $L$ to
$N=L/p$, so rhythm-aware attention operates on $N$ patch tokens with
$\mathcal{O}(CN^{2}d)$ complexity rather than on the full sequence. With
$p=16$, the quadratic temporal term is reduced by a factor of $p^{2}=256$.
More importantly, PILCM avoids explicit $C\times C$ channel interactions by
using a rank-$r$ bottleneck, requiring $\mathcal{O}(Cdr+CNd)$ computation.
Thus, the channel-dependent computation of PhiMixer scales linearly with $C$. To validate this across datasets, increasing the number of channels from $C=7$ to $C=883$
increases GPU latency by only $1.32\times$ (1.91--2.52 ms), empirically
supporting the intended near-linear channel scaling (Refer to Appendix \ref{sec:inference_latency}).

The parameter footprint is also compact. Most mixer parameters are shared
across channels, while only the cyclic tables and RevIN parameters introduce
additional channel-dependent parameters. At the common ETTh1 configuration
($C=7$, $L=H=96$), PhiMixer requires approximately $126$K parameters.
Table~\ref{tab:PhiMixer_complexity_sota} compares its computational scaling
and parameter footprint with representative forecasting models. PhiMixer is
larger than the simplest linear and decomposition baselines, but substantially
smaller than several recent models while retaining phase-conditioned temporal
and cross-channel modeling (Refer to  Appendix \ref{sec:complexity_analysis}).

\section{Conclusion}

We presented PhiMixer, a lightweight multivariate forecasting framework built around forecast-origin phase conditioning. By using phase to modulate temporal
and cross-channel transformations, PhiMixer combines periodic decomposition, rhythm-aware attention, phase-conditioned low-rank channel mixing, and dual-path prediction within a compact architecture. Experiments on 12 standard benchmarks demonstrate competitive forecasting
performance, with particularly strong results on several ETT, ECL, and PEMS datasets while maintaining a lightweight computational footprint. Ablation
studies further show that phase conditioning provides meaningful gains, particularly on PEMS, while PILCM contributes consistently across datasets and the RRF attention mechanism provides the primary benefit over its circular prior. Overall, the results demonstrate that forecast-origin phase can serve as an effective conditioning signal for long-term time-series forecasting without
substantial computational overhead. Future work will explore phase-conditioned modeling for imputation, classification, and cross-domain time-series pre-training.

\section*{Data and Code Availability}
The datasets employed in this study are all publicly available from their
original sources. They are referenced throughout the paper and described in
Appendix~\ref{Benchmarkdata}. The source code, dataset preprocessing scripts,
and evaluation scripts are released upon publication.

\section*{Competing Interests}
The authors declare no conflict of interest.

\section*{AI Use Statement}
AI tools were used for grammar checking and formatting only.

\section*{Ethics Statement}
This work uses only publicly available, non-personal time-series datasets and does not involve human subjects, personal data, or sensitive information. The proposed method is intended for general time-series forecasting and does not present foreseeable ethical concerns.

\section*{Reproducibility Statement}
Dataset splits, hyperparameters, and evaluation protocols are described in Appendix~\ref{app:implementation}. Full per-horizon results are
provided in Appendix~\ref{app:fullresults}.

\bibliography{iclr2027_conference}
\bibliographystyle{iclr2027_conference}

\appendix

\section{Architectural Design and Rationale}
\label{app:architectural_design}

\subsection{How is PhiMixer Different from Prior Works?} \label{howis}

The field of multivariate time series forecasting is conventionally organized around three channel interaction strategies—Channel Independence (CI), Channel Dependence (CD), and Channel Partiality (CP) approaches~\citep{qiu2025comprehensivesurveydeeplearning}—as summarized in Table~\ref{tab:channel}. These strategies specify how a model encodes and exploits inter-variable dependencies across the $C$ channels of a multivariate signal.

\textbf{CI.} CI methods such as DLinear~\citep{zeng2022transformerseffectivetimeseries} and PatchTST~\citep{nie2023timeseriesworth64} process each variable independently using lightweight temporal operators such as linear layers or multilayer perceptrons. Their advantage lies in linear channel cost $\mathcal{O}(C)$ and efficient temporal complexity $\mathcal{O}(L)$, though this comes at the expense of discarding cross-channel structure.

\textbf{CD.} CD approaches such as iTransformer~\citep{liu2024itransformerinvertedtransformerseffective} and OLinear~\citep{yue2025olinear}, whose Cross-Series Learner explicitly models multivariate dependencies through a normalized linear layer, capture inter-variable correlation directly. While attention- and graph-based CD variants offer comprehensive feature coupling, they typically incur high computational cost—$\mathcal{O}(C^2)$ or $\mathcal{O}(L^2)$—which limits scalability and latency.

\textbf{CP.} CP models such as MCformer~\citep{10533212} map the channel dimension into a low-rank latent space before applying interaction, thereby avoiding the full $\mathcal{O}(C^2)$ cost of CD models. Although channel-efficient, these models often impose simplified temporal assumptions, reducing their ability to capture multi-scale dynamics.

Existing state-of-the-art systems illustrate these trade-offs. CI-based PatchTST~\citep{nie2023timeseriesworth64} relies on fixed patch-based tokenization; LLM-derived approaches such as LLM4TS~\citep{10.1145/3719207} and TIME-LLM~\citep{jin2024timellmtimeseriesforecasting} depend on frozen backbone architectures; CD-based TimesNet~\citep{wu2023timesnettemporal2dvariationmodeling} employs fixed frequency priors; and CP-based MCformer~\citep{10533212} attains efficiency through partial channel blending. TimeMixer++~\citep{wang2025timemixergeneraltimeseries} adopts multi-resolution imaging, and OLinear~\citep{yue2025olinear} achieves efficiency through orthogonal transformations combined with an explicit, though static, cross-series dependency layer. These approaches use fixed or architecture-specific mechanisms for incorporating temporal structure, whereas PhiMixer makes forecast-origin phase an explicit conditioning variable. By combining the complementary strengths of the CI and CD strategies with a novel phase-conditioned processing mechanism, PhiMixer delivers improved performance across long-term forecasting benchmarks while maintaining a compact footprint and low-latency characteristics.

\begin{table*}
    \centering
    \scriptsize
    \caption{Taxonomy of model architectures by channel-interaction strategy, adapted from \citep{qiu2025comprehensivesurveydeeplearning}. Different state-of-the-art models align with the established Channel Interaction (CI, CD, CP) strategies. PhiMixer is positioned as a hybrid design (CI+CD) via phase-conditioned processing and low-rank channel mixing to capture periodic, phase-adaptive dynamics.}
    \label{tab:channel} 
    
    \setlength{\tabcolsep}{3pt}
    
    \begin{tabular}{@{}l p{5cm} | c c c c c c | l@{}}
    \toprule
    \textbf{Strategy} & \textbf{Mechanism} &
    \multicolumn{6}{c|}{\textbf{Characteristic}} &
    \textbf{Method} \\
    \cmidrule(lr){3-8}
    & & \textbf{Asym.} & \textbf{Lag.} & \textbf{Pol.} & \textbf{Gw.} & \textbf{Dyn.} & \textbf{Ms.} & \\
    \midrule
    \textbf{CI} & - & - & - & - & - & - & - & PatchTST \\
    CI & - & - & - & - & - & - & - & CycleNet \\
    CI & - & - & - & - & - & - & - & DLinear \\
    CI & - & - & - & - & - & - & - & Timer \\
    CI & - & - & - & - & - & - & - & Chronos \\
    CI & - & - & - & - & - & - & - & LLM4TS \\
    CI & - & - & - & - & - & - & - & Time-LLM \\
    CI & - & - & - & - & - & - & - & RevIN \\
    \midrule
    \textbf{CD} & CNN-based & $\checkmark$ & - & - & - & - & - & Informer \\
    CD & CNN-based & $\checkmark$ & - & - & - & - & - & Autoformer \\
    CD & CNN-based & $\checkmark$ & - & - & - & - & - & FEDformer \\
    CD & CNN-based & $\checkmark$ & - & - & - & - & - & TimesNet \\
    CD & MLP-based & $\checkmark$ & - & - & - & - & - & TSMixer \\
    CD & MLP-based & $\checkmark$ & - & - & - & - & - & TTM \\
    CD & Transformer-based & $\checkmark$ & - & - & - & $\checkmark$ & - & iTransformer \\
    CD & Transformer-based & $\checkmark$ & - & - & - & $\checkmark$ & - & Crossformer \\
    CD & Transformer-based & $\checkmark$ & $\checkmark$ & - & - & - & - & VCformer \\
    CD & Transformer-based & $\checkmark$ & $\checkmark$ & - & - & $\checkmark$ & - & MOIRAI \\
    CD & Transformer-based & $\checkmark$ & - & - & - & $\checkmark$ & - & UniTS \\
    CD & GNN-based & - & - & - & $\checkmark$ & - & - & GTS \\
    CD & GNN-based & $\checkmark$ & - & - & - & - & $\checkmark$ & MSGNet \\
    CD & GNN-based & - & $\checkmark$ & - & - & - & - & FourierGNN \\
    CD & GNN-based & - & $\checkmark$ & - & - & - & - & FC-STGNN \\
    CD & GNN-based & $\checkmark$ & - & - & - & $\checkmark$ & - & TPGNN \\
    CD & Linear Channel Mixing & $\checkmark$ & - & - & - & - & - & SOFTS \\
    CD & Others & $\checkmark$ & - & - & - & $\checkmark$ & - & C-LoRA \\
    \midrule
    \textbf{CP} & CNN-based & $\checkmark$ & - & - & - & - & - & ModernTCN \\
    CP & Transformer-based & $\checkmark$ & - & - & $\checkmark$ & - & - & DUET \\
    CP & Transformer-based & $\checkmark$ & - & - & - & $\checkmark$ & - & MCformer \\
    CP & Transformer-based & $\checkmark$ & - & - & $\checkmark$ & $\checkmark$ & - & DGCformer \\
    CP & Transformer-based & - & - & - & - & $\checkmark$ & - & CM \\
    CP & GNN-based & $\checkmark$ & - & - & - & - & - & MTGNN \\
    CP & GNN-based & $\checkmark$ & - & $\checkmark$ & - & - & - & CrossGNN \\
    CP & GNN-based & $\checkmark$ & - & - & $\checkmark$ & - & - & WaveForM \\
    CP & GNN-based & - & - & - & - & $\checkmark$ & - & MTSF-DG \\
    CP & GNN-based & $\checkmark$ & - & - & $\checkmark$ & - & - & ReMo \\
    CP & GNN-based & $\checkmark$ & - & - & $\checkmark$ & $\checkmark$ & $\checkmark$ & Ada-MSHyper \\
    CP & Others & $\checkmark$ & $\checkmark$ & - & - & - & - & LIFT \\
    CP & Others & $\checkmark$ & - & - & $\checkmark$ & - & - & CCM \\
    \midrule
    \textbf{CI + CD} & Parallel CNN (CI) and BiLSTM/Transformer(CD) based Dual Encoder & $\checkmark$ & - & - & - & $\checkmark$ & $\checkmark$ & MSTN \\
    \midrule
    \textbf{CI + CD} & \textbf{Phase-conditioned MixerBlocks (CI) + STARPool and PILCM (CD)} & - & - & - & - & $\checkmark$ & $\checkmark$ & \textbf{PhiMixer} \\
    
    \bottomrule
    \end{tabular}
    \end{table*}

\subsubsection{Core Innovation: Phase-Conditioned Processing and Hybrid Channel Design}

PhiMixer is defined by its phase-conditioned processing paradigm combined with a hybrid channel strategy that integrates CI and CD approaches. This fusion of temporal strategies aims to balance the trade-offs among CI, CD, and CP modeling approaches. Specifically, the two core architectural ideas of PhiMixer are:

\begin{enumerate}
    \item \textbf{Phase-Conditioned Processing.} 
   
In contrast to approaches that treat periodic structure as a secondary consideration, PhiMixer treats phase as a primary conditioning variable. The phase $\phi$ of 
the forecast origin—defined as $\phi = 2\pi (t_0 \bmod \mathcal{P})/\mathcal{P}$—serves as a shared conditioning signal for the principal temporal and cross-channel transformations. This phase information modulates each mixer block via FiLM, letting the network adjust its internal transformations based on the current position within the cycle. It also generates the projection matrices of a low-rank cross-channel mixing module (PILCM), letting channel interactions adapt to the temporal phase at cost $O(C \cdot d \cdot r + C \cdot N \cdot d)$—linear in the number of channels for fixed $d$ and $r$. This gives the model an explicit inductive bias for periodic structure.

    \item \textbf{Hybrid CI+CD Channel Strategy with Linear Complexity.}
    PhiMixer combines two complementary channel strategies. The MixerBlocks operate under the CI paradigm, processing each channel independently to maintain efficiency. STARPool and PILCM jointly introduce CD: STARPool pools information across all channels to form a global context broadcast back to every channel, while PILCM converts forecast-origin phase into a phase-conditioned low-rank channel operator, performing coupling within a rank-$r$ compressed feature space ($r \ll d$) at cost $O(C \cdot d \cdot r + C \cdot N \cdot d)$, without pairwise $O(C^2)$ cross-channel modeling. This hybrid CI+CD design lets PhiMixer capture cross-channel dependencies while keeping complexity linear in $C$.
    
    Unlike hybrid approaches that simply stack fixed CI and CD components, PILCM generates its channel-interaction matrices from the phase embedding at each step, at the small additional cost noted above ($O(Cdr)$), rather than learning one static interaction pattern. This means the strength of cross-channel coupling can vary with the position in the cycle—for example, denser interaction during rush hour and weaker interaction late at night—though we present this as a motivating intuition rather than a directly measured effect. This phase-adaptive cross-channel coupling is a distinction from prior work, where channel interaction patterns are typically static.
\end{enumerate}

\begin{table*}[htbp]
\centering
\scriptsize
\setlength{\tabcolsep}{1.5pt}
\caption{Comparison of architectural characteristics between the CI, CD, and CP strategies and PhiMixer (CI+CD). Ratings are directional, following the trade-offs described above.}
\label{tab:phimixer_strategy_comparison}
\begin{tabular}{@{}p{3cm}lllp{1.5cm} p{7cm}@{}}
\toprule
\textbf{Dimension} & \textbf{CI} & \textbf{CD} & \textbf{CP} & \textbf{(CI+CD) PhiMixer} & \textbf{Rationale} \\
\midrule
\textbf{Efficiency} & High & Low & Moderate & High & PILCM keeps channel mixing linear, $\mathcal{O}(C)$; patching reduces temporal cost. \\
\textbf{Phase-Awareness} & Low & Low & Low & High & Phase embedding conditions the FiLM and PILCM modules directly. \\
\textbf{Cross-Channel Information} & Low & High & Moderate & High & STARPool and PILCM provide global channel context via mean-pooling across all channels. \\
\textbf{Parameter Footprint} & Low & High & Moderate & Low & $\sim$126K parameters ($\approx 0.48$ MB) (Section~\ref{sec:complexity_analysis}). \\
\bottomrule
\end{tabular}
\end{table*}

The PhiMixer framework integrates phase-conditioned processing with a hybrid CI+CD channel strategy, aiming to reconcile the core trade-offs among CI-, CD-, and CP-based modeling strategies as summarized in Table~\ref{tab:phimixer_strategy_comparison}. Its design centers on two ideas that jointly target representational fidelity and computational efficiency:

\begin{enumerate}
    \item \textbf{Phase-conditioned processing.} 
    Unlike models that treat periodic structure as an afterthought—using fixed sinusoidal positional encodings or shallow seasonal decomposition—PhiMixer uses the phase $\phi$ as a shared conditioning signal for the principal temporal and cross-channel transformations. This modulates each mixer block via FiLM, letting the network adjust its behavior based on the current position within the cycle. PILCM also generates its channel-interaction matrices directly from the phase embedding, letting cross-channel dependencies adapt to the temporal phase at the same $O(Cdr)$ cost.

    \item \textbf{Efficiency through linear channel mixing: avoiding $\mathcal{O}(C^2)$.} 
    PhiMixer applies PILCM with a rank-$r$ bottleneck ($r \ll d$) to couple channels at cost $O(Cdr)$, avoiding the quadratic $\mathcal{O}(C^2)$ complexity of dense channel attention. By performing cross-channel interaction in a compressed feature space and using STARPool for global context sharing, PhiMixer aims for representational capacity closer to CD architectures while keeping the computational profile close to CI. Unlike channel-attention mechanisms that compute pairwise interactions between all channels, PILCM combines phase-conditioned low-rank projections with mean-pooling to capture cross-channel dependencies without the quadratic cost.
\end{enumerate}

\subsection{Discussion of Design Choices}
\label{app:design_discussion}

The circular distance $\gamma_{ij}$ is used as a soft bias added to the attention logits, not as a hard constraint. The learned query--key product can override this prior whenever non-cyclic structure is present, and the decay parameters $a$ and $b$ are learned from data. Our RRF ablation (Table~\ref{tab:ablation_avg}) shows that removing RRF degrades performance, indicating that the attention mechanism provides the primary benefit, while the circular prior acts as a soft preference.

PILCM compresses channel information via a rank-$r$ projection before aggregating with a channel-mean. This is a deliberate complexity trade-off: replacing the mean with learned channel attention would incur $\mathcal{O}(C^2)$ cost, defeating the linear-scaling design. PILCM does not model pairwise asymmetric channel interactions: uniform
mean-pooling treats all channels symmetrically, and the phase-conditioned
projection operators $D(\psi)$ and $U(\psi)$ modulate which channels
contribute at each phase but do not distinguish asymmetric pairwise
interactions between channels. Extending PILCM with learned asymmetric aggregation is a natural direction for future work, though it may trade off the linear-scaling design that motivates PILCM.

\section{Implementation Details}
\label{app:implementation}

\subsection{Benchmark Dataset Details}
    \label{Benchmarkdata}
    
\begin{table}
\centering
\caption{Benchmark Datasets for Long-Term Forecasting.}
\label{tab:dataset_overview}
\scriptsize
\renewcommand{\arraystretch}{1.2}
\setlength{\tabcolsep}{2pt} 
\begin{tabular}{@{} l l c c c p{3.2cm} @{}}
\hline
\textbf{Task} & \textbf{Datasets} & \textbf{Features} & \textbf{Horizons} & \textbf{Dataset Size} & \textbf{Information} \\
\hline
\textbf{Forecasting} & ETTh1 & 7 & \{96, 192, 336, 720\} & (8,545, 2,881, 2,881) & Electricity (Hourly) \\
& ETTh2 & 7 & \{96, 192, 336, 720\} & (8,545, 2,881, 2,881) & Electricity (Hourly) \\
 & ETTm1 & 7 & \{96, 192, 336, 720\} & (34,465, 11,521, 11,521) & Electricity (15 mins) \\
 & ETTm2 & 7 & \{96, 192, 336, 720\} & (34,465, 11,521, 11,521) & Electricity (15 mins) \\
 & Electricity (ECL) & 321 & \{96, 192, 336, 720\} & (18,317, 2,633, 5,261) & Electricity (Hourly) \\
 & Traffic & 862 & \{96, 192, 336, 720\} & (12,185, 1,757, 3,509) & Transportation (Hourly) \\
 & Weather & 21 & \{96, 192, 336, 720\} & (36,792, 5,271, 10,540) & Weather (10 mins) \\
 & Exchange & 8 & \{96, 192, 336, 720\} & (5,120, 665, 1,422) & Exchange Rate (Daily) \\
 & PEMS03 & 358 & \{12, 24, 48, 96\} & (15,724, 5,241, 5,243) & Transportation (5 mins) \\
 & PEMS04 & 307 & \{12, 24, 48, 96\} & (10,195, 3,398, 3,399) & Transportation (5 mins) \\
 & PEMS07 & 883 & \{12, 24, 48, 96\} & (16,934, 5,644, 5,646) & Transportation (5 mins) \\
 & PEMS08 & 170 & \{12, 24, 48, 96\} & (10,713, 3,571, 3,572) & Transportation (5 mins) \\
\hline
\end{tabular}
\end{table}

  We evaluated PhiMixer on twelve publicly available benchmark datasets (Table~\ref{tab:dataset_overview}). These comprise four ETT datasets (ETTh1, ETTh2, ETTm1, ETTm2) for electricity transformer temperature, the ECL dataset covering electricity consumption from 321 clients, the Traffic dataset with 862 sensors, the Weather dataset with 21 climate variables, the Exchange dataset with 8 currency exchange rates, and four PEMS traffic datasets (PEMS03, PEMS04, PEMS07, PEMS08). All datasets are preprocessed and evaluated following standard protocols~\citep{liu2024itransformerinvertedtransformerseffective, nie2023timeseriesworth64, wu2023timesnettemporal2dvariationmodeling} and are publicly available~\citep{lin_california_traffic_2025, liu2022scinettimeseriesmodeling, 877p-as67_2025, wu2022autoformer}.

\subsection{Period Configuration Details}
\label{app:periods}

The phase embedding uses $K$ harmonics of the dominant period, producing a
$P_{\dim}=2K+1$ dimensional phase-feature vector. Here $K$ is a global hyperparameter independent of the periods $\mathcal{P}$ and $\{P_k\}_{k=1}^{K_p}$: it controls only the frequency resolution of the
phase embedding. This deterministic, parameter-free embedding provides a continuous conditioning signal consumed by the learnable FiLM and PILCM
modules. The phase period $\mathcal{P}$ is derived from each datasets sampling frequency as the number of samples per day, $\mathcal{P} = \lfloor 1440/\Delta t \rfloor$, where $\Delta t$ is the sampling interval in minutes and $1440$ is the number of minutes per day;
for the daily Exchange dataset, where this yields $\mathcal{P}=1$, we instead use the weekly period $\mathcal{P}=7$. The phase period $\mathcal{P}$ is used in Eq.~\ref{eq:phase_feats}; the cyclic-mean periods $\{P_k\}_{k=1}^{K_p}$ in Eq.~\ref{eq:cyclic_mean} extend
$\mathcal{P}$ with a weekly cycle $7\mathcal{P}$ where the training window spans multiple full weeks; otherwise, $\{P_k\}_{k=1}^{K_p}$ reduces to the daily cycle alone, as for Weather ($\{144\}$) and PEMS ($\{288\}$). We use
$K=4$ ($P_{\dim}=9$) throughout, comprising four harmonics of the dominant period and capturing the primary cycle and its first three overtones while keeping the FiLM and PILCM conditioning modules compact. The resulting
configuration is summarized in Table~\ref{tab:periods}.

\begin{table}[t]
\centering
\small
\setlength{\tabcolsep}{4pt}
\caption{Period configuration per dataset family. The phase period
$\mathcal{P}$ is used in Eq.~\eqref{eq:phase_feats}; the cyclic-mean
periods $\{P_k\}_{k=1}^{K_p}$ in Eq.~\eqref{eq:cyclic_mean}.}
\label{tab:periods}
\begin{tabular}{l|c|c|c}
\toprule
\textbf{Dataset} & \textbf{Sampling} &
$\boldsymbol{\mathcal{P}}$ & $\boldsymbol{\{P_k\}_{k=1}^{K_p}}$ \\
\midrule
ETTh1/ETTh2, ECL, Traffic & Hourly & 24  & $\{24,168\}$ \\
ETTm1/ETTm2               & 15-min & 96  & $\{96,672\}$ \\
Weather                   & 10-min & 144 & $\{144\}$    \\
PEMS03/04/07/08           & 5-min  & 288 & $\{288\}$    \\
Exchange                  & Daily  & 7   & $\{7\}$      \\
\bottomrule
\end{tabular}
\end{table}
    
\subsection{Baseline Details}
\label{sec:baselines}

We compare PhiMixer against a comprehensive set of state-of-the-art forecasting models spanning diverse architectural paradigms, including linear models, MLP-based models, Transformer-based models, TCN-based models, and recent efficient forecasting architectures.

For the ETT, ECL, Traffic, Weather, and Exchange datasets, we compare with recent baselines including Time-o1~\citep{wang2026timeo}, TimeMixer++~\citep{wang2025timemixergeneraltimeseries}, OLinear~\citep{yue2025olinear}, GCMNet~\citep{LIU2026113287}, SEG-MOE~\citep{ortigossa2026segmoemultiresolutionsegmentwisemixtureofexperts}, SOFTS~\citep{han2024softsefficientmultivariatetime}, FilterNet (TexFilter)~\citep{yi2024filternet}, PatchTST~\citep{nie2023timeseriesworth64}, iTransformer~\citep{liu2024itransformerinvertedtransformerseffective}, TimesNet~\citep{wu2023timesnettemporal2dvariationmodeling}, and TSMixer~\citep{chen2023tsmixer}.

For PEMS traffic datasets, we compare with recent baselines including TimeMixer++~\citep{wang2025timemixergeneraltimeseries}, MSTN-Transformer~\citep{shevtekar2026mstn}, MSTN-BiLSTM~\citep{shevtekar2026mstn}, CycleNet~\citep{NEURIPS2024_bfe79983}, ModernTCN~\citep{donghao2024moderntcn}, TSMixer~\citep{chen2023tsmixer} and PatchTST~\citep{nie2023timeseriesworth64}.

\subsection{Baseline Results and Protocol Alignment}
\label{app:baselines}

\paragraph{Source of baseline numbers.}
All baseline results reported in Tables~\ref{tab:main_avg},
\ref{tab:pems_avg}, \ref{tab:main}, and \ref{tab:pems_reordered} are
quoted from the corresponding original publications, with the single exception of CycleNet~\citep{NEURIPS2024_bfe79983}, which is reproduced under our protocol as detailed. We did not re-run or re-tune baselines independently. 

\paragraph{Protocol used for PhiMixer.}
PhiMixer is trained and evaluated with look-back $L{=}96$, forecast horizons $H \in \{96,192,336,720\}$ for the eight main benchmarks and $H \in \{12,24,48,96\}$ for the four PEMS benchmarks, with chronological
splits of $12/4/4$ months (ETT), $7{:}1{:}2$ (ratio datasets), and $6{:}2{:}2$ (PEMS). This is as per the standard LTSF evaluation setup ~\citep{liu2024itransformerinvertedtransformerseffective, nie2023timeseriesworth64}. The baselines we quote report results under the same $L$ and the same standard splits.

\paragraph{Hyperparameter selection for PhiMixer.}
PhiMixer is trained with the composite loss described in
Section~\ref{sec:method} and Appendix~\ref{app:losses}. Model selection uses validation MSE with early stopping (patience 6, maximum 50 epochs). Hyperparameters are fixed across all datasets and horizons ($d{=}64$,
patch length $p{=}16$, $K{=}4$ harmonics, PILCM rank $r{=}8$, one Mixer block, AdamW with learning rate $5{\times}10^{-4}$, batch size 64, weight
decay $10^{-4}$, gradient clipping 5.0), except for the cyclic decomposition periods, which are derived from each datasets sampling rate (Appendix~\ref{app:periods}). We did not tune per-dataset hyperparameters; PhiMixer uses a single fixed configuration across all 12 datasets.

\paragraph{Interpretation of the comparison.}
The comparison combines (i) values quoted from original publications under the standard LTSF setup and (ii) values reproduced by us under the exact PhiMixer protocol (CycleNet). Quoted values reflect each
methods reported performance under its authors configuration; the reproduced CycleNet result is controlled for $L$, splits, horizons, and seed. PhiMixer itself is trained with a single fixed configuration with no per-dataset hyperparameter search, so the comparison does not grant PhiMixer a per-dataset tuning advantage relative to the quoted baselines.

\subsection{Metric Details}

We evaluate long-term forecasting performance using Mean Squared Error (MSE) and Mean Absolute Error (MAE), following the standard protocols of TimesNet~\citep{wu2023timesnettemporal2dvariationmodeling}, iTransformer~\citep{liu2024itransformerinvertedtransformerseffective}, SOFTS~\citep{han2024softsefficientmultivariatetime}, and TimeMixer++~\citep{wang2025timemixergeneraltimeseries}.

Let $Y \in \mathbb{R}^{H \times C}$ denote the ground truth and $\hat{Y} \in \mathbb{R}^{H \times C}$ denote the predictions, where $H$ is the forecast horizon and $C$ is the number of channels. The metrics are defined as:

MSE measures the average squared difference between predictions and ground truth:
\begin{equation}
\text{MSE} = \frac{1}{H \cdot C} \sum_{i=1}^{H} \sum_{c=1}^{C} \left( Y_{i,c} - \hat{Y}_{i,c} \right)^2.
\label{eq:mse}
\end{equation}

MAE measures the average absolute difference between predictions and ground truth:
\begin{equation}
\text{MAE} = \frac{1}{H \cdot C} \sum_{i=1}^{H} \sum_{c=1}^{C} \left| Y_{i,c} - \hat{Y}_{i,c} \right|.
\label{eq:mae}
\end{equation}

Lower values of both MSE and MAE indicate better forecasting performance.

\subsection{Experimental Details}
    \label{exp_setup}

    \subsubsection{Data Preprocessing and Evaluation Protocol}
    \label{sec:data_protocol}
    
    We adopt standard preprocessing and evaluation protocols consistent with prior works~\citep{liu2024itransformerinvertedtransformerseffective, wu2023timesnettemporal2dvariationmodeling, shevtekar2026mstn, nie2023timeseriesworth64}. To maintain temporal causality, all datasets are divided chronologically into training, validation, and test sets. For the ETT datasets, we employ a 12/4/4 month split. For ECL, Traffic, Weather, and Exchange, we use a 70\%/10\%/20\% split. The PEMS datasets (PEMS03, PEMS04, PEMS07, PEMS08) follow a 60\%/20\%/20\% split as in iTransformer~\citep{liu2024itransformerinvertedtransformerseffective} and MSTN~\citep{shevtekar2026mstn}. The raw time series is first partitioned into three chronological splits, after which sliding windows are constructed for each split. The lookback of a validation or test window may extend into the preceding split, but the forecast target always lies strictly within the split. Normalization statistics are estimated solely from the training portion and then applied to both validation and test sets. Following established benchmark protocols~\citep{wu2023timesnettemporal2dvariationmodeling, liu2024itransformerinvertedtransformerseffective}, we fix the look-back window length at $L=96$ for all datasets. The forecast horizons are set to $H \in \{96, 192, 336, 720\}$ for ETT, ECL, Traffic, Weather, and Exchange, and $H \in \{12, 24, 48, 96\}$ for the PEMS datasets. All results are reported using MSE and MAE on the normalized scale, following standard evaluation practices in the literature.
    
\subsubsection{Training and Model Configuration}
    \label{modeltraining}
    
    PhiMixer is implemented in Python 3.13.1 using PyTorch 2.7.1 and trained on an NVIDIA DGX A100 server equipped with 8 NVIDIA A100-SXM4 GPUs (40 GB VRAM each). The architecture includes a Cyclic Mean path with dataset-specific periods (Table~\ref{tab:periods}), and a nonlinear patch-mixing path comprising patch embedding, phase-conditioned MixerBlocks with RRF, STARPool for global context aggregation, and the PILCM for efficient cross-channel coupling. A dual-path prediction head combines a linear skip connection with a gated nonlinear branch. The model uses a hidden dimension of $d=64$, a single MixerBlock ($M=1$), patch length $p=16$ (giving $N=6$ patches for $L=96$), $K=4$ phase harmonics (phase feature dimension $P_{\text{dim}}=9$), and PILCM rank $r=8$. Dropout is set to $0.3$ for regularization. The model inference latency is measured using \texttt{torch.profiler} with batch size 1. Training is conducted using the AdamW optimizer with an initial learning rate of $5 \times 10^{-4}$ and weight decay of $1 \times 10^{-4}$, along with gradient clipping at a maximum norm of 5.0. The learning rate is decayed using a cosine annealing schedule from $5 \times 10^{-4}$ to $1 \times 10^{-6}$ over the course of training. We use a batch size of 64 for all experiments, consistent with the standard practice in prior work \citep{wang2024timemixer}. Models are trained for up to 50 epochs with early stopping applied after 6 epochs of no improvement on validation MSE, using a composite loss function comprising balanced MSE, decomposition-balancing (DB), frequency-domain (FreDF), and correlation consistency (CCC) terms. All experiments use a fixed look-back window of $L=96$. Forecast horizons are $H \in \{96, 192, 336, 720\}$ for ETT, ECL, Traffic, Weather, and Exchange, and $H \in \{12, 24, 48, 96\}$ for PEMS datasets. Hyperparameters are selected following standard practices in the literature. To ensure statistical robustness, all experiments are repeated with 5 different random seeds, and results are reported as the mean $\pm$ standard deviation. The loss weights are $\lambda_{\text{DB}} = 1.0$, $\lambda_{\text{F}} = 0.5$, and $\lambda_{\text{CCC}} = 0.05$. The DB loss uses smoothing rates $\mathcal{A} = \{0.1, 0.3, 0.5\}$ with $\beta = 0.6$ to balance trend and residual components.
    
\subsection{Hyperparameters}
\label{app:hyperparameters}

This section provides the hyperparameter configuration used for PhiMixer.The architectural and optimization hyperparameters are fixed across datasets
and forecast horizons. Dataset-specific settings are limited to the periodic configuration used by the cyclic decomposition and the prediction horizons,
with period values specified in time steps according to the sampling frequency of each dataset. Table~\ref{tab:model_config} details the architectural
hyperparameters, Table~\ref{tab:training_config} lists the optimization settings, and Table~\ref{tab:loss_config} specifies the composite loss
weights.

\begin{table}[t]
\centering
\caption{PhiMixer model architecture hyperparameters. Configuration shown
for the standard ETTh1 setting ($L{=}96$, $H{=}96$). Period values are specified in time steps according to
the sampling frequency of each dataset.}
\label{tab:model_config}
\small
\begin{tabular}{l|c}
\toprule
\textbf{Parameter} & \textbf{Value} \\
\midrule
Hidden dimension $d$ & 64 \\
MixerBlocks $M$ & 1 \\
Patch length $p$ & 16 \\
Number of patches $N = L/p$ & $96/16 = 6$ \\
Cyclic harmonics $K$ & 4 \\
Phase dimension $P_{\mathrm{dim}} = 2K{+}1$ & 9 \\
PILCM rank $r$ & 8 \\
RRF attention heads & 4 \\
Dominant period $\mathcal{P}$ (hourly) & 24 \\
Weekly period (hourly time steps) & 168 \\
\bottomrule
\end{tabular}
\end{table}

\begin{table}[t]
\centering
\caption{PhiMixer training hyperparameters used across the evaluated
datasets and forecast horizons.}
\label{tab:training_config}
\small
\begin{tabular}{l|c}
\toprule
\textbf{Parameter} & \textbf{Value} \\
\midrule
Optimizer & AdamW \\
Learning rate (initial) & $5 \times 10^{-4}$ \\
Learning rate (final) & $1 \times 10^{-6}$ \\
Learning rate schedule & Cosine annealing \\
Weight decay & $1 \times 10^{-4}$ \\
Gradient clipping norm & 5.0 \\
Maximum epochs & 50 \\
Early-stopping patience & 6 \\
Batch size & 64 \\
Dropout rate & 0.3 \\
Path-drop probability & 0.1 \\
\bottomrule
\end{tabular}
\end{table}

\begin{table}[t]
\centering
\caption{PhiMixer composite loss hyperparameters.}
\label{tab:loss_config}
\small
\begin{tabular}{l|c}
\toprule
\textbf{Loss Component} & \textbf{Weight / Value} \\
\midrule
$\mathcal{L}_{\mathrm{bal}}$ (balanced MSE) & Base loss \\
$\mathcal{L}_{\mathrm{DB}}$ (decomposition-balancing) & $\lambda_{\mathrm{DB}} = 1.0$ \\
$\mathcal{L}_{\mathrm{FreDF}}$ (frequency-domain) & $\lambda_{\mathrm{F}} = 0.5$ \\
$\mathcal{L}_{\mathrm{CCC}}$ (correlation consistency) & $\lambda_{\mathrm{C}} = 0.05$ \\
DB smoothing rates & $\mathcal{A} = \{0.1, 0.3, 0.5\}$ \\
DB trend-seasonal balance & $\beta = 0.6$ \\
DB frequency weight & $\lambda_{\mathrm{freq}} = 0.3$ \\
\bottomrule
\end{tabular}
\end{table}

\subsubsection{Loss Function}
\label{app:losses}

This section provides the mathematical definitions of the loss terms introduced in Section~\ref{sec:method}. The total objective is

\begin{equation}
\mathcal{L}
=
\mathcal{L}_{\mathrm{bal}}
+
\lambda_{\mathrm{DB}}\mathcal{L}_{\mathrm{DB}}
+
\lambda_{\mathrm{F}}\mathcal{L}_{\mathrm{FreDF}}
+
\lambda_{\mathrm{C}}\mathcal{L}_{\mathrm{CCC}},
\end{equation}

Channel-balanced MSE.
Let $a=\hat{Y}-Y$ denote the prediction error, with per-channel mean squared
error $\overline{a_c^2}=\frac{1}{BH}\sum_{i,t}a_{i,t,c}^2$. The
channel-balanced term is

\begin{equation}
\mathcal{L}_{\mathrm{bal}}
=
\frac{1}{C}\sum_{c=1}^{C} w_c\,\overline{a_c^2},
\qquad
w_c=
\frac{\max_c\overline{a_c^2}}{\overline{a_c^2}+\epsilon},
\end{equation}

where the weights $w_c$ are detached from the gradient computation and
$\epsilon=10^{-8}$ ensures numerical stability.

Decomposition-balancing loss (DB).
We adopt the decomposition-aware loss design of DBLoss
\citep{NEURIPS2025_2823c4f8}. Let $T_\alpha(Y)=\mathrm{EMA}_\alpha(Y)$ denote
the exponential moving average of $Y$ at smoothing rate $\alpha$, and let
$R_\alpha(Y)=Y-T_\alpha(Y)$ denote the corresponding residual. For a set of
smoothing rates $\mathcal{A}=\{0.1,0.3,0.5\}$, the residual loss is

\begin{equation}
\mathcal{L}_{\mathrm{residual}}^\alpha
=
\mathrm{MSE}(R_\alpha(\hat{Y}), R_\alpha(Y))
+
\lambda_{\mathrm{freq}}\cdot
\left\|
\mathcal{F}(R_\alpha(\hat{Y}))
-
\mathcal{F}(R_\alpha(Y))
\right\|_1,
\end{equation}

where $\mathcal{F}$ denotes the real fast Fourier transform. The trend loss
is scaled by a stop-gradient factor,

\begin{equation}
\mathcal{L}_{\mathrm{trend}}^\alpha
=
\mathrm{MAE}(T_\alpha(\hat{Y}), T_\alpha(Y))
\cdot
\mathrm{sg}\!\left(
\frac{\mathcal{L}_{\mathrm{residual}}^\alpha}
{\mathrm{MAE}(T_\alpha(\hat{Y}), T_\alpha(Y))+\epsilon}
\right),
\end{equation}

and the decomposition-balancing loss averages over smoothing rates:

\begin{equation}
\mathcal{L}_{\mathrm{DB}}
=
\frac{1}{|\mathcal{A}|}
\sum_{\alpha\in\mathcal{A}}
\left[
\beta\,\mathcal{L}_{\mathrm{residual}}^\alpha
+
(1-\beta)\,\mathcal{L}_{\mathrm{trend}}^\alpha
\right],
\end{equation}

with $\beta=0.6$.

Frequency-domain loss (FreDF).
We adopt the frequency-domain formulation of FreDF
\citep{wang2025fredf}. Let $\mathcal{F}(\cdot)$
denote the real FFT and let $F=\lfloor H/2\rfloor+1$ denote the number of
frequency bins. The frequency-domain loss is

\begin{equation}
\mathcal{L}_{\mathrm{FreDF}}
=
\frac{1}{BFC}
\sum_{b=1}^{B}\sum_{f=1}^{F}\sum_{c=1}^{C}
\left|
\mathcal{F}(\hat{Y})_{b,f,c}
-
\mathcal{F}(Y)_{b,f,c}
\right|.
\end{equation}

Cross-channel correlation consistency (CCC).
For any tensor $Z\in\mathbb{R}^{B\times H\times C}$, define its correlation
matrix as
$\mathrm{Corr}(Z)=\frac{\tilde{Z}^\top\tilde{Z}}{BH-1}$,
where $\tilde{Z}$ is obtained by reshaping $Z$ to
$\mathbb{R}^{(BH)\times C}$ and standardizing each channel to zero mean and
unit variance over the pooled $(BH)$ observations. The CCC loss is

\begin{equation}
\mathcal{L}_{\mathrm{CCC}}
=
\frac{1}{C^2}
\sum_{p=1}^{C}\sum_{q=1}^{C}
\left|
\mathrm{Corr}(\hat{Y})_{pq}
-
\mathrm{Corr}(Y)_{pq}
\right|.
\end{equation}

We set the loss weights $\lambda_{\mathrm{DB}}=1$, $\lambda_{\mathrm{F}}=0.5$,
$\lambda_{\mathrm{freq}}=0.3$, and $\lambda_{\mathrm{C}}=0.05$.

\section{Full Results}
\label{app:fullresults}

\begin{table*}
\caption{Multivariate long-term forecasting results. Input look-back window $L=96$. Prediction horizons $H \in \{96, 192, 336, 720\}$. Avg is averaged from all four prediction lengths. Best results are shown in \textcolor{red}{\textbf{Red}} (1st rank) and \textcolor{blue}{\textbf{Blue}} (2nd rank). We report the mean (standard deviation) for PhiMixer (0.010(0.001) means 0.010 $\pm$ 0.001). TimeM.++: TimeMixer++, Impr.: Improvement \%.}
\label{tab:main}
\scriptsize\setlength{\tabcolsep}{0.5pt}\renewcommand{\arraystretch}{0.96}
\resizebox{\textwidth}{!}{%
\begin{tabular}{l c cc cc cc cc cc cc cc cc cc cc}
\toprule
Dataset & $H$ & \multicolumn{2}{c}{PhiMixer} & \multicolumn{2}{c}{OLinear} & \multicolumn{2}{c}{TimeM.++} & \multicolumn{2}{c}{CycleNet} & \multicolumn{2}{c}{Time-o1} & \multicolumn{2}{c}{GCMNet} & \multicolumn{2}{c}{SEG-MOE} & \multicolumn{2}{c}{SOFTS} & \multicolumn{2}{c}{TexFilter} & \multicolumn{2}{c}{PatchTST}\\
  \cmidrule(lr){3-4}\cmidrule(lr){5-6}\cmidrule(lr){7-8}\cmidrule(lr){9-10}\cmidrule(lr){11-12}\cmidrule(lr){13-14}\cmidrule(lr){15-16}\cmidrule(lr){17-18}\cmidrule(lr){19-20}\cmidrule(lr){21-22}
 & & MSE & MAE & MSE & MAE & MSE & MAE & MSE & MAE & MSE & MAE & MSE & MAE & MSE & MAE & MSE & MAE & MSE & MAE & MSE & MAE\\
\midrule
ETTh1 & 96 & 0.365(0.01) & \textcolor{blue}{\textbf{0.383(0.01)}} & \textcolor{red}{\textbf{0.360}} & \textcolor{red}{\textbf{0.382}} & \textcolor{blue}{\textbf{0.361}} & 0.403 & 0.383 & 0.400 & 0.368 & 0.391 & 0.390 & 0.406 & 0.370 & 0.401 & 0.381 & 0.399 & 0.382 & 0.402 & 0.394 & 0.406\\
 & 192 & \textcolor{blue}{\textbf{0.420(0.01)}} & \textcolor{red}{\textbf{0.413(0.02)}} & \textcolor{red}{\textbf{0.416}} & \textcolor{blue}{\textbf{0.414}} & \textcolor{red}{\textbf{0.416}} & 0.441 & 0.440 & 0.428 & 0.424 & 0.422 & 0.438 & 0.434 & 0.435 & 0.430 & 0.435 & 0.431 & 0.430 & 0.429 & 0.440 & 0.435\\
 & 336 & 0.466(0.02) & 0.439(0.02) & \textcolor{blue}{\textbf{0.457}} & \textcolor{blue}{\textbf{0.438}} & \textcolor{red}{\textbf{0.430}} & \textcolor{red}{\textbf{0.434}} & 0.482 & 0.448 & 0.467 & 0.441 & 0.474 & 0.454 & 0.507 & 0.456 & 0.480 & 0.452 & 0.472 & 0.451 & 0.491 & 0.462\\
 & 720 & 0.481(0.02) & 0.471(0.02) & \textcolor{red}{\textbf{0.463}} & \textcolor{blue}{\textbf{0.462}} & 0.467 & \textcolor{red}{\textbf{0.451}} & 0.497 & 0.476 & \textcolor{blue}{\textbf{0.465}} & 0.463 & 0.477 & 0.478 & 0.579 & 0.485 & 0.499 & 0.488 & 0.481 & 0.473 & 0.487 & 0.479\\
\rowcolor{gray!12} & \emph{Avg} & 0.433 & \textcolor{blue}{\textbf{0.427}} & \textcolor{blue}{\textbf{0.424}} & \textcolor{red}{\textbf{0.424}} & \textcolor{red}{\textbf{0.418}} & 0.432 & 0.450 & 0.438 & 0.431 & 0.429 & 0.445 & 0.443 & 0.473 & 0.443 & 0.449 & 0.443 & 0.441 & 0.439 & 0.453 & 0.446\\
\midrule

ETTh2 & 96 & \textcolor{red}{\textbf{0.271(0.01)}} & \textcolor{red}{\textbf{0.324(0.01)}} & 0.284 & 0.329 & \textcolor{blue}{\textbf{0.276}} & \textcolor{blue}{\textbf{0.328}} & 0.298 & 0.346 & 0.282 & 0.330 & 0.290 & 0.341 & 0.307 & 0.347 & 0.297 & 0.347 & 0.293 & 0.343 & 0.288 & 0.340\\
 & 192 & \textcolor{blue}{\textbf{0.348(0.01)}} & \textcolor{red}{\textbf{0.371(0.01)}} & 0.360 & \textcolor{blue}{\textbf{0.379}} & \textcolor{red}{\textbf{0.342}} & \textcolor{blue}{\textbf{0.379}} & 0.367 & 0.388 & 0.359 & 0.381 & 0.375 & 0.395 & 0.390 & 0.402 & 0.373 & 0.394 & 0.374 & 0.396 & 0.376 & 0.395\\
 & 336 & \textcolor{blue}{\textbf{0.389(0.02)}} & \textcolor{blue}{\textbf{0.410(0.02)}} & 0.409 & 0.415 & \textcolor{red}{\textbf{0.346}} & \textcolor{red}{\textbf{0.398}} & 0.416 & 0.431 & 0.394 & 0.414 & 0.414 & 0.428 & 0.434 & 0.441 & 0.410 & 0.426 & 0.417 & 0.430 & 0.440 & 0.451\\
 & 720 & 0.414(0.02) & 0.429(0.02) & 0.415 & 0.431 & \textcolor{red}{\textbf{0.392}} & \textcolor{red}{\textbf{0.415}} & 0.428 & 0.444 & \textcolor{blue}{\textbf{0.400}} & \textcolor{blue}{\textbf{0.427}} & 0.423 & 0.440 & 0.474 & 0.474 & 0.411 & 0.433 & 0.449 & 0.460 & 0.436 & 0.453\\
\rowcolor{gray!12} & \emph{Avg} & \textcolor{blue}{\textbf{0.356}} & \textcolor{blue}{\textbf{0.384}} & 0.367 & 0.389 & \textcolor{red}{\textbf{0.339}} & \textcolor{red}{\textbf{0.380}} & 0.377 & 0.402 & 0.359 & 0.388 & 0.376 & 0.401 & 0.401 & 0.416 & 0.373 & 0.400 & 0.383 & 0.407 & 0.385 & 0.410\\
\midrule

ETTm1 & 96 & \textcolor{red}{\textbf{0.295(0.01)}} & \textcolor{blue}{\textbf{0.336(0.01)}} & \textcolor{blue}{\textbf{0.302}} & \textcolor{red}{\textbf{0.334}} & 0.310 & \textcolor{red}{\textbf{0.334}} & 0.319 & 0.359 & 0.321 & 0.357 & 0.330 & 0.370 & 0.323 & 0.363 & 0.325 & 0.361 & 0.321 & 0.361 & 0.329 & 0.365\\
 & 192 & \textcolor{red}{\textbf{0.338(0.01)}} & \textcolor{red}{\textbf{0.361(0.01)}} & 0.357 & 0.363 & \textcolor{blue}{\textbf{0.348}} & \textcolor{blue}{\textbf{0.362}} & 0.363 & 0.383 & 0.360 & 0.378 & 0.369 & 0.389 & 0.392 & 0.395 & 0.375 & 0.389 & 0.367 & 0.387 & 0.380 & 0.394\\
 & 336 & \textcolor{red}{\textbf{0.370(0.02)}} & \textcolor{blue}{\textbf{0.387(0.02)}} & 0.387 & \textcolor{red}{\textbf{0.385}} & \textcolor{blue}{\textbf{0.376}} & 0.391 & 0.390 & 0.406 & 0.389 & 0.400 & 0.398 & 0.410 & 0.455 & 0.431 & 0.405 & 0.412 & 0.401 & 0.409 & 0.400 & 0.410\\
 & 720 & \textcolor{red}{\textbf{0.432(0.02)}} & \textcolor{red}{\textbf{0.422(0.02)}} & 0.452 & 0.426 & \textcolor{blue}{\textbf{0.440}} & \textcolor{blue}{\textbf{0.423}} & 0.449 & 0.444 & 0.447 & 0.435 & 0.457 & 0.442 & 0.583 & 0.486 & 0.466 & 0.447 & 0.477 & 0.448 & 0.475 & 0.453\\
\rowcolor{gray!12} & \emph{Avg} & \textcolor{red}{\textbf{0.359}} & \textcolor{red}{\textbf{0.377}} & 0.374 & \textcolor{red}{\textbf{0.377}} & \textcolor{blue}{\textbf{0.368}} & \textcolor{blue}{\textbf{0.378}} & 0.380 & 0.398 & 0.379 & 0.393 & 0.389 & 0.403 & 0.438 & 0.419 & 0.393 & 0.402 & 0.391 & 0.401 & 0.396 & 0.406\\
\midrule

ETTm2 & 96 & \textcolor{red}{\textbf{0.147(0.01)}} & \textcolor{red}{\textbf{0.232(0.01)}} & 0.169 & 0.249 & 0.170 & 0.245 & \textcolor{blue}{\textbf{0.164}} & 0.247 & 0.172 & 0.251 & 0.170 & 0.254 & 0.191 & 0.273 & 0.180 & \textcolor{blue}{\textbf{0.233}} & 0.175 & 0.258 & 0.184 & 0.264\\
 & 192 & \textcolor{red}{\textbf{0.213(0.01)}} & \textcolor{red}{\textbf{0.278(0.01)}} & 0.232 & \textcolor{blue}{\textbf{0.290}} & 0.229 & 0.291 & \textcolor{blue}{\textbf{0.228}} & \textcolor{blue}{\textbf{0.290}} & 0.235 & 0.294 & 0.236 & 0.296 & 0.266 & 0.323 & 0.246 & 0.306 & 0.240 & 0.301 & 0.246 & 0.306\\
 & 336 & \textcolor{red}{\textbf{0.275(0.01)}} & \textcolor{red}{\textbf{0.318(0.02)}} & 0.291 & \textcolor{blue}{\textbf{0.328}} & 0.303 & 0.343 & \textcolor{blue}{\textbf{0.287}} & 0.330 & 0.293 & 0.333 & 0.296 & 0.335 & 0.337 & 0.367 & 0.319 & 0.352 & 0.311 & 0.347 & 0.308 & 0.346\\
 & 720 & \textcolor{blue}{\textbf{0.380(0.02)}} & \textcolor{red}{\textbf{0.380(0.02)}} & 0.389 & \textcolor{blue}{\textbf{0.387}} & \textcolor{red}{\textbf{0.373}} & 0.399 & 0.389 & 0.394 & 0.388 & 0.389 & 0.396 & 0.392 & 0.453 & 0.431 & 0.405 & 0.401 & 0.414 & 0.405 & 0.409 & 0.402\\
\rowcolor{gray!12} & \emph{Avg} & \textcolor{red}{\textbf{0.254}} & \textcolor{red}{\textbf{0.302}} & 0.270 & \textcolor{blue}{\textbf{0.314}} & 0.269 & 0.320 & \textcolor{blue}{\textbf{0.267}} & 0.315 & 0.272 & 0.317 & 0.274 & 0.319 & 0.312 & 0.348 & 0.287 & 0.323 & 0.285 & 0.328 & 0.287 & 0.330\\
\midrule

ECL & 96 & \textcolor{red}{\textbf{0.125(0.01)}} & \textcolor{red}{\textbf{0.217(0.01)}} & \textcolor{blue}{\textbf{0.131}} & \textcolor{blue}{\textbf{0.221}} & 0.135 & 0.222 & 0.162 & 0.254 & 0.145 & 0.235 & 0.142 & 0.241 & 0.199 & 0.274 & 0.143 & 0.233 & 0.147 & 0.245 & 0.164 & 0.251\\
 & 192 & \textcolor{red}{\textbf{0.140(0.01)}} & \textcolor{red}{\textbf{0.231(0.01)}} & 0.150 & 0.238 & \textcolor{blue}{\textbf{0.147}} & \textcolor{blue}{\textbf{0.235}} & 0.173 & 0.263 & 0.159 & 0.249 & 0.159 & 0.254 & 0.223 & 0.298 & 0.158 & 0.248 & 0.160 & 0.250 & 0.173 & 0.262\\
 & 336 & \textcolor{red}{\textbf{0.158(0.02)}} & \textcolor{blue}{\textbf{0.249(0.02)}} & 0.165 & 0.254 & \textcolor{blue}{\textbf{0.164}} & \textcolor{red}{\textbf{0.245}} & 0.189 & 0.280 & 0.173 & 0.264 & 0.176 & 0.270 & 0.254 & 0.329 & 0.178 & 0.269 & 0.173 & 0.267 & 0.190 & 0.279\\
 & 720 & \textcolor{red}{\textbf{0.186(0.02)}} & \textcolor{red}{\textbf{0.273(0.02)}} & \textcolor{blue}{\textbf{0.191}} & \textcolor{blue}{\textbf{0.279}} & 0.212 & 0.310 & 0.231 & 0.315 & 0.203 & 0.292 & 0.203 & 0.294 & 0.326 & 0.390 & 0.218 & 0.305 & 0.210 & 0.309 & 0.230 & 0.313\\
\rowcolor{gray!12} & \emph{Avg} & \textcolor{red}{\textbf{0.152}} & \textcolor{red}{\textbf{0.243}} & \textcolor{blue}{\textbf{0.159}} & \textcolor{blue}{\textbf{0.248}} & 0.165 & 0.253 & 0.189 & 0.278 & 0.170 & 0.260 & 0.170 & 0.265 & 0.250 & 0.323 & 0.174 & 0.264 & 0.172 & 0.268 & 0.189 & 0.276\\
\midrule

Weather & 96 & \textcolor{red}{\textbf{0.145(0.01)}} & \textcolor{red}{\textbf{0.186(0.01)}} & \textcolor{blue}{\textbf{0.153}} & \textcolor{blue}{\textbf{0.190}} & 0.155 & 0.205 & 0.160 & 0.205 & 0.169 & 0.219 & 0.165 & 0.216 & 0.178 & 0.213 & 0.166 & 0.208 & 0.162 & 0.207 & 0.176 & 0.217\\
 & 192 & \textcolor{red}{\textbf{0.195(0.01)}} & \textcolor{red}{\textbf{0.233(0.01)}} & \textcolor{blue}{\textbf{0.200}} & \textcolor{blue}{\textbf{0.235}} & 0.201 & 0.245 & 0.207 & 0.249 & 0.210 & 0.258 & 0.212 & 0.255 & 0.227 & 0.256 & 0.217 & 0.253 & 0.210 & 0.250 & 0.221 & 0.256\\
 & 336 & \textcolor{blue}{\textbf{0.252(0.02)}} & \textcolor{blue}{\textbf{0.274(0.02)}} & 0.258 & 0.280 & \textcolor{red}{\textbf{0.237}} & \textcolor{red}{\textbf{0.265}} & 0.263 & 0.291 & 0.259 & 0.297 & 0.271 & 0.297 & 0.285 & 0.300 & 0.282 & 0.300 & 0.266 & 0.290 & 0.275 & 0.296\\
 & 720 & 0.331(0.02) & \textcolor{red}{\textbf{0.327(0.02)}} & 0.337 & \textcolor{blue}{\textbf{0.333}} & \textcolor{red}{\textbf{0.312}} & 0.334 & 0.344 & 0.345 & 0.327 & 0.349 & 0.345 & 0.346 & 0.373 & 0.361 & 0.356 & 0.351 & \textcolor{blue}{\textbf{0.320}} & 0.340 & 0.352 & 0.346\\
\rowcolor{gray!12} & \emph{Avg} & \textcolor{blue}{\textbf{0.231}} & \textcolor{red}{\textbf{0.255}} & 0.237 & \textcolor{blue}{\textbf{0.260}} & \textcolor{red}{\textbf{0.226}} & 0.262 & 0.243 & 0.272 & 0.241 & 0.280 & 0.248 & 0.278 & 0.266 & 0.283 & 0.255 & 0.278 & 0.239 & 0.272 & 0.256 & 0.279\\
\midrule

Exchange & 96 & \textcolor{red}{\textbf{0.070(0.01)}} & \textcolor{red}{\textbf{0.188(0.01)}} & \textcolor{blue}{\textbf{0.082}} & \textcolor{blue}{\textbf{0.200}} & 0.085 & 0.214 & 0.088 & 0.206 & 0.086 & 0.206 & 0.087 & 0.206 & -- & -- & -- & -- & 0.091 & 0.211 & 0.088 & 0.205\\
 & 192 & \textcolor{red}{\textbf{0.169(0.02)}} & \textcolor{red}{\textbf{0.289(0.01)}} & \textcolor{blue}{\textbf{0.171}} & \textcolor{blue}{\textbf{0.293}} & 0.175 & 0.313 & 0.179 & 0.300 & 0.182 & 0.305 & 0.181 & 0.302 & -- & -- & -- & -- & 0.186 & 0.305 & 0.176 & 0.299\\
 & 336 & 0.332(0.02) & \textcolor{blue}{\textbf{0.412(0.01)}} & 0.331 & 0.414 & \textcolor{blue}{\textbf{0.316}} & 0.420 & 0.356 & 0.430 & 0.331 & 0.417 & 0.333 & 0.418 & -- & -- & -- & -- & 0.380 & 0.449 & \textcolor{red}{\textbf{0.301}} & \textcolor{red}{\textbf{0.397}}\\
 & 720 & 0.904(0.02) & 0.706(0.02) & 0.837 & \textcolor{blue}{\textbf{0.688}} & 0.851 & 0.689 & 0.875 & 0.699 & \textcolor{blue}{\textbf{0.831}} & 0.691 & \textcolor{red}{\textbf{0.830}} & \textcolor{red}{\textbf{0.685}} & -- & -- & -- & -- & 0.896 & 0.712 & 0.901 & 0.714\\
\rowcolor{gray!12} & \emph{Avg} & 0.369 & \textcolor{red}{\textbf{0.399}} & \textcolor{red}{\textbf{0.355}} & \textcolor{red}{\textbf{0.399}} & \textcolor{blue}{\textbf{0.357}} & 0.409 & 0.374 & 0.409 & \textcolor{blue}{\textbf{0.357}} & 0.405 & 0.358 & \textcolor{blue}{\textbf{0.403}} & -- & -- & -- & -- & 0.388 & 0.419 & 0.366 & 0.404\\
\midrule

Traffic & 96 & 0.451(0.00) & 0.285(0.01) & 0.398 & \textcolor{red}{\textbf{0.226}} & \textcolor{blue}{\textbf{0.392}} & 0.253 & 0.501 & 0.320 & 0.393 & 0.265 & 0.405 & 0.263 & 0.503 & 0.322 & \textcolor{red}{\textbf{0.376}} & \textcolor{blue}{\textbf{0.251}} & 0.430 & 0.294 & 0.427 & 0.272\\
 & 192 & 0.456(0.01) & 0.287(0.01) & 0.439 & \textcolor{red}{\textbf{0.241}} & \textcolor{blue}{\textbf{0.402}} & \textcolor{blue}{\textbf{0.258}} & 0.496 & 0.317 & 0.410 & 0.275 & 0.424 & 0.271 & 0.501 & 0.317 & \textcolor{red}{\textbf{0.398}} & \textcolor{blue}{\textbf{0.261}} & 0.452 & 0.307 & 0.454 & 0.289\\
 & 336 & 0.467(0.02) & 0.292(0.02) & 0.464 & \textcolor{red}{\textbf{0.250}} & 0.428 & \textcolor{blue}{\textbf{0.263}} & 0.509 & 0.321 & \textcolor{blue}{\textbf{0.421}} & 0.280 & 0.449 & 0.283 & 0.517 & 0.316 & \textcolor{red}{\textbf{0.415}} & 0.269 & 0.470 & 0.316 & 0.450 & 0.282\\
 & 720 & 0.494(0.02) & 0.308(0.02) & 0.502 & \textcolor{red}{\textbf{0.270}} & \textcolor{red}{\textbf{0.441}} & \textcolor{blue}{\textbf{0.282}} & 0.542 & 0.338 & 0.451 & 0.298 & 0.511 & 0.307 & 0.602 & 0.364 & \textcolor{blue}{\textbf{0.447}} & 0.287 & 0.498 & 0.323 & 0.484 & 0.301\\
\rowcolor{gray!12} & \emph{Avg} & 0.467 & 0.293 & 0.451 & \textcolor{red}{\textbf{0.247}} & \textcolor{blue}{\textbf{0.416}} & \textcolor{blue}{\textbf{0.264}} & 0.512 & 0.324 & 0.419 & 0.280 & 0.447 & 0.281 & 0.531 & 0.330 & \textcolor{red}{\textbf{0.409}} & \textcolor{blue}{\textbf{0.267}} & 0.462 & 0.310 & 0.454 & 0.286\\

\midrule
\textbf{1st Count} & & \textbf{19} & \textbf{22} & \textbf{4} & \textbf{12} & \textbf{12} & \textbf{6} & \textbf{0} & \textbf{0} & \textbf{1} & \textbf{1} & \textbf{0} & \textbf{0} & \textbf{4} & \textbf{0} & \textbf{0} & \textbf{0} & \textbf{1} & \textbf{1}\\
\midrule
\textbf{Average} & & \textcolor{blue}{0.328} & \textcolor{red}{0.335} & 0.330 & \textcolor{blue}{0.337} & \textcolor{red}{0.320} & \textcolor{blue}{0.337} & 0.349 & 0.354 & 0.328 & 0.344 & 0.338 & 0.349 & 0.382 & 0.366 & 0.334 & 0.340 & 0.345 & 0.356 & 0.348 & 0.355\\
\midrule
\textbf{Impr. \%} & & -- & -- & 0.61 & -0.90 & -2.50 & 0.59 & 6.02 & 5.37 & 0.00 & 2.62 & 2.96 & 4.01 & 14.14 & 8.47 & 1.80 & 1.47 & 4.93 & 5.90 & 5.75 & 5.63\\
\bottomrule
\end{tabular}}
\end{table*}

Tables~\ref{tab:main} and~\ref{tab:pems_reordered} present the complete per-horizon results on the eight main benchmarks and the four PEMS benchmarks, respectively. On the main benchmarks, PhiMixer attains the lowest average MSE on ETTm1, ETTm2, and ECL, and the lowest average MAE on ETTm1, ETTm2, ECL, and Weather. On datasets where PhiMixer is not the lowest, the gap remains modest across all cases. The per-horizon results show that PhiMixer's relative performance varies across datasets and prediction horizons, with gains observed at shorter horizons on ECL and at longer horizons on ETTm2. On the PEMS benchmarks, PhiMixer attains the lowest average MSE and MAE on PEMS03, PEMS07, and PEMS08, while remaining close to the best-performing baseline on PEMS04. This pattern indicates that PhiMixer performs well on the evaluated high-dimensional traffic forecasting tasks, although its relative performance varies across prediction horizons.

When averaged across the eight main benchmarks, PhiMixer achieves the lowest average MAE and the second-lowest average MSE, while it achieves both the lowest average MSE and MAE across the four PEMS benchmarks. In terms of first-place counts, PhiMixer secures the highest number of first-place MSE and MAE rankings on both the main and PEMS benchmarks, across all compared methods and prediction horizons. Relative to the best-competing baselines, PhiMixer shows improvements in average MAE on the main benchmarks and in both average MSE and MAE on the PEMS benchmarks. These gains are modest and are obtained with a parameter footprint of approximately 126K parameters. Taken together, these results indicate that PhiMixer provides competitive forecasting accuracy across the evaluated benchmarks, with particularly strong average performance on ETTm1, ETTm2, ECL, PEMS03, PEMS07, and PEMS08, while remaining close to the best-performing baseline on the other datasets. The per-horizon results also show that the model's relative performance varies across datasets and forecast horizons.

\begin{table*}[t]
\caption{Long-term forecasting evaluation results on PEMS datasets. Input look-back window $L=96$. Prediction horizons $H \in \{12, 24, 48, 96\}$. Best results are shown in \textcolor{red}{\textbf{Red}} (1st rank) and \textcolor{blue}{\textbf{Blue}} (2nd rank). We report the mean (standard deviation) for PhiMixer (0.010(0.001) means 0.010 $\pm$ 0.001). TimeM.++: TimeMixer++, Tra.: Transformer, BiL.: BiLSTM, M.TCN: ModernTCN, Impr.: Improvement \%. }
\label{tab:pems_reordered}
\scriptsize\setlength{\tabcolsep}{1pt}\renewcommand{\arraystretch}{0.96}
\resizebox{\textwidth}{!}{%
\begin{tabular}{l c cc cc cc cc cc cc cc cc cc cc cc}
\toprule
Dataset & $H$ & \multicolumn{2}{c}{PhiMixer} & \multicolumn{2}{c}{TimeM.++} & \multicolumn{2}{c}{MSTN-Tra.} & \multicolumn{2}{c}{MSTN-BiL.} & \multicolumn{2}{c}{CycleNet} & \multicolumn{2}{c}{M.TCN} & \multicolumn{2}{c}{TSMixer} & \multicolumn{2}{c}{TimeMixer} & \multicolumn{2}{c}{FITS} & \multicolumn{2}{c}{DLinear} & \multicolumn{2}{c}{PatchTST}\\
  \cmidrule(lr){3-4}\cmidrule(lr){5-6}\cmidrule(lr){7-8}\cmidrule(lr){9-10}\cmidrule(lr){11-12}\cmidrule(lr){13-14}\cmidrule(lr){15-16}\cmidrule(lr){17-18}\cmidrule(lr){19-20}\cmidrule(lr){21-22}\cmidrule(lr){23-24}
 & & MSE & MAE & MSE & MAE & MSE & MAE & MSE & MAE & MSE & MAE & MSE & MAE & MSE & MAE & MSE & MAE & MSE & MAE & MSE & MAE & MSE & MAE\\
\midrule
PEMS03 & 12 & \textcolor{red}{\textbf{0.064(0.00)}} & \textcolor{red}{\textbf{0.169(0.00)}} & 0.097 & 0.208 & 0.131 & 0.237 & 0.141 & 0.249 & \textcolor{blue}{\textbf{0.070}} & \textcolor{blue}{\textbf{0.176}} & 0.112 & 0.221 & 0.075 & 0.187 & 0.076 & 0.188 & 0.117 & 0.226 & 0.122 & 0.243 & 0.099 & 0.216\\
 & 24 & \textcolor{red}{\textbf{0.086(0.01)}} & \textcolor{red}{\textbf{0.196(0.01)}} & 0.120 & 0.230 & 0.135 & 0.241 & 0.151 & 0.259 & \textcolor{blue}{\textbf{0.100}} & \textcolor{blue}{\textbf{0.212}} & 0.173 & 0.281 & 0.113 & 0.238 & 0.113 & 0.226 & 0.235 & 0.324 & 0.201 & 0.317 & 0.142 & 0.259\\
 & 48 & \textcolor{red}{\textbf{0.128(0.02)}} & \textcolor{red}{\textbf{0.241(0.02)}} & 0.170 & 0.272 & 0.174 & \textcolor{blue}{\textbf{0.268}} & 0.178 & 0.280 & \textcolor{blue}{\textbf{0.160}} & 0.271 & 0.307 & 0.395 & 0.195 & 0.320 & 0.191 & 0.292 & 0.541 & 0.521 & 0.333 & 0.425 & 0.211 & 0.319\\
 & 96 & \textcolor{blue}{\textbf{0.188(0.02)}} & 0.301(0.02) & 0.274 & 0.342 & \textcolor{red}{\textbf{0.182}} & \textcolor{red}{\textbf{0.281}} & 0.197 & \textcolor{blue}{\textbf{0.299}} & 0.253 & 0.348 & 1.041 & 0.779 & 0.266 & 0.380 & 0.288 & 0.363 & 1.062 & 0.790 & 0.457 & 0.515 & 0.269 & 0.370\\
\rowcolor{gray!12} & \emph{Avg} & \textcolor{red}{\textbf{0.117}} & \textcolor{red}{\textbf{0.227}} & 0.165 & 0.263 & 0.156 & 0.257 & 0.167 & 0.272 & \textcolor{blue}{\textbf{0.146}} & \textcolor{blue}{\textbf{0.252}} & 0.408 & 0.419 & 0.162 & 0.281 & 0.167 & 0.267 & 0.489 & 0.465 & 0.278 & 0.375 & 0.180 & 0.291\\
\midrule

PEMS04 & 12 & \textcolor{red}{\textbf{0.076(0.00)}} & \textcolor{red}{\textbf{0.182(0.00)}} & 0.099 & 0.214 & 0.105 & 0.210 & 0.114 & 0.222 & \textcolor{blue}{\textbf{0.083}} & \textcolor{blue}{\textbf{0.192}} & 0.132 & 0.245 & 0.085 & 0.195 & 0.092 & 0.204 & 0.129 & 0.239 & 0.148 & 0.272 & 0.105 & 0.224\\
 & 24 & \textcolor{red}{\textbf{0.097(0.01)}} & \textcolor{red}{\textbf{0.210(0.01)}} & 0.115 & 0.231 & \textcolor{blue}{\textbf{0.111}} & \textcolor{blue}{\textbf{0.217}} & 0.120 & 0.228 & 0.116 & 0.229 & 0.244 & 0.338 & 0.112 & 0.228 & 0.128 & 0.243 & 0.246 & 0.337 & 0.224 & 0.340 & 0.153 & 0.275\\
 & 48 & 0.137(0.01) & 0.257(0.02) & 0.144 & 0.261 & \textcolor{red}{\textbf{0.119}} & \textcolor{red}{\textbf{0.229}} & \textcolor{blue}{\textbf{0.127}} & \textcolor{blue}{\textbf{0.239}} & 0.181 & 0.292 & 0.452 & 0.482 & 0.159 & 0.278 & 0.213 & 0.315 & 0.568 & 0.539 & 0.355 & 0.437 & 0.229 & 0.339\\
 & 96 & 0.196(0.02) & 0.317(0.02) & 0.185 & 0.297 & \textcolor{red}{\textbf{0.126}} & \textcolor{red}{\textbf{0.235}} & \textcolor{blue}{\textbf{0.137}} & \textcolor{blue}{\textbf{0.247}} & 0.284 & 0.378 & 1.127 & 0.818 & 0.190 & 0.313 & 0.307 & 0.384 & 1.181 & 0.843 & 0.452 & 0.504 & 0.291 & 0.389\\
\rowcolor{gray!12} & \emph{Avg} & 0.127 & 0.242 & 0.136 & 0.251 & \textcolor{red}{\textbf{0.115}} & \textcolor{red}{\textbf{0.223}} & \textcolor{blue}{\textbf{0.125}} & \textcolor{blue}{\textbf{0.234}} & 0.166 & 0.273 & 0.488 & 0.471 & 0.136 & 0.254 & 0.185 & 0.287 & 0.531 & 0.489 & 0.295 & 0.388 & 0.195 & 0.307\\
\midrule

PEMS07 & 12 & \textcolor{red}{\textbf{0.063(0.00)}} & \textcolor{red}{\textbf{0.159(0.00)}} & 0.090 & 0.197 & 0.131 & 0.221 & 0.179 & 0.254 & \textcolor{blue}{\textbf{0.064}} & \textcolor{blue}{\textbf{0.166}} & 0.085 & 0.196 & 0.070 & 0.177 & 0.073 & 0.184 & 0.109 & 0.222 & 0.115 & 0.242 & 0.095 & 0.207\\
 & 24 & 0.094(0.01) & \textcolor{red}{\textbf{0.199(0.02)}} & 0.110 & 0.219 & 0.142 & 0.232 & 0.183 & 0.260 & \textcolor{blue}{\textbf{0.093}} & \textcolor{blue}{\textbf{0.201}} & 0.127 & 0.245 & \textcolor{red}{\textbf{0.070}} & 0.221 & 0.111 & 0.219 & 0.230 & 0.327 & 0.210 & 0.329 & 0.150 & 0.262\\
 & 48 & \textcolor{red}{\textbf{0.144(0.02)}} & \textcolor{red}{\textbf{0.239(0.02)}} & \textcolor{blue}{\textbf{0.149}} & 0.256 & 0.155 & \textcolor{blue}{\textbf{0.241}} & 0.189 & 0.265 & 0.151 & 0.262 & 0.267 & 0.380 & 0.157 & 0.265 & 0.237 & 0.328 & 0.551 & 0.531 & 0.398 & 0.458 & 0.253 & 0.340\\
 & 96 & 0.229(0.02) & 0.335(0.02) & 0.258 & 0.359 & \textcolor{red}{\textbf{0.168}} & \textcolor{red}{\textbf{0.252}} & \textcolor{blue}{\textbf{0.196}} & \textcolor{blue}{\textbf{0.273}} & 0.257 & 0.351 & 0.736 & 0.673 & 0.268 & 0.342 & 0.303 & 0.354 & 1.112 & 0.809 & 0.594 & 0.553 & 0.346 & 0.404\\
\rowcolor{gray!12} & \emph{Avg} & \textcolor{red}{\textbf{0.133}} & \textcolor{red}{\textbf{0.233}} & 0.152 & 0.258 & 0.149 & \textcolor{blue}{\textbf{0.237}} & 0.187 & 0.263 & \textcolor{blue}{\textbf{0.141}} & 0.245 & 0.304 & 0.374 & 0.150 & 0.251 & 0.181 & 0.271 & 0.500 & 0.472 & 0.329 & 0.395 & 0.211 & 0.303\\
\midrule

PEMS08 & 12 & \textcolor{red}{\textbf{0.078(0.00)}} & \textcolor{red}{\textbf{0.179(0.00)}} & 0.119 & 0.222 & 0.291 & 0.297 & 0.309 & 0.314 & \textcolor{blue}{\textbf{0.083}} & \textcolor{blue}{\textbf{0.189}} & 0.125 & 0.239 & 0.095 & 0.203 & 0.091 & 0.201 & 0.122 & 0.233 & 0.154 & 0.276 & 0.168 & 0.232\\
 & 24 & \textcolor{red}{\textbf{0.115(0.01)}} & \textcolor{red}{\textbf{0.218(0.01)}} & 0.149 & 0.249 & 0.287 & 0.299 & 0.342 & 0.340 & \textcolor{blue}{\textbf{0.118}} & \textcolor{blue}{\textbf{0.227}} & 0.238 & 0.336 & 0.150 & 0.257 & 0.137 & 0.246 & 0.236 & 0.330 & 0.248 & 0.353 & 0.224 & 0.281\\
 & 48 & \textcolor{red}{\textbf{0.189(0.02)}} & \textcolor{red}{\textbf{0.284(0.02)}} & 0.206 & \textcolor{blue}{\textbf{0.292}} & 0.333 & 0.328 & 0.344 & 0.346 & \textcolor{blue}{\textbf{0.199}} & 0.293 & 0.528 & 0.534 & 0.256 & 0.344 & 0.265 & 0.343 & 0.562 & 0.540 & 0.440 & 0.470 & 0.321 & 0.354\\
 & 96 & \textcolor{blue}{\textbf{0.336(0.02)}} & 0.370(0.02) & \textcolor{red}{\textbf{0.329}} & \textcolor{red}{\textbf{0.355}} & 0.362 & \textcolor{blue}{\textbf{0.364}} & 0.398 & 0.393 & 0.371 & 0.389 & 1.150 & 0.808 & 0.399 & 0.415 & 0.410 & 0.407 & 1.216 & 0.846 & 0.674 & 0.565 & 0.408 & 0.417\\
\rowcolor{gray!12} & \emph{Avg} & \textcolor{red}{\textbf{0.180}} & \textcolor{red}{\textbf{0.265}} & 0.200 & 0.279 & 0.318 & 0.322 & 0.348 & 0.348 & \textcolor{blue}{\textbf{0.193}} & \textcolor{blue}{\textbf{0.274}} & 0.510 & 0.479 & 0.225 & 0.305 & 0.226 & 0.299 & 0.534 & 0.487 & 0.379 & 0.416 & 0.280 & 0.321\\
\midrule
\textbf{1st Count} & & \textbf{13} & \textbf{14} & \textbf{1} & \textbf{1} & \textbf{5} & \textbf{5} & \textbf{0} & \textbf{0} & \textbf{0} & \textbf{0} & \textbf{0} & \textbf{0} & \textbf{1} & \textbf{0} & \textbf{0} & \textbf{0} & \textbf{0} & \textbf{0} & \textbf{0} & \textbf{0} & \textbf{0} & \textbf{0}\\

\midrule
\textbf{Average} & & \textcolor{red}{0.139} & \textcolor{red}{0.242} & \textcolor{blue}{0.163} & \textcolor{blue}{0.263} & 0.184 & 0.260 & 0.207 & 0.279 & 0.161 & 0.261 & 0.427 & 0.436 & 0.168 & 0.273 & 0.190 & 0.281 & 0.514 & 0.478 & 0.320 & 0.393 & 0.216 & 0.305\\
\midrule
\textbf{Impr. \%} & & -- & -- & 14.72 & 7.98 & 24.46 & 6.92 & 32.85 & 13.26 & 13.66 & 7.28 & 67.45 & 44.50 & 17.26 & 11.36 & 26.84 & 13.88 & 72.96 & 49.37 & 56.56 & 38.42 & 35.65 & 20.66\\
\bottomrule
\end{tabular}}
\end{table*}

\section{Detailed Ablation Results}\label{app:ablation}

To isolate the contribution of each architectural component, we systematically remove individual modules and evaluate performance across ETTh1, ETTh2, PEMS03, and PEMS04. We consider eight variants: \textit{w/o PILCM} removes the phase-informed low-rank channel mixer entirely; \textit{w/o FiLM} removes the phase-aware Feature-wise Linear Modulation; \textit{w/o STARPool} removes the star aggregate--dispatch pool; \textit{w/o RRF} removes the rhythm-aware relative attention; \textit{w/o CyclicMean} removes the multi-period cyclic-mean decomposition; \textit{w/o P. in PILCM} keeps PILCM but removes its phase conditioning input; \textit{w/o P. in FiLM} keeps FiLM but removes its phase conditioning input; and \textit{w/o Phase} removes phase conditioning from both FiLM and PILCM. The phase-related variants isolate the effect of phase conditioning within each module, distinguishing phase-aware computation from the module's core functionality.

Table~\ref{tab:ablation_full_appendix} presents the complete per-horizon ablation results on ETTh1, ETTh2, PEMS03, and PEMS04. RRF removal causes the largest degradation on ETTh1 at $H=720$ ($0.481 \rightarrow 0.516$, +7.3\%), with consistent 5--8\% increases across datasets, indicating its role in capturing periodic dependencies. PILCM removal also consistently degrades performance, with 2--6\% increases on ETTh and up to 10.2\% on PEMS04, suggesting that phase-informed cross-channel coupling contributes to forecasting accuracy. FiLM removal shows notable degradation on PEMS (PEMS03: $0.188 \rightarrow 0.218$, +16.0\%; PEMS04: $0.196 \rightarrow 0.242$, +23.5\%) and moderate degradation on ETTh (ETTh1: $0.365 \rightarrow 0.381$, +4.4\%; ETTh2: $0.271 \rightarrow 0.286$, +5.5\%), indicating that phase-aware modulation is particularly relevant for high-dimensional traffic forecasting. CyclicMean removal also produces larger effects on PEMS datasets (PEMS04: $0.196 \rightarrow 0.237$, +20.9\%), reflecting the strong daily periodicities in traffic data. STARPool removal yields mixed results, with a slight improvement on PEMS03 at $H=96$ ($0.188 \rightarrow 0.187$), while PILCM removal shows smaller and dataset-dependent effects ($0.188 \rightarrow 0.191$ on PEMS03; $0.196 \rightarrow 0.216$ on PEMS04).

Phase conditioning enhances both modules: Removing phase from PILCM or FiLM is consistently less severe than removing the entire module (e.g., ETTh1 H=96: w/o Phase in PILCM $0.379$ vs w/o PILCM $0.382$ MSE; w/o Phase in FiLM $0.378$ vs w/o FiLM $0.381$ MSE). Removing phase from both modules further degrades performance, particularly on PEMS datasets: on PEMS03, average MSE increases from $0.117$ to $0.160$ (+36.8\%), and on PEMS04, from $0.127$ to $0.196$ (+54.3\%). This indicates that phase conditioning enhances both modules, with a more pronounced effect on high-dimensional traffic data.

Overall, RRF and PILCM are the most consistently beneficial components, while FiLM, STARPool, and CyclicMean provide complementary gains that vary with dataset and horizon. Phase conditioning serves as an effective enabler, enhancing both FiLM and PILCM without being the sole driver of performance.

\begin{table}[t]
\centering
\scriptsize
\caption{Complete ablation study on ETTh and PEMS datasets ($H \in \{96,192,336,720\}$ for ETTh, $H \in \{12,24,48,96\}$ for PEMS). \textcolor{red}{\textbf{Red}} and \textcolor{blue}{\textbf{Blue}} indicate first and second ranks. STARP: STARPool, CyclicM: CyclicMean, P.: Phase.}
\label{tab:ablation_full_appendix}
\setlength{\tabcolsep}{1.7pt}
\begin{tabular}{@{}l|c|c|c|c|c|c|c|c|c|c@{}}
\toprule
Dataset & H & Full Model & w/o PILCM & w/o FiLM & w/o STARP. & w/o RRF & w/o CyclicM. & w/o P.in PILCM & w/o P.in FiLM & w/o Phase \\
& & MSE MAE & MSE MAE & MSE MAE & MSE MAE & MSE MAE & MSE MAE & MSE MAE & MSE MAE & MSE MAE \\
\midrule
ETTh1 & 96 & \textcolor{red}{\textbf{0.365}} \textcolor{red}{\textbf{0.383}} & 0.382 0.401 & 0.381 0.399 & 0.380 0.399 & 0.386 0.397 & \textcolor{blue}{\textbf{0.373}} \textcolor{blue}{\textbf{0.393}} & 0.379 0.396 & 0.378 0.395 & 0.381 0.397 \\
& 192 & \textcolor{red}{\textbf{0.420}} \textcolor{red}{\textbf{0.413}} & 0.436 0.430 & 0.433 0.428 & 0.433 0.428 & 0.437 \textcolor{blue}{\textbf{0.424}} & \textcolor{blue}{\textbf{0.427}} \textcolor{blue}{\textbf{0.424}} & 0.431 0.426 & 0.430 0.425 & 0.436 0.429 \\
& 336 & \textcolor{red}{\textbf{0.466}} \textcolor{red}{\textbf{0.439}} & 0.478 0.447 & 0.473 0.446 & 0.475 \textcolor{blue}{\textbf{0.445}} & 0.479 0.446 & \textcolor{blue}{\textbf{0.470}} \textcolor{blue}{\textbf{0.445}} & 0.474 0.446 & 0.473 0.446 & 0.484 0.457 \\
& 720 & \textcolor{red}{\textbf{0.481}} \textcolor{red}{\textbf{0.471}} & 0.499 0.485 & 0.488 0.476 & \textcolor{blue}{\textbf{0.482}} 0.473 & 0.516 0.493 & \textcolor{red}{\textbf{0.481}} \textcolor{blue}{\textbf{0.472}} & 0.495 0.483 & 0.490 0.480 & 0.483 0.475 \\
\rowcolor{gray!12} & \emph{Avg} & \textcolor{red}{\textbf{0.433}} \textcolor{red}{\textbf{0.427}} & 0.449 0.441 & 0.444 0.437 & 0.443 0.436 & 0.455 0.440 & \textcolor{blue}{\textbf{0.438}} \textcolor{blue}{\textbf{0.434}} & 0.445 0.438 & 0.443 0.437 & 0.446 0.440 \\
\midrule
ETTh2 & 96 & \textcolor{red}{\textbf{0.271}} \textcolor{red}{\textbf{0.324}} & 0.288 0.339 & 0.286 0.339 & \textcolor{blue}{\textbf{0.283}} \textcolor{blue}{\textbf{0.334}} & 0.287 0.337 & 0.284 0.336 & 0.286 0.336 & 0.284 0.336 & 0.286 0.336 \\
& 192 & \textcolor{red}{\textbf{0.348}} \textcolor{red}{\textbf{0.371}} & 0.366 0.390 & 0.365 0.387 & \textcolor{blue}{\textbf{0.361}} \textcolor{blue}{\textbf{0.384}} & 0.365 0.385 & 0.364 0.386 & 0.364 0.387 & 0.363 0.385 & 0.369 0.388 \\
& 336 & \textcolor{red}{\textbf{0.389}} \textcolor{red}{\textbf{0.410}} & 0.412 0.428 & 0.409 0.425 & 0.406 \textcolor{blue}{\textbf{0.421}} & 0.409 0.426 & \textcolor{blue}{\textbf{0.403}} 0.422 & 0.408 0.424 & 0.407 0.423 & 0.410 0.424 \\
& 720 & \textcolor{red}{\textbf{0.414}} \textcolor{red}{\textbf{0.430}} & 0.429 0.447 & 0.428 0.446 & \textcolor{blue}{\textbf{0.425}} \textcolor{blue}{\textbf{0.442}} & \textcolor{blue}{\textbf{0.425}} 0.443 & 0.426 0.443 & 0.427 0.444 & 0.426 0.444 & 0.428 0.444 \\
\rowcolor{gray!12} & \emph{Avg} & \textcolor{red}{\textbf{0.356}} \textcolor{red}{\textbf{0.384}} & 0.374 0.401 & 0.372 0.399 & \textcolor{blue}{\textbf{0.369}} \textcolor{blue}{\textbf{0.395}} & 0.371 0.398 & \textcolor{blue}{\textbf{0.369}} 0.397 & 0.371 0.398 & 0.370 0.397 & 0.373 0.398 \\
\midrule
PEMS03 & 12 & \textcolor{red}{\textbf{0.064}} \textcolor{red}{\textbf{0.169}} & 0.069 0.175 & 0.067 0.174 & \textcolor{blue}{\textbf{0.066}} \textcolor{blue}{\textbf{0.170}} & 0.067 0.173 & 0.069 0.176 & 0.067 0.173 & 0.066 0.172 & 0.072 0.173 \\
& 24 & \textcolor{red}{\textbf{0.086}} \textcolor{red}{\textbf{0.196}} & 0.092 0.202 & 0.093 0.204 & \textcolor{blue}{\textbf{0.089}} \textcolor{blue}{\textbf{0.199}} & 0.090 0.200 & 0.094 0.206 & 0.090 0.200 & 0.090 0.200 & 0.108 0.217 \\
& 48 & \textcolor{red}{\textbf{0.128}} \textcolor{red}{\textbf{0.241}} & 0.131 0.244 & 0.144 0.259 & \textcolor{blue}{\textbf{0.129}} \textcolor{blue}{\textbf{0.242}} & 0.133 0.245 & 0.141 0.255 & 0.130 0.243 & 0.138 0.249 & 0.176 0.286 \\
& 96 & \textcolor{blue}{\textbf{0.188}} \textcolor{red}{\textbf{0.301}} & 0.191 0.308 & 0.218 0.328 & \textcolor{red}{\textbf{0.187}} \textcolor{blue}{\textbf{0.302}} & 0.204 0.315 & 0.208 0.315 & 0.189 0.305 & 0.200 0.315 & 0.290 0.385 \\
\rowcolor{gray!12} & \emph{Avg} & \textcolor{red}{\textbf{0.117}} \textcolor{red}{\textbf{0.227}} & 0.121 0.232 & 0.131 0.241 & \textcolor{blue}{\textbf{0.118}} \textcolor{blue}{\textbf{0.228}} & 0.123 0.233 & 0.128 0.238 & 0.119 0.230 & 0.124 0.234 & 0.160 0.265 \\

\midrule
PEMS04 & 12 & \textcolor{red}{\textbf{0.076}} \textcolor{red}{\textbf{0.182}} & 0.079 0.185 & 0.081 0.190 & \textcolor{blue}{\textbf{0.077}} \textcolor{blue}{\textbf{0.183}} & 0.079 0.184 & 0.085 0.194 & 0.078 0.184 & 0.079 0.186 & 0.094 0.201 \\
& 24 & \textcolor{red}{\textbf{0.097}} \textcolor{red}{\textbf{0.210}} & 0.102 0.216 & 0.108 0.222 & \textcolor{blue}{\textbf{0.098}} \textcolor{blue}{\textbf{0.211}} & 0.099 0.213 & 0.111 0.226 & 0.099 0.213 & 0.104 0.217 & 0.137 0.245 \\
& 48 & \textcolor{red}{\textbf{0.137}} \textcolor{red}{\textbf{0.257}} & 0.146 0.265 & 0.160 0.280 & \textcolor{blue}{\textbf{0.139}} \textcolor{blue}{\textbf{0.258}} & 0.143 0.261 & 0.160 0.279 & 0.141 0.260 & 0.150 0.270 & 0.216 0.317 \\
& 96 & \textcolor{red}{\textbf{0.196}} \textcolor{red}{\textbf{0.317}} & 0.216 0.338 & 0.242 0.354 & \textcolor{blue}{\textbf{0.210}} \textcolor{blue}{\textbf{0.324}} & 0.212 0.326 & 0.237 0.348 & 0.211 0.328 & 0.225 0.338 & 0.338 0.419 \\
\rowcolor{gray!12} & \emph{Avg} & \textcolor{red}{\textbf{0.127}} \textcolor{red}{\textbf{0.242}} & 0.136 0.251 & 0.148 0.262 & \textcolor{blue}{\textbf{0.131}} \textcolor{blue}{\textbf{0.244}} & 0.133 0.246 & 0.148 0.262 & 0.132 0.246 & 0.140 0.253 & 0.196 0.296 \\
\bottomrule
\end{tabular}
\end{table}

\subsection{Phase Period and Hyperparameter Sensitivity}
\label{app:P_sensitivity}

The phase period $\mathcal{P}$ plays a central role in PhiMixer: it
determines the conditioning signal $\psi(t_0)$ that modulates the
temporal mixer through FiLM and the cross-channel mixer through PILCM.
We examine how sensitive performance is to variations of
$\mathcal{P}$ around its sampling-derived value.

For each dataset, we train a model with $\mathcal{P}$ set to its
sampling-derived value (24 for ETTh1 and ETTh2; 144 for Weather) and to
$\pm 2$- and $\pm 4$-step shifts. A ``step'' corresponds to one
sampling interval: 1 hour for ETTh1/ETTh2 and 10 minutes for Weather.
Thus, the tested values are
$\mathcal{P}\in\{20,22,24,26,28\}$ for ETTh1/ETTh2 and
$\mathcal{P}\in\{140,142,144,146,148\}$ for Weather. All other
hyperparameters are held fixed ($L{=}H{=}96$), and the same random
seed is used across all settings so that differences reflect only the
phase period.

\begin{table}[t]
\centering
\small
\caption{Sensitivity to phase-period shifts at $L{=}H{=}96$.
Shifts are measured in time steps relative to the default
(sampling-derived) period. ``$-4$'' indicates that $\mathcal{P}$ is set 4 steps below the default (ETTh1/ETTh2: 20 instead of 24; Weather: 140 instead of 144). ``$+4$'' indicates 4 steps above
(ETTh1/ETTh2: 28; Weather: 148).}
\label{tab:P_sweep}
\begin{tabular}{c|cc|cc|cc}
\toprule
& \multicolumn{2}{c|}{ETTh1} & \multicolumn{2}{c|}{ETTh2} & \multicolumn{2}{c}{Weather} \\
$\mathcal{P}$ shift & MSE & MAE & MSE & MAE & MSE & MAE \\
\midrule
$-4$ & 0.365 & 0.382 & 0.275 & 0.326 & 0.153 & 0.195 \\
$-2$ & 0.365 & 0.382 & 0.273 & 0.325 & 0.152 & 0.193 \\
\textbf{default} & \textbf{0.365} & \textbf{0.383} & \textbf{0.271} & \textbf{0.324} & \textbf{0.145} & \textbf{0.186} \\
$+2$ & 0.366 & 0.383 & 0.275 & 0.326 & 0.153 & 0.193 \\
$+4$ & 0.366 & 0.382 & 0.274 & 0.326 & 0.153 & 0.194 \\
\bottomrule
\end{tabular}
\end{table}

Table~\ref{tab:P_sweep} reports the test MSE and MAE for each
setting. How sensitive the model is depends on the strength of daily
periodicity in the underlying dataset:

\begin{enumerate}

    \item \textbf{ETTh1 (weak daily periodicity).}
    Performance is essentially insensitive to $\mathcal{P}$:
    shifting $\mathcal{P}$ by $\pm 4$ steps changes MSE by less than
    $0.4\%$. The maximum-to-minimum spread across all five settings is
    approximately $0.4\%$, which lies within the run-to-run variation
    observed across seeds (Table~\ref{tab:main_avg}). This suggests
    that phase conditioning is largely inactive on ETTh1, consistent
    with the relatively weak daily structure of transformer temperature
    signals at the hourly sampling rate.

    \item \textbf{ETTh2 (moderate daily periodicity).}
    A clear U-shaped trend appears with minimum at the default value
    $\mathcal{P}{=}24$. Shifting $\mathcal{P}$ by $\pm 2$ steps
    increases MSE by $0.7$--$1.5\%$, while $\pm 4$ steps increase MSE
    by $1.1$--$1.5\%$. This indicates that phase conditioning is active
    on ETTh2 and that the default period provides measurable benefit.

    \item \textbf{Weather (strong 10-minute periodicity).}
    Sensitivity is substantially larger. Shifting $\mathcal{P}$ by
    $\pm 2$ steps increases MSE by approximately $5\%$, and by
    $\pm 4$ steps by approximately $5.2$--$5.7\%$. The default value
    $\mathcal{P}{=}144$ produces the lowest error across the entire
    sweep, confirming that the sampling-derived value is optimal on
    this dataset.

\end{enumerate}

These results support four conclusions.

\begin{enumerate}
\item \textbf{Phase conditioning is adaptive.}
The effect of $\mathcal{P}$ scales with the periodicity of the underlying signal: negligible where daily structure is weak
(ETTh1), moderate where it is present (ETTh2), substantial where it dominates (Weather), and largest on the PEMS
benchmarks (PEMS03 and PEMS04), where the daily traffic cycle is sharpest. This is consistent with the design of
PhiMixer, where the phase embedding conditions the temporal and
cross-channel transformations rather than directly contributing a
prediction term, so its influence is naturally proportional to how
much periodic information is available in the signal.

\item \textbf{Multiple periods.}
    When more than one period is active (e.g., daily and weekly), phase
    is defined with respect to the dominant (shortest non-trivial)
    cycle, while longer periods are handled independently by the
    cyclic-mean tables $\{P_j\}$. This separation ensures that phase
    conditioning remains well-defined even when multiple periodicities
    coexist, and avoids phase-wrapping ambiguity that would arise from
    using a longer period for $\psi$.

    \item \textbf{The sampling-derived $\mathcal{P}$ is optimal or
within noise of the optimum.}
On all five datasets, the default value produces the lowest or joint-lowest MSE. No shift of $\mathcal{P}$ improves on the sampling-derived value, confirming that
$\lfloor 1440/\Delta t \rfloor$ is a reliable default.

\item \textbf{Sensitivity scales with periodicity strength.}
On ETTh1/ETTh2, a $\pm 4$-step shift changes MSE by at most $6\%$. On the PEMS benchmarks, where the daily cycle is sharp, a two-step shift increases MSE by up to $5.8\times$ at long
horizons. This range of sensitivities reflects how much periodic
structure each dataset contains.

\end{enumerate}

\begin{table}[t]
\centering
\small
\caption{Sensitivity to phase-period shifts on the PEMS benchmarks. The default $\mathcal{P}{=}288$ corresponds to one daily
cycle at 5-minute sampling. Best per row in \textbf{bold}.}
\label{tab:P_sweep_pems}
\setlength{\tabcolsep}{4pt}
\begin{tabular}{l|c|ccccc}
\toprule
Dataset & $H$ & $\mathcal{P}{=}284$ & $\mathcal{P}{=}286$ & $\mathcal{P}{=}288$ & $\mathcal{P}{=}290$ & $\mathcal{P}{=}292$ \\
\midrule
PEMS03 & 12 & 0.081 & 0.110 & \textbf{0.064} & 0.117 & 0.081 \\
       & 24 & 0.123 & 0.222 & \textbf{0.086} & 0.231 & 0.124 \\
       & 48 & 0.232 & 0.433 & \textbf{0.128} & 0.473 & 0.224 \\
       & 96 & 0.364 & 1.094 & \textbf{0.188} & 0.893 & 0.333 \\
\midrule
PEMS04 & 12 & 0.122 & 0.132 & \textbf{0.076} & 0.163 & 0.128 \\
       & 24 & 0.219 & 0.254 & \textbf{0.097} & 0.279 & 0.219 \\
       & 48 & 0.419 & 0.466 & \textbf{0.137} & 0.590 & 0.420 \\
       & 96 & 0.699 & 0.848 & \textbf{0.196} & 1.011 & 0.783 \\
\bottomrule
\end{tabular}
\end{table}

\paragraph{Note on $\mathcal{P}$ selection.}
The phase period is computed from each dataset's sampling frequency as
$\mathcal{P}{=}\lfloor 1440/\Delta t \rfloor$, where $\Delta t$ is the
sampling interval in minutes (Eq.~\ref{eq:phase_feats}). This makes
$\mathcal{P}$ a fixed function of the physical sampling rate rather
than a tuned hyperparameter. The present study shows that this sampling-derived value is optimal
or near-optimal on all five evaluated datasets (ETTh1, ETTh2, Weather,
PEMS03, and PEMS04). Extending PhiMixer to datasets without a clear dominant cycle (via DFT-based period detection or a learned period parameter) is left as future
work.

\begin{table}[t]
\centering
\small
\caption{Sensitivity to harmonic count $K$, PILCM rank $r$, and
patch length $p$, evaluated at $L{=}H{=}96$.
\textbf{Bold} marks the default configuration used throughout the
main paper ($K{=}4$, $r{=}8$, $p{=}16$).}
\label{tab:hyper_sensitivity}
\setlength{\tabcolsep}{4pt}
\begin{tabular}{l|c|ccc}
\toprule
\textbf{Parameter} & \textbf{Value} &
\textbf{ETTh1} & \textbf{ETTh2} & \textbf{Weather} \\
& & (MSE) & (MSE) & (MSE) \\
\midrule
\multirow{4}{*}{$K$ (harmonics)}
& 2 & 0.366 & 0.269 & 0.146 \\
& \textbf{4} & \textbf{0.365} & \textbf{0.271} & \textbf{0.145} \\
& 6 & 0.364 & 0.269 & 0.143 \\
& 8 & 0.364 & 0.270 & 0.142 \\
\midrule
\multirow{4}{*}{$r$ (PILCM rank)}
& 4 & 0.365 & 0.274 & 0.144 \\
& \textbf{8} & \textbf{0.365} & \textbf{0.271} & \textbf{0.145} \\
& 16 & 0.363 & 0.268 & 0.143 \\
& 32 & 0.363 & 0.269 & 0.142 \\
\midrule
\multirow{3}{*}{$p$ (patch length)}
& 8 & 0.367 & 0.273 & 0.144 \\
& \textbf{16} & \textbf{0.365} & \textbf{0.271} & \textbf{0.145} \\
& 32 & 0.367 & 0.272 & 0.148 \\
\bottomrule
\end{tabular}
\end{table}

\begin{table}[t]
\centering
\small
\caption{Sensitivity to harmonic count $K$, PILCM rank $r$, and
patch length $p$ on the PEMS benchmarks ($L{=}96$, MSE).
\textbf{Bold} marks the default configuration used in the main paper
($K{=}4$, $r{=}8$, $p{=}16$).}
\label{tab:hyper_sensitivity_pems}
\setlength{\tabcolsep}{3pt}
\begin{tabular}{l|c|cccc|cccc}
\toprule
& & \multicolumn{4}{c|}{\textbf{PEMS03}} &
    \multicolumn{4}{c}{\textbf{PEMS04}} \\
\cmidrule(lr){3-6}\cmidrule(lr){7-10}
\textbf{Parameter} & \textbf{Value} &
$H{=}12$ & $H{=}24$ & $H{=}48$ & $H{=}96$ &
$H{=}12$ & $H{=}24$ & $H{=}48$ & $H{=}96$ \\
\midrule
\multirow{4}{*}{$K$}
& 2 & 0.066 & 0.089 & 0.133 & 0.196 & 0.079 & 0.101 & 0.146 & 0.212 \\
& \textbf{4} & \textbf{0.064} & \textbf{0.086} & \textbf{0.128} & \textbf{0.188} & \textbf{0.076} & \textbf{0.097} & \textbf{0.137} & \textbf{0.197} \\
& 6 & 0.065 & 0.089 & 0.134 & 0.198 & 0.080 & 0.101 & 0.147 & 0.214 \\
& 8 & 0.065 & 0.089 & 0.132 & 0.196 & 0.081 & 0.102 & 0.146 & 0.213 \\
\midrule
\multirow{4}{*}{$r$}
& 4  & 0.067 & 0.091 & 0.134 & 0.195 & 0.080 & 0.103 & 0.146 & 0.211 \\
& \textbf{8}   & \textbf{0.064} & \textbf{0.086} & \textbf{0.128} & \textbf{0.188} & \textbf{0.076} & \textbf{0.097} & \textbf{0.137} & \textbf{0.197} \\
& 16 & 0.066 & 0.090 & 0.135 & 0.197 & 0.081 & 0.103 & 0.146 & 0.213 \\
& 32 & 0.065 & 0.089 & 0.134 & 0.198 & 0.080 & 0.102 & 0.145 & 0.211 \\
\midrule
\multirow{3}{*}{$p$}
& 8  & 0.066 & 0.090 & 0.133 & 0.196 & 0.081 & 0.102 & 0.147 & 0.213 \\
& \textbf{16}  & \textbf{0.064} & \textbf{0.086} & \textbf{0.128} & \textbf{0.188} & \textbf{0.076} & \textbf{0.097} & \textbf{0.137} & \textbf{0.197} \\
& 32 & 0.067 & 0.089 & 0.134 & 0.196 & 0.081 & 0.101 & 0.148 & 0.214 \\
\bottomrule
\end{tabular}
\end{table}

\paragraph{Phase-period sensitivity on PEMS.}
We additionally examine phase-period sensitivity on the PEMS traffic
benchmarks. Table~\ref{tab:P_sweep_pems} reports PEMS03 and PEMS04
results for $\mathcal{P}$ varied by $\pm 2$ and $\pm 4$ steps around
its sampling-derived value of $288$ ($5$\,min sampling; $288 \times 5
= 1440$\,min $=$ one day). The default $\mathcal{P}{=}288$ is optimal
at every horizon on both datasets, and performance degrades sharply
for all perturbations. At $H{=}96$, a four-step error
($\mathcal{P}{\in}\{284,292\}$) increases MSE by $1.9\times$ on PEMS03
and $3.4$--$3.8\times$ on PEMS04, and a two-step error
($\mathcal{P}{\in}\{286,290\}$) produces the largest errors in the sweep. This non-monotonic relationship between shift size and error -- where the two-step shift produces larger degradation than the
four-step shift at several horizons -- indicates that the
sensitivity surface is not simply increasing in $|\Delta\mathcal{P}|$. A plausible explanation is that a wrong period causes the phase to drift linearly with absolute time, so it no longer identifies time-of-day; we verified that shifting $t_0$ by a constant offset leaves results unchanged, which supports this interpretation.

Sensitivity to $\mathcal{P}$ thus scales with the strength of periodicity in the underlying signal: ETTh1 and ETTh2 exhibit little dependence on $\mathcal{P}$, while PEMS03 and PEMS04, with sharp daily traffic cycles, are highly sensitive to it. This is consistent with the design of PhiMixer, where phase conditioning adapts the model's transformations to the underlying rhythmic state, so its influence is naturally proportional to how much periodic structure
the data exhibits.

The sampling-derived default also clarifies how the phase signal should be interpreted for datasets of varying periodicity. On ETTh1, where the hourly temperature series has weak daily structure, varying $\mathcal{P}$ by four
steps changes MSE by less than $0.4\%$; on ETTh2 (moderate daily structure) a shallow U-shape appears with minimum at the default; on Weather (strong 10-minute periodicity) $\pm 4$ steps cost 5.2--5.7\%; and on the PEMS
benchmarks, where the daily traffic cycle is sharpest, sensitivity is substantially larger and the default is optimal at every horizon. The effect of phase conditioning is therefore not uniform --- it scales with how
much periodic structure the underlying signal contains. This is consistent with the design intent: phase conditions the model's temporal and cross-channel transformations, and its influence is naturally largest where the data are strongly periodic. For datasets without a clean dominant cycle
(e.g.\ near-random-walk financial series), the phase signal would provide little benefit; extending PhiMixer to a learned or DFT-detected period for such settings is left to future work.

\paragraph{Sensitivity to $K$, $r$, and $p$.}
We additionally examined sensitivity to the harmonic count $K$, PILCM rank $r$, and patch length $p$ across all five evaluated datasets (Tables~\ref{tab:hyper_sensitivity}
and~\ref{tab:hyper_sensitivity_pems}). Across all tested values of $K \in \{2,4,6,8\}$, $r \in \{4,8,16,32\}$, and $p \in \{8,16,32\}$,
MSE differences were small: within $0.001$--$0.004$ on ETTh1, within $0.001$--$0.006$ on ETTh2 and Weather, and within $3$--$9\%$ on PEMS03 and PEMS04, with the largest differences at the longest horizon ($H{=}96$). The defaults ($K{=}4$, $r{=}8$, $p{=}16$) were selected to balance accuracy against parameter count: increasing $K$
or $r$ yields only marginal MSE gains while adding parameters, and reducing $p$ from 16 to 8 increases parameters substantially with no consistent accuracy benefit.

\begin{table}
\centering
\small
\caption{Architecture vs. composite loss at $L{=}H{=}96$.
\textbf{full}: full PhiMixer.
\textbf{stripped}: modules disabled.
\textbf{full loss}: balanced MSE + DB + FreDF + CCC.
\textbf{MSE}: MSE-only. Best per row in \textbf{bold}.}
\label{tab:arch_vs_loss}
\setlength{\tabcolsep}{5pt}
\begin{tabular}{l|cc|cc}
\toprule
& \multicolumn{2}{c|}{\textbf{Full model}} &
\multicolumn{2}{c}{\textbf{Stripped model}} \\
\textbf{Dataset} & full loss & MSE & full loss & MSE \\
\midrule
ETTh1   & \textbf{0.365} & 0.371 & 0.376 & 0.382 \\
ETTh2   & \textbf{0.271} & 0.275 & 0.280 & 0.283 \\
Weather & \textbf{0.145} & 0.149 & 0.156 & 0.161 \\
\bottomrule
\end{tabular}
\end{table}

\paragraph{Bias-only RRF ablation.}
RRF ablation (Table~\ref{tab:ablation_avg}) removed the entire attention module and replaced it with a two-layer MLP token mixer, thereby removing both the attention mechanism and the circular-distance bias simultaneously. To isolate the contribution of the circular bias itself, we additionally trained PhiMixer with the attention module intact but the additive logit bias set to zero ($S{=}1$). The results are mixed: removing only the bias changes average MSE by less than $1.3\%$ across the five evaluated datasets (a $+0.24\%$ degradation on ETTh2, but a $-1.24\%$ improvement on ETTh1). This indicates that the primary benefit of RRF comes from the attention mechanism itself, rather than from the specific circular-distance prior. We retain the bias because it provides a small improvement on ETTh2 and serves as a soft periodic prior. Furthermore, the learned decay parameters appear to neutralize the bias when non-cyclic structure is present, which aligns with the slight improvement observed on ETTh1 when the bias was removed.

\paragraph{Architecture vs.\ composite loss.}
Table~\ref{tab:arch_vs_loss} isolates the contributions of the architecture and the composite loss on ETTh1, ETTh2, and Weather at $L{=}H{=}96$, using a $2 \times 2$ grid that crosses the full model against a stripped variant (FiLM, PILCM, and RRF disabled) and the full composite loss against MSE-only training. The full model with the full loss achieves the lowest MSE on all three datasets. Removing either factor increases MSE on all three datasets: switching the composite loss to plain MSE increases MSE by roughly $1$--$3\%$, and disabling FiLM, PILCM, and RRF increases MSE by $3$--$8\%$. The two effects are complementary---the full architecture with the full loss achieves the lowest MSE in all three cases.

\begin{table}[t]
\centering
\small
\caption{Phase-mode ablation on ETTh1, ETTh2, and Weather at $L{=}H{=}96$ (MSE).
\textbf{condition}: $\psi(t_0)$ conditions FiLM and the PILCM projections
(the full model). \textbf{concat}: $\psi(t_0)$ is concatenated to the patch embeddings; FiLM is disabled and PILCM is phase-free. Best result per dataset in \textbf{bold}.}
\label{tab:phase_mode_ablation}
\setlength{\tabcolsep}{6pt}
\begin{tabular}{l|cc}
\toprule
\textbf{Dataset} &
\textbf{condition} &
\textbf{concat} \\
& (MSE) & (MSE) \\
\midrule
ETTh1   & \textbf{0.365} & 0.371 \\
ETTh2   & \textbf{0.271} & 0.276 \\
Weather & \textbf{0.145} & 0.153 \\
\bottomrule
\end{tabular}
\end{table}

\begin{table}
\centering
\small
\caption{Phase-mode ablation on PEMS at $L{=}96$ (MSE). \textbf{condition}: full model,
where $\psi(t_0)$ conditions FiLM and the PILCM projections.
\textbf{concat:}: $\psi(t_0)$ concatenated to patch embeddings with FiLM
disabled and PILCM phase-free. Best per row in \textbf{bold}.}
\label{tab:pems_phase_ablation}
\setlength{\tabcolsep}{4pt}
\begin{tabular}{l|cc|cc}
\toprule
& \multicolumn{2}{c|}{\textbf{PEMS03}} 
& \multicolumn{2}{c}{\textbf{PEMS04}} \\
$\boldsymbol{H}$ & \textbf{condition} & \textbf{concat} & \textbf{condition} & \textbf{concat} \\
& (MSE) & (MSE) & (MSE) & (MSE) \\
\midrule
12 & \textbf{0.064} & 0.066 & \textbf{0.076} & 0.081 \\
24 & \textbf{0.086} & 0.092 & \textbf{0.097} & 0.103 \\
48 & \textbf{0.128} & 0.135 & \textbf{0.137} & 0.148 \\
96 & \textbf{0.188} & 0.197 & \textbf{0.196} & 0.208 \\

\bottomrule
\end{tabular}
\end{table}

\paragraph{Phase as feature vs. conditioning.}
\label{sec:phase_ablation}

A natural alternative to conditioning is to concatenate the phase embedding $\psi(t_0)$ to the patch representations as an ordinary input feature, letting the model learn any phase dependency through its usual parameters. Tables~\ref{tab:phase_mode_ablation}
and~\ref{tab:pems_phase_ablation} compare this variant against the full
model, showing that conditioning yields lower MSE than concatenation on both the main and PEMS benchmarks. On the PEMS benchmarks, the advantage grows monotonically with the forecast horizon, which is consistent with the strong daily periodicity of 5-minute traffic flow
($\mathcal{P}{=}288$): as the horizon lengthens, the forecast origin's position within the cycle becomes increasingly informative, so actively conditioning the model's transformations on phase provides more benefit
than supplying it as a static input feature.

\section{Impact of Lookback Window Size}
\label{sec:lookback_analysis}

\begin{figure}[t]
\centering
\includegraphics[width=1\textwidth]{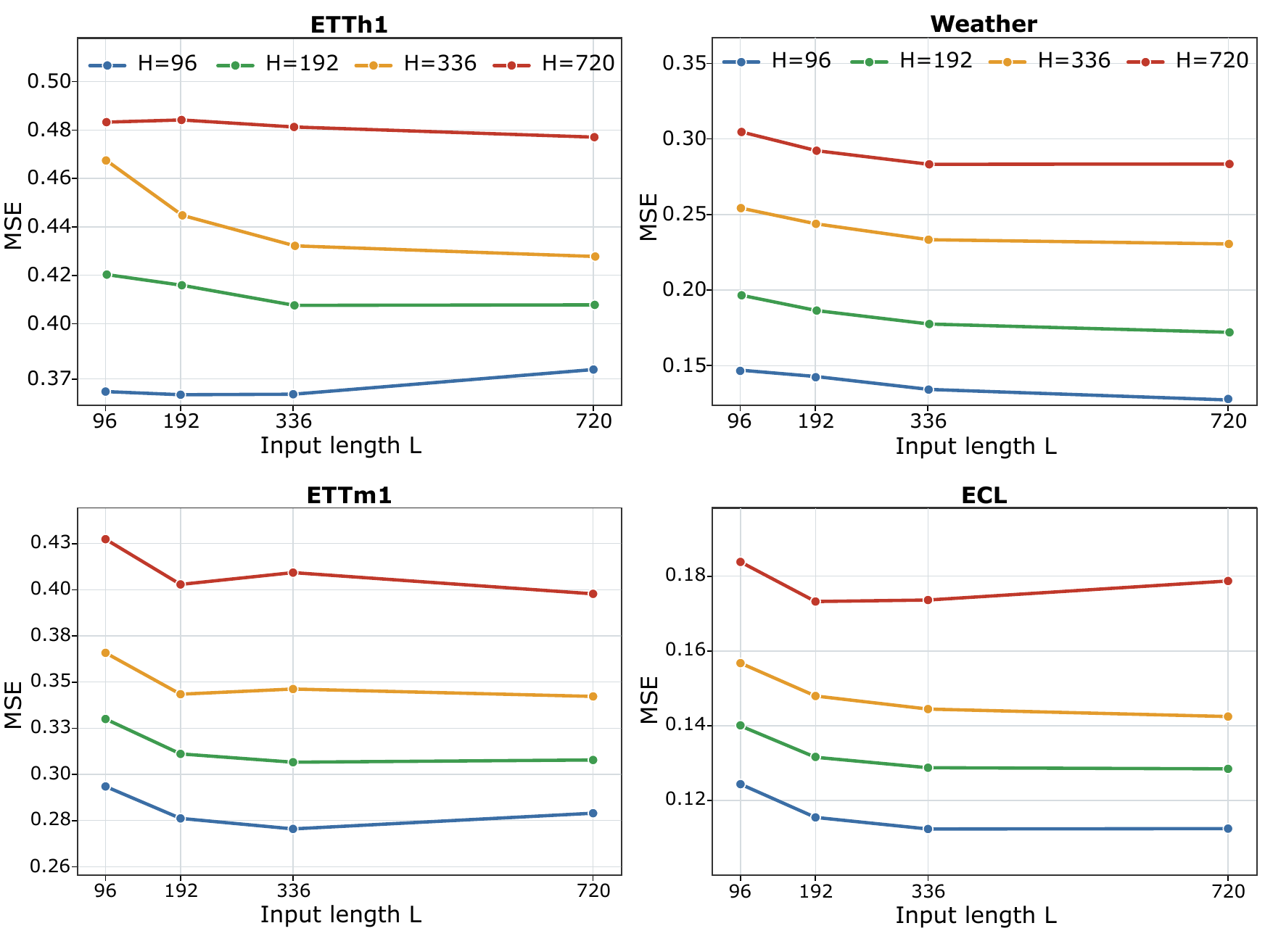}
\caption{Impact of input length $L$ on MSE across ETTh1, ETTm1, Weather and ECL dataset.}
\label{fig:lookback_sensitivity}
\end{figure}

To assess the sensitivity of PhiMixer to the lookback window length, we evaluate the model with $L \in \{96, 192, 336, 720\}$ on the ETTh1, ETTm1, Weather, and ECL datasets. Fig.~\ref{fig:lookback_sensitivity} visualizes the MSE across different input lengths for each dataset and prediction horizon $H \in \{96, 192, 336, 720\}$. Longer lookback windows generally reduce error. To be consistent with prior works, all our experiments are conducted with $L=96$.

\section{Additional Representation Analysis}
\label{sec:additional_analysis}

\subsection{prediction Visualization}
\begin{figure}[t]
\centering
\includegraphics[width=0.90\textwidth]{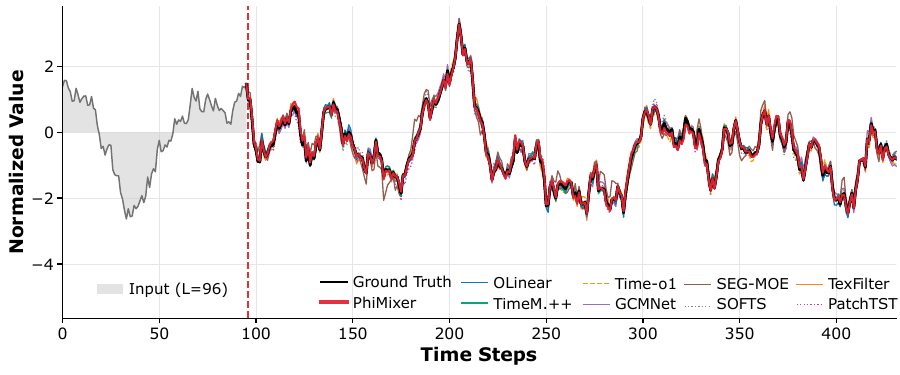}
\caption{Visualization of ETTm1 dataset predictions by different models under the input-96-predict-336 setting.}
\label{fig:ettm1}
\end{figure}

\begin{figure}[t]
\centering
\includegraphics[width=0.90\textwidth]{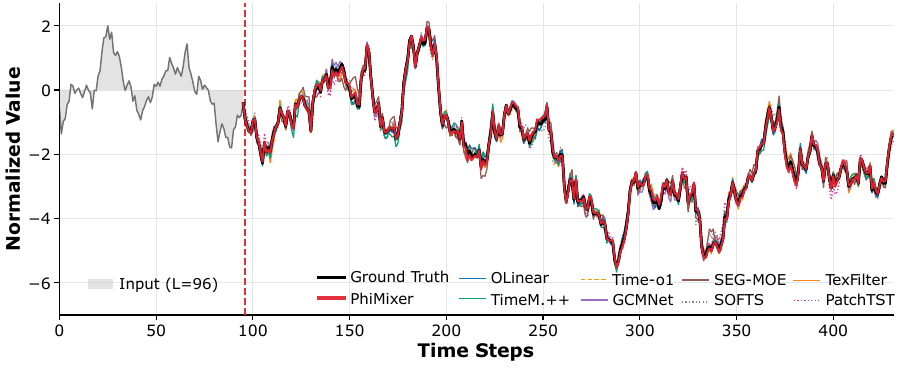}
\caption{Visualization of ETTm2 dataset predictions by different models under the input-96-predict-336 setting.}
\label{fig:ettm2}
\end{figure}
    
Figures~\ref{fig:ettm1} and~\ref{fig:ettm2} visualize forecasting on ETTm1 and ETTm2 datasets under the input-96-predict-336 setting. On ETTm1 (Fig.~\ref{fig:ettm1}), PhiMixer achieves MSE 0.370 and MAE 0.387 at $H=336$, effectively capturing the multi-scale temporal patterns with stable forecasts that closely follow the ground truth. The model demonstrates improved performance in tracking both the overall trend and fine-grained fluctuations, particularly during periods of rapid change.

On ETTm2 (Fig.~\ref{fig:ettm2}), PhiMixer achieves MSE 0.275 and MAE 0.318 at $H=336$, delivering predictions that closely align with the observed seasonal patterns. The model captures the periodic structure of the data, with peaks and troughs at close temporal positions, while maintaining stable predictions over the extended 336-step horizon. Compared to other baselines, PhiMixer exhibits improved tracking of both low-frequency trends and high-frequency variations, indicating its capability to model the dynamics of time-series datasets.

\subsection{Visualization of PhiMixer Signal Flow}

\begin{figure}[t]
\centering
\includegraphics[width=\textwidth]{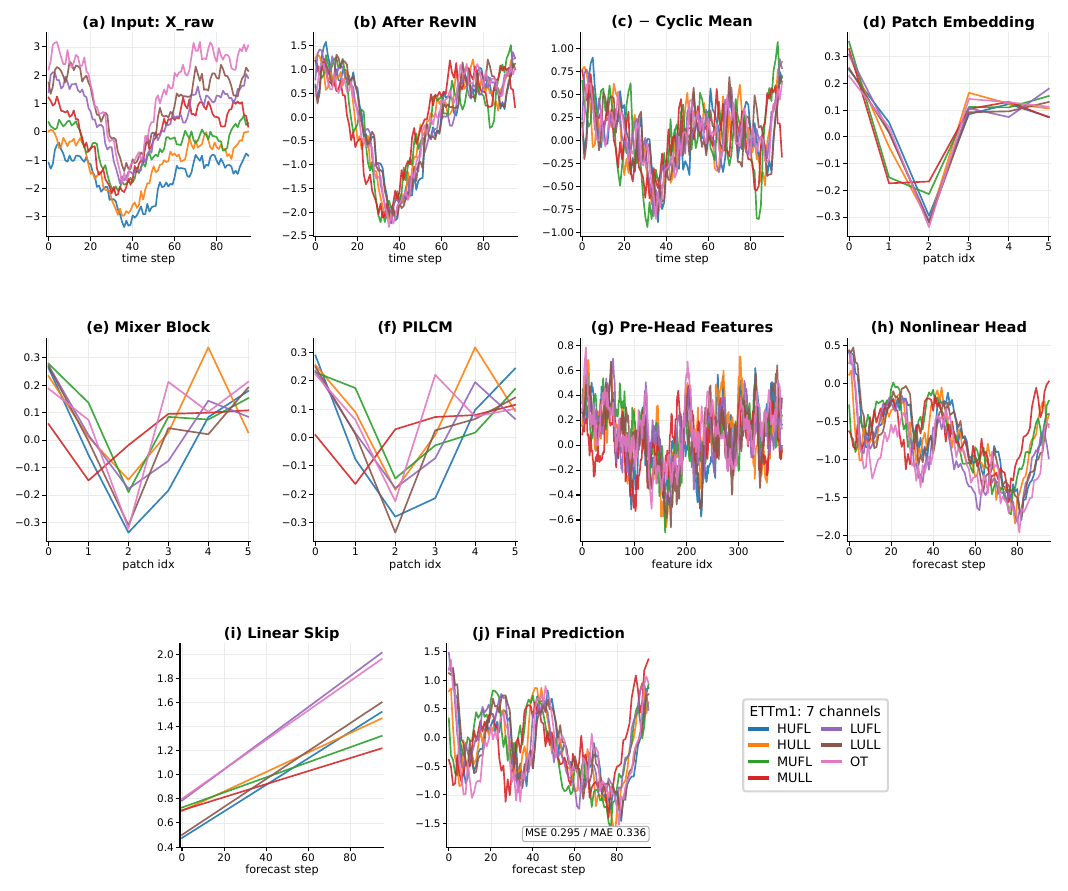}
\caption{Key stage visualizations of PhiMixer signal flow on ETTm1 ($C=7$).}
\label{fig:phimixer_waves}
\end{figure}

Fig.~\ref{fig:phimixer_waves} visualizes the information flow through PhiMixer on ETTm1 ($C=7$). The raw input (a) exhibits diverse temporal characteristics across channels. RevIN normalization (b) removes instance-wise channel mean and scale, followed by learnable affine modulation. (c) CyclicMean subtraction estimates periodic components associated with the selected periods and produces the residual representation. Patch embedding (d) transforms the residual into tokenized representations. Phase-conditioned MixerBlocks (e) refine these representations through RRF and channel MLPs, with FiLM modulation via the phase embedding. PILCM (f) performs the proposed phase-informed low-rank channel coupling at cost $O(C \cdot d \cdot r + C \cdot N \cdot d)$. Pre-head features (g) are flattened before the prediction head, and the nonlinear head (h) produces the nonlinear forecast. The linear skip path (i) provides a direct projection from the input to the horizon. Finally, gated fusion (j) combines the linear and nonlinear paths to produce the final forecast, achieving MSE 0.295 and MAE 0.336. The progression demonstrates how PhiMixer refines the input through phase-aware decomposition, rhythmic attention, and efficient channel mixing to produce the final forecast.

\section{Model Complexity and Edge-AI Deployability}
\label{sec:model_complexity}

\subsection{Complexity Analysis}
\label{sec:complexity_analysis}

We denote the look-back window length as $L$, the number of variate/channel features as $C$, the forecast horizon as $H$, the model (hidden) dimension as $d$, the patch length as $p$ (so the number of patches is $N=L/p$), the number of cyclic harmonics as $K$ (giving a phase-feature dimension $P_{\dim}=2K+1$), the low-rank bottleneck of the phase-informed channel mixer (PILCM) as $r$, and the number of stacked Mixer blocks as $\mathcal{B}$. PhiMixer adopts a dual-path architecture. The first is a linear skip connection that directly maps the raw look-back window to the target horizon. The second is a nonlinear patch-mixing path, which begins by removing both instance-level (RevIN) and periodic (CyclicMean) biases from the input. This path then segments each channel into $N = L/p$ non-overlapping patches, refines these patch representations through $\mathcal{B}$ phase-conditioned Mixer blocks, and projects the refined features to $H$ forecasting steps. A learnable scalar gate $\sigma(\alpha)$ adaptively fuses the outputs of both paths prior to the final de-normalization step. We next provide a detailed breakdown of the computational cost associated with each module in the proposed architecture.

\begin{enumerate}

    \item \textbf{Normalization (RevIN + CyclicMean).} Instance normalization is $\mathcal{O}(L\cdot C)$ forward and $\mathcal{O}(H\cdot C)$ on de-normalization; the periodic-mean lookup table costs $\mathcal{O}((L+H)\cdot C\cdot|\mathcal{P}|)$ for $|\mathcal{P}|$ registered periods (typically 1--2). Both are linear in $L$, $H$, and $C$.
    \item \textbf{Patch embedding.} A shared $\mathrm{Linear}(P,d)$ applied to every patch: $\mathcal{O}(C\cdot N\cdot P\cdot d)=\mathcal{O}(C\cdot L\cdot d)$.
    \item \textbf{Token mixing (period-aware attention).} Attention is computed over the $N=L/p$ \emph{patch tokens}, not raw time steps: $\mathcal{O}(C\cdot N^{2}\cdot d)$ for the score/aggregation step and $\mathcal{O}(C\cdot N\cdot d^{2})$ for the shared $QKV$/output projections. Because $N=L/p\ll L$, the quadratic term is effectively $\mathcal{O}(C\cdot L^{2}\cdot d/p^{2})$ — quadratic in $L$ but suppressed by the squared patch length ($p^2=256$ at $p=16$).
    \item \textbf{Channel mixing (per-token MLP).} $\mathcal{O}(C\cdot N\cdot d^{2})$.
    \item \textbf{FiLM conditioning ($\times 2$ per block).} $\mathcal{O}(P_{\dim}\cdot d)$ — independent of $L$, negligible relative to the above.
    \item \textbf{PILCM.} Operating on the patch-averaged representation $\bar{h}\in\mathbb{R}^{B\times C\times d}$, PILCM's phase-conditioned low-rank projection costs $\mathcal{O}(C\cdot d\cdot r)$, with an additional $\mathcal{O}(C\cdot N\cdot d)$ for broadcasting the result back across the $N$ patches — together $\mathcal{O}(C\cdot d\cdot r + C\cdot N\cdot d)$, linear in $C$ for fixed $d$, $r$, avoiding the $\mathcal{O}(C^2)$ cost of pairwise cross-channel modeling.
        \item \textbf{Prediction head + linear skip path.} $\mathrm{Linear}(N\!\cdot\! d,H)$ costs $\mathcal{O}(C\cdot N\cdot d\cdot H)$; the parallel linear skip $\mathrm{Linear}(L,H)$ costs $\mathcal{O}(C\cdot L\cdot H)$.

\end{enumerate}

With the default configuration (one MixerBlock, RRF on, PILCM on), the total forward-pass complexity is

\begin{equation}
\mathcal{O}\!\Big(
\underbrace{C L d}_{\text{embed}} + \underbrace{C N^{2} d}_{\text{attn.scores}} + 
\underbrace{C N d^{2}}_{\text{attn.proj.+ channel MLP}} + \underbrace{C d^{2}}_{\text{STARPool}} + 
\underbrace{C N d H}_{\text{head}} + \underbrace{C L H}_{\text{skip path}} + 
\underbrace{C d r + C N d}_{\text{PILCM}}
\Big),\quad N=L/p.
\label{eq:PhiMixer_complexity}
\end{equation}

When RRF is active, the temporal attention component scales as $O(C \cdot N^2 \cdot d)$ with $N = L/p$. Disabling RRF in favor of the fallback MLP token mixer does not remove this quadratic term: the fallback applies a linear layer $\mathrm{Linear}(N, 2N)$ along the patch dimension, which involves an $N \times 2N$ weight matrix, resulting in $O(N^2 \cdot d)$ multiply-adds per batch-channel. Both RRF and the fallback MLP therefore incur $O(C \cdot N^2 \cdot d)$ cost. This quadratic term is suppressed by the patch length: with $p=16$, $N=6$ for $L=96$, representing a $256\times$ reduction compared to full-resolution $O(L^2)$ attention. The $O(N^2)$ term is intrinsic to mixing across $N$ patch tokens regardless of the specific mixer chosen.

\noindent \textbf{Clarification:} The $\mathcal{O}(N^2)$ term is quadratic in the number of patches $N=L/p$, not in the raw sequence length $L$ — with $p=16$, this is a $256\times$ reduction ($N=6$ for $L=96$ versus $L=96$). Every term in Eq.~\eqref{eq:PhiMixer_complexity} is linear in $C$ (no $\mathcal{O}(C^2)$), where $C$ is the number of channels (ranging from $7$ to $883$), $N=L/p$ is the number of patches, $d=64$ is the hidden dimension, $H$ is the forecast horizon, and $r=8$ is the PILCM rank.

\paragraph{Parameter count.}
Because the patch embedding, Mixer blocks, PILCM, and prediction heads are \emph{weight-shared across channels} (applied per-token/per-channel via broadcasting), only the RevIN affine parameters ($2C$) and the CyclicMean lookup tables ($C \cdot \sum_{p \in \mathcal{P}} p$) scale with the number of channels $C$. Every other module's parameter count is \emph{independent of $C$}, making PhiMixer's core footprint invariant to the number of channels. This is a deliberate edge-AI design choice: moving from a 7-channel dataset (ETTh1) to a 358-sensor dataset (PEMS03) adds approximately 103K parameters beyond the core footprint.

Collecting all terms for the default single-block configuration ($d = 64$, $p = 16$, $K = 4 \Rightarrow P_{\text{dim}} = 9$, $r = 8$, with RRF, FiLM, and PILCM enabled, and STARPool all enabled, we obtain the exact, code-verified expression:

\begin{equation}
\#\text{params}(L,H) \;=\; \underbrace{79{,}635}_{\text{$L,H$-independent core}} \;+\; 5\,L\,H \;+\; 2H,
\label{eq:PhiMixer_params}
\end{equation}

for $C = 7$, $p = 16$ (so $N = L/16$), with a single MixerBlock. The $79{,}635$ core parameters are independent of both the look-back length $L$ and the forecast horizon $H$, and include the patch embedding, MixerBlocks, STARPool, PILCM, FiLM modulation networks, LayerNorm layers, and all associated biases and gates. The $5LH$ term arises from the prediction head, which has $N \cdot d \cdot H = (L/16) \cdot 64 \cdot H = 4LH$ parameters, and the linear skip path, which contributes $L \cdot H$ parameters. The $2H$ term accounts for the biases of the prediction head ($H$) and the skip path ($H$).At the standard ETTh1 configuration ($L = 96$, $H = 96$, $C = 7$), Eq.~\eqref{eq:PhiMixer_params} evaluates to:

\begin{equation}
79{,}635 + 5 \cdot 96 \cdot 96 + 2 \cdot 96 = 79{,}635 + 46{,}080 + 192 = 125{,}907,
\end{equation}

yielding approximately $\mathbf{126K}$ parameters ($\approx 0.48$ MB in FP32). This matches a direct enumeration of every $\mathrm{Linear}$, $\mathrm{LayerNorm}$, and gate tensor in the implementation. Across the standard horizon sweep $H \in \{96, 192, 336, 720\}$ at fixed $L = 96$, the model scales \emph{linearly} with $H$, yielding $\mathbf{126K}$, $\mathbf{172K}$, $\mathbf{242K}$, and $\mathbf{427K}$ parameters respectively — a slope of only $482$ parameters per unit horizon. This linear scaling contrasts sharply with models using full-horizon projection matrices, which incur quadratic growth $\mathcal{O}(H^2)$.

For $C > 7$, additional parameters are added only for RevIN ($2C$ parameters for the affine scale and shift) and CyclicMean ($C \cdot \sum_{p \in \mathcal{P}} p$ parameters for the periodic lookup tables, where $\mathcal{P}$ is the set of periods). For example, on PEMS03 with $C = 358$ and $\mathcal{P} = \{288\}$, these add approximately $2 \cdot 358 + 358 \cdot 288 \approx 103{,}000$ parameters — still modest compared to the core footprint and linear in $C$. Importantly, the $\mathcal{O}(C^2)$ scaling of dense channel attention is entirely avoided, as the core $79{,}635$ parameters are independent of $C$ and the $C$-dependent terms grow only linearly with the number of channels (Table~\ref{tab:inference_latency}).

\noindent
\textbf{Assumptions.} Eq.~\eqref{eq:PhiMixer_params} assumes: (i) $C = 7$ (the default ETTh1 configuration); (ii) patch length $p = 16$; (iii) hidden dimension $d = 64$; (iv) $K = 4$ harmonics ($P_{\text{dim}} = 9$); (v) bottleneck rank $r = 8$; (vi) STARPool enabled; (vii) single MixerBlock ($\mathcal{B} = 1$); and (viii) RRF, FiLM, and PILCM all enabled. For different configurations, the core constant $79{,}635$ changes, but the $5LH + 2H$ dependence on $L$ and $H$ remains identical.

\begin{table}[t]
\centering
\scriptsize
\caption{Complexity and parameter comparison between PhiMixer and
representative SOTA forecasters, at the common ETTh1 configuration
($C{=}7$, $L{=}96$, $H{=}96$). Ratio is relative to PhiMixer
($\sim$126K). \textcolor{red}{Red}: more parameters;
\textcolor{blue}{Blue}: fewer parameters.}
\label{tab:PhiMixer_complexity_Detail}
\begin{tabular}{l|l|c|c|c}
\toprule
\textbf{Model} & \textbf{Complexity} & \textbf{H Scaling} & \textbf{Params} & \textbf{Ratio} \\
\midrule
DLinear         & $\mathcal{O}(CL)$                                       & Independent        & $\sim$50K   & $\downarrow$ \textcolor{blue}{0.40$\times$} \\
CycleNet        & $\mathcal{O}(L\cdot C)$                                 & $\mathcal{O}(H)$   & $\sim$65K   & $\downarrow$ \textcolor{blue}{0.52$\times$} \\
ModernTCN       & $\mathcal{O}(L\cdot C)$                                 & $\mathcal{O}(H)$   & $\sim$100K  & $\downarrow$ \textcolor{blue}{0.79$\times$} \\
PatchTST        & $\mathcal{O}(CL^{2}+CH)$                                & $\mathcal{O}(H)$   & $\sim$300K  & $\uparrow$ \textcolor{red}{2.38$\times$} \\
SOFTS           & $\mathcal{O}(CL+CH)$                                    & $\mathcal{O}(H)$   & $\sim$300K  & $\uparrow$ \textcolor{red}{2.38$\times$} \\
Time-o1         & $\mathcal{O}(m\cdot H^{2})$                             & $\mathcal{O}(H^{2})$ & $\sim$290K  & $\uparrow$ \textcolor{red}{2.30$\times$} \\
TimesNet        & $\mathcal{O}(CL\log L+CH)$                              & $\mathcal{O}(H)$   & $\sim$350K  & $\uparrow$ \textcolor{red}{2.78$\times$} \\
TexFilter       & $\mathcal{O}(CL\log L+CH)$                              & $\mathcal{O}(H)$   & $\sim$350K  & $\uparrow$ \textcolor{red}{2.78$\times$} \\
iTransformer    & $\mathcal{O}(C^{2}+CL+CH)$                              & $\mathcal{O}(H)$   & $\sim$400K  & $\uparrow$ \textcolor{red}{3.17$\times$} \\
SEG-MOE         & $\mathcal{O}(CL+CH+C^{2})$                              & $\mathcal{O}(H)$   & $\sim$500K  & $\uparrow$ \textcolor{red}{3.97$\times$} \\
TimeMixer++     & $\mathcal{O}(M\!\cdot\! C\!\cdot\! K\!\cdot\!(Lf+pf))$  & $\mathcal{O}(H)$   & $\sim$647K  & $\uparrow$ \textcolor{red}{5.13$\times$} \\
OLinear         & $\mathcal{O}(T\cdot C+C\cdot d)$                        & $\mathcal{O}(H)$   & $\sim$1.3M  & $\uparrow$ \textcolor{red}{10.32$\times$} \\
\textbf{PhiMixer} & $\mathcal{O}\big(C L d + C N^{2} d + C N d(d + H + 1) + C d^{2} + C d r + C L H\big)$ & $\mathcal{O}(H)$ & $\sim$126K & 1.00$\times$ \\
\bottomrule
\end{tabular}
\end{table}

\subsection{Comparative Analysis and Edge-AI Deployability}
\label{sec:comparative_edge_ai}
Table~\ref{tab:PhiMixer_complexity_Detail} orders baselines by parameter count relative to PhiMixer ($\sim$126K at $L{=}H{=}96$). DLinear, CycleNet, and ModernTCN sit at $0.40$--$0.79\times$ our size, but none combines an explicit periodic-phase inductive bias (CyclicMean + FiLM conditioning) with a low-rank cross-channel mixer (PILCM) the way PhiMixer does. PatchTST and SOFTS are $2.38\times$ larger; Time-o1 is $2.30\times$ larger \emph{and} incurs quadratic horizon scaling $\mathcal{O}(H^2)$ from its projection-matrix pre-computation, so its relative overhead grows further as $H$ increases while PhiMixer's grows only linearly (Eq.~\eqref{eq:PhiMixer_params}). TimesNet and FilterNet/TexFilter reach $2.78\times$ via FFT-based $\mathcal{O}(CL\log L)$ period discovery; iTransformer and SEG-MOE reach $3.17$--$3.97\times$ due to dense $\mathcal{O}(C^2)$ cross-channel attention, which makes their cost grow superlinearly with the number of channels — a particular liability for high-dimensional multivariate datasets. TimeMixer++'s multi-resolution imaging pushes it to $5.13\times$, and OLinear's large hidden width ($D{=}512$) and eigendecomposition-based orthogonal transform push it to $10.32\times$ our footprint. Because PhiMixer's Mixer blocks, PILCM, and heads are channel-shared (Eq.~\eqref{eq:PhiMixer_params} has no $C$-dependence beyond RevIN/CyclicMean), this gap widens further, not narrower, as $C$ grows — the opposite trend to $\mathcal{O}(C^2)$ attention-based models.

\paragraph{Edge-AI Deployability.}
At the standard configuration ($C{=}7$, $L{=}96$, $H{=}96$, $d{=}64$, single block, STARPool enabled), PhiMixer requires exactly $125{,}907$ parameters, i.e.\ a model size of $\approx 0.48$\,MB (parameter storage in FP32), well within the storage budget of resource-constrained edge and embedded systems. Using \texttt{torch.profiler} with batch size $1$, we measure inference latency of $1.37$ ms on a CPU and $1.91$ ms on an NVIDIA A100-SXM4-40GB, with $9.64$ MB peak inference memory and $18.38$ MB training memory. Excluding negligible elementwise normalization ops, the forward pass performs $\approx 1.82$ million multiply--accumulate operations ($\approx 3.64$ MFLOPs) per sample, dominated by the patch-token attention/channel-mixer stack ($\approx 75\%$ of total MACs) and the prediction head/skip path ($\approx 15\%$). Parameter count (Eq.~\eqref{eq:PhiMixer_params}) scales linearly with the forecast horizon $H$. Computational cost (Eq.~\eqref{eq:PhiMixer_complexity}) scales linearly with $C$ and $H$ for fixed $L$, $p$, $d$, $r$, with the temporal token-mixing term scaling quadratically in the number of patches $N=L/p$. No SVD, pre-computation, or offline calibration is required, so PhiMixer can be applied across heterogeneous sensor counts without architectural changes. The compact footprint ($0.48$ MB) and low inference latency ($1.37$ ms on CPU, $1.91$ ms on GPU) suggest that PhiMixer could be considered for latency- and resource-constrained forecasting settings. A detailed per-dataset inference latency profile is provided in Table~\ref{tab:inference_latency}.

In summary, PhiMixer achieves linear channel scaling $\mathcal{O}(C)$ for fixed $L$, $p$, $d$, and $r$, with no quadratic $\mathcal{O}(C^2)$ channel-interaction term anywhere in the inference architecture. This is the key distinction from dense channel-attention models such as iTransformer and SEG-MOE, which scale $\mathcal{O}(C^2)$. Its temporal complexity is controlled by patching ($N=L/p\ll L$), with the $O(N^2)$ attention/token-mixing cost present regardless of which token mixer is used, but small in absolute terms because $N\ll L$. Thus, while for fixed $L$, $p$, $d$, and $r$, PhiMixer's channel-dependent terms scale linearly with $C$, its temporal attention cost is quadratic in the number of patches $N=L/p$—which is substantially smaller than quadratic in the raw sequence length $L$ due to the patch-based tokenization ($N\ll L$). This patch-suppressed quadratic cost is a deliberate design choice that balances expressiveness and efficiency for long-sequence forecasting. The training objective includes an inter-channel correlation-consistency term whose computation depends on the channel correlation matrix; this
term contributes only to training-time cost and is not part of the inference-time complexity analyzed above.

\paragraph{Parameter Count Breakdown.}
Table~\ref{tab:param_breakdown} provides a module-by-module breakdown of
PhiMixer's parameter count at the standard ETTh1 configuration
($C{=}7$, $L{=}96$, $H{=}96$, $d{=}64$, one MixerBlock, STARPool enabled).
The core parameters of the network (patch embedding, RRF attention,
channel mixer, FiLM modulation, PILCM, STARPool, and prediction heads)
are shared across channels, so only the RevIN affine parameters ($2C$)
and the CyclicMean lookup tables ($C \cdot \sum_{p \in \mathcal{P}} p$)
scale with the number of channels.

\begin{table}[t]
\centering
\caption{Inference cost of PhiMixer at $L{=}96$, $H{=}96$ across 12 datasets. CPU
latency is measured on an Intel Core i7; GPU latency on an NVIDIA A100-SXM4-40GB.}
\label{tab:inference_latency}
\small
\setlength{\tabcolsep}{4pt}
\begin{tabular}{l|r|r|r|r|r}
\toprule
\textbf{Dataset} & $C$ & \textbf{Params} & \textbf{Size (MB)} &
\textbf{CPU (ms)} & \textbf{GPU (ms)} \\
\midrule
ETTh1    &   7 & 125{,}907 & 0.48 & 1.37 & 1.91 \\
ETTh2    &   7 & 125{,}907 & 0.48 & 1.33 & 2.09 \\
ETTm1    &   7 & 129{,}939 & 0.50 & 1.30 & 1.87 \\
ETTm2    &   7 & 129{,}939 & 0.50 & 1.29 & 1.87 \\
Exchange &   8 & 124{,}621 & 0.48 & 1.29 & 1.85 \\
Weather  &  21 & 127{,}615 & 0.49 & 1.57 & 2.17 \\
PEMS08   & 170 & 173{,}849 & 0.66 & 3.14 & 1.97 \\
PEMS04   & 307 & 213{,}579 & 0.81 & 3.69 & 2.01 \\
ECL      & 321 & 186{,}823 & 0.71 & 3.96 & 2.04 \\
PEMS03   & 358 & 228{,}369 & 0.87 & 4.20 & 2.01 \\
Traffic  & 862 & 291{,}777 & 1.11 & 5.69 & 2.34 \\
PEMS07   & 883 & 380{,}619 & 1.45 & 5.47 & 2.52 \\
\bottomrule
\end{tabular}
\end{table}

\begin{table}[t]
\centering
\caption{Parameter count breakdown for ETTh1 ($C{=}7$, $L{=}96$,
$H{=}96$, $d{=}64$).}
\label{tab:param_breakdown}
\small
\begin{tabular}{l|r}
\toprule
\textbf{Module} & \textbf{Parameters} \\
\midrule
RevIN & 14 \\
CyclicMean (24, 168) & 1,344 \\
Patch Embedding & 1,088 \\
LayerNorm ($\times 2$) & 256 \\
RRF (qkv + proj + gates) & 16,642 \\
Channel Mixer (MLP) & 16,576 \\
FiLM (2 modules) & 17,920 \\
PILCM (W\_down, W\_up, gate) & 9,217 \\
STARPool (core + fuse + gate) & 16,577 \\
Nonlinear Head & 36,960 \\
Linear Skip & 9,312 \\
Gating parameter $\alpha$ & 1 \\
\midrule
\textbf{Total} & \textbf{125,907} \\
\bottomrule
\end{tabular}
\end{table}

\subsection{Inference Latency Across Datasets}
\label{sec:inference_latency}

Table~\ref{tab:inference_latency} reports single-sample inference latency
of PhiMixer across 12 datasets at the common configuration
($L{=}96$, $H{=}96$, batch size 1). On the NVIDIA A100-SXM4-40GB,
latency remains within 1.91--2.52\,ms as the number of
channels increases from $C{=}7$ (ETTh1) to $C{=}883$ (PEMS07), a
$126{\times}$ increase in input width associated with only a
$1.32{\times}$ increase in inference time. This corresponds to an
effective throughput of approximately $397$--$541$ samples/s. On the
tested commodity CPU, latency varies more visibly with the number of
channels, ranging from $1.29$\,ms (ETTm2 and Exchange) to
$5.69$\,ms (Traffic), with an average of $2.86$\,ms across all
datasets. These measurements demonstrate low single-sample inference
latency for PhiMixer under the tested CPU and GPU configurations.

\section{Scalability and Deployment Considerations}

We next examine representative time series models from the standpoint of computational efficiency, focusing on temporal modeling mechanisms, scalability, and the implications of their architectural choices for inference cost.

Models such as TimesNet~\citep{wu2023timesnettemporal2dvariationmodeling}, Autoformer~\citep{wu2022autoformer}, ETSFormer~\citep{woo2022etsformer}, and FEDformer~\citep{zhou2022fedformer} explicitly incorporate periodic, seasonal, or frequency-aware mechanisms for long-term forecasting. However, explicit periodic or seasonal inductive biases do not by themselves guarantee adaptation to aperiodic or event-driven dynamics such as sudden spikes or abrupt changes. Other efficient architectures, such as PatchTST~\citep{nie2023timeseriesworth64}, LightTS~\citep{zhang2022morefastmultivariatetime}, and DLinear~\citep{zeng2022transformerseffectivetimeseries}, improve efficiency through patching, lightweight temporal processing, or linear decomposition rather than explicit phase conditioning. Convolutional architectures such as ModernTCN~\citep{donghao2024moderntcn} efficiently capture multi-scale local temporal patterns, although convolution-based processing generally requires architectural mechanisms such as large kernels, dilation, or hierarchical scales to capture long-range dependencies. Graph-based methods such as GTS~\citep{shang2021discretegraphstructurelearning} and FourierGNN~\citep{yi2023fouriergnnrethinkingmultivariatetime} explicitly model relationships among variables, but their effectiveness depends on how inter-variable structure is constructed and updated. Efficient attention variants like Informer~\citep{zhou2021informer}, FEDformer~\citep{zhou2022fedformer}, and Autoformer~\citep{wu2022autoformer} employ sparse or frequency-domain attention mechanisms for long-range modeling. Despite these efficiency-oriented designs, attention-based and sequence-level architectures can still incur substantial memory and computational costs as input length grows, depending on their attention and representation mechanisms.

Recent MLP-based architectures such as TSMixer~\citep{chen2023tsmixer} and TTM~\citep{ekambaram2024tinytimemixersttms} achieve computational efficiency through temporal and channel mixing, demonstrating competitive performance at lower computational costs than attention-based models. However, their mixing operations are largely determined by the learned architecture rather than explicitly conditioned on the phase of the forecast origin, limiting their ability to adapt to varying temporal contexts. TimeMixer++~\citep{wang2025timemixergeneraltimeseries} extends this line of work with multi-resolution imaging, while OLinear~\citep{yue2025olinear} achieves efficiency through orthogonal-domain transformations and explicit cross-series dependency modeling. Neither approach, however, explicitly conditions its principal transformations on forecast-origin phase.

A separate line of work leverages large language models for time series forecasting, with examples including TIME-LLM~\citep{jin2024timellmtimeseriesforecasting} and LLM4TS~\citep{10.1145/3719207}. These approaches exploit the representational capabilities of pretrained language models, but their substantially larger computational footprints can pose challenges for latency- and memory-constrained deployment. iTransformer~\citep{liu2024itransformerinvertedtransformerseffective} improves multivariate dependency modeling by treating variates as tokens and applying attention across channels. This design makes cross-variable interaction explicit, but its attention cost grows with the number of variates, which can become substantial for high-dimensional multivariate data.

These limitations highlight the need for architectures that deliver better forecasting performance without sacrificing efficiency. PhiMixer addresses this gap by combining phase-conditioned processing with a hybrid CI+CD design, maintaining low computational cost through patching ($N=L/p$) and phase-informed low-rank channel mixing (PILCM) at $O(Cdr)$, while adapting temporal and cross-channel transformations to the forecast-origin phase.

We provide source code, dataset preprocessing scripts,
and evaluation scripts are released upon publication. The architecture, training procedure, dataset splits, optimization settings, and evaluation metrics are described in Sections \ref{exp_setup}, and \ref{modeltraining}

\section{Limitations, Failure Cases, and Future Work}
\label{failure_analysis}
    
Although PhiMixer achieves the best MSE/MAE on a majority of the benchmark datasets, it exhibits relative weaknesses on ETTh1, ETTh2, Traffic, and PEMS04, where certain competing methods achieve lower errors.

On ETTh1, PhiMixer attains an average MSE/MAE of 0.433/0.427, whereas TimeMixer++ achieves 0.419/0.432 and OLinear achieves 0.424/0.424. At $H=96$, PhiMixer records 0.365/0.383, lagging behind OLinear (0.360/0.382) and TimeMixer++ (0.361/0.403). On ETTh2, PhiMixer yields 0.356/0.384, while TimeMixer++ attains 0.339/0.380 and OLinear achieves 0.367/0.389. The weaker performance on these datasets suggests that the cyclic-mean decomposition may not adequately capture the seasonal characteristics of ETT data, where hourly-sampled transformer temperature readings exhibit relatively subtle periodic structure.

On Traffic, which consists of 862 sensors with significant spatial interdependencies, PhiMixer achieves 0.467/0.293, while SOFTS (0.409/0.267), Time-o1 (0.419/0.280), and TimeMixer++ (0.416/0.264) obtain better results. The complex inter-sensor relationships in traffic data may demand more expressive cross-channel modeling than the mean-pooling-based coupling provided by STARPool and PILCM. Nevertheless, PhiMixer remains competitive with PatchTST, indicating that its hybrid CI+CD design remains competitive on spatially correlated datasets.

On PEMS04, PhiMixer achieves 0.127/0.242, trailing MSTN-Transformer (0.115/0.223) and MSTN-BiLSTM (0.125/0.234). At $H=96$, PhiMixer records 0.196/0.317, while MSTN-Transformer achieves 0.126/0.235. The performance gap on this dataset suggests that the phase-informed low-rank channel mixing may not fully capture the complex spatial dependencies in traffic sensor networks, where more expressive channel attention mechanisms provide an advantage.

These observations highlight a fundamental trade-off in PhiMixer's architecture: it prioritizes general-purpose phase-aware processing with linear complexity over dataset-specific inductive biases. By emphasizing broad applicability across diverse domains with a compact footprint ($\sim$126K parameters) and linear channel scaling $\mathcal{O}(C)$, PhiMixer delivers competitive performance on most benchmarks, though it may be surpassed on datasets where heavily optimized specialized architectures hold an advantage. This aligns with our design objective of creating a lightweight, efficient model suitable for a wide range of real-world scenarios. The modular architecture enables practitioners to tailor it to specific applications—by selecting appropriate cyclic periods, adjusting the PILCM rank, or modifying RRF parameters—all promising directions for future work.

\end{document}

%% file: math_commands.tex
\usepackage{amsmath,amsfonts,bm}

\def\eqref#1{equation~\ref{#1}}

\def\1{\bm{1}}

\DeclareMathAlphabet{\mathsfit}{\encodingdefault}{\sfdefault}{m}{sl}
\SetMathAlphabet{\mathsfit}{bold}{\encodingdefault}{\sfdefault}{bx}{n}

